\pdfoutput=1
\documentclass{evophys}

\usepackage{tabularx}
\usetikzlibrary{arrows.meta,positioning,calc}

\makeatletter
\newcommand{\namedterm}[1]{\texorpdfstring{\mbox{%
  \ifdefstring{\f@family}{qpl}{\textup{\textsc{#1}}}{\textrm{\textup{\textsc{#1}}}}%
}}{#1}}
\makeatother
\providecommand{\method}{\namedterm{PhyStory}}
\newcommand{\wmdataname}{\namedterm{WMData}}
\providecommand{\deltalayer}{\namedterm{FlowDelta}}
\providecommand{\archname}{Delta--Sparse Hybrid DiT}

\providecommand{\distillname}{dense-to-hybrid conversion}
\providecommand{\posttrainname}{\namedterm{CausalStream}}
\providecommand{\ie}{i.e.,}

\newcommand{\oursrow}{\rowcolor{evoredlight}}
\definecolor{grpPink}{HTML}{FCE9E1}
\definecolor{grpGreen}{HTML}{E4F3EB}
\definecolor{grpCream}{HTML}{FDF3D7}
\newcommand{\tablegroup}[2]{%
  \multicolumn{#1}{c}{\color{evored}%
    \leaders\hrule height 0.62ex depth \dimexpr0.4pt-0.62ex\relax\hskip 0pt plus 1filll
    \enspace\textit{#2}\enspace
    \leaders\hrule height 0.62ex depth \dimexpr0.4pt-0.62ex\relax\hskip 0pt plus 1filll\kern0pt}}

\newtheorem{sthm}{Theorem}[section]
\newtheorem{slem}[sthm]{Lemma}
\newtheorem{sprop}[sthm]{Proposition}
\newtheorem{scor}[sthm]{Corollary}
\newenvironment{sproof}{\par\noindent\textit{Proof.}\ }{\unskip\nobreak\hfill\penalty50\hskip1em\null\nobreak\hfill$\square$\par\medskip}
\providecommand{\suppstep}[1]{\par\noindent\textit{Step #1.}\ }

\addheaderlogo[.8]{\color{evored}\bfseries\method}
\title{\method{} Technical Report}
\hypersetup{pdftitle={\method{} Technical Report},pdfauthor={EvoPhys Team}}
\subtitle{Persistent Chronological Memory and Real-Time Egocentric World Modeling}
\author{EvoPhys Team}
\date{2026-12-20}
\runningtitle{\method{} Technical Report}

\homepage[evophys.com/models/phystory]{https://evophys.com/models/phystory/}
\github[EvoPhys-AI/PhyStory]{https://github.com/EvoPhys-AI/PhyStory}
\githubtwo[EvoPhys-AI/WMData]{https://github.com/EvoPhys-AI/WMData}
\huggingface[EvoPhys-AI/PhyStory]{https://huggingface.co/EvoPhys-AI/PhyStory}

\abstract{%
Hands change the world; cameras only look at it. An egocentric world model must therefore remember not only where things are but what happened to them, such as which drawer was opened or what went into a cup, long after those objects leave the view. Most long-horizon video world models build a retrieval rule such as camera overlap or a sliding window into training, which discards the intervening actions that explain these changes. We present \method{}, an open-source 5B egocentric world model that instead keeps the full chronological history in context. Each 30\,fps chunk attends to up to 2{,}048 past frames, about 17 minutes, tagged with camera pose, hand skeletons and timestamps, so the model learns end to end how actions alter the scene. A hybrid backbone without dense attention makes this affordable: \deltalayer{} linear-attention layers carry the evolving state, block-sparse layers retrieve fine detail, and history is encoded once per chunk. We train on \wmdataname{}, over 110M egocentric clips under a unified camera and hand interface, and distill a 3-step real-time model with \posttrainname{}. On LotusTea-Bench, \method{} recalls post-interaction state 19 points better than Seedance~2.0, and it ranks first on WorldOracle Human Hand at both 30\,s and 2\,min and on WorldMemBench object geometry. The 3-step model keeps this quality and runs faster than real time at 480p on NVIDIA B300 and Moore Threads S5000 GPUs. We release weights, data tools and kernels.}
\correspondence{\href{mailto:contact@evophys.com}{contact@evophys.com}}

\teaser{\makebox[\linewidth][c]{\includegraphics[width=1.04\linewidth]{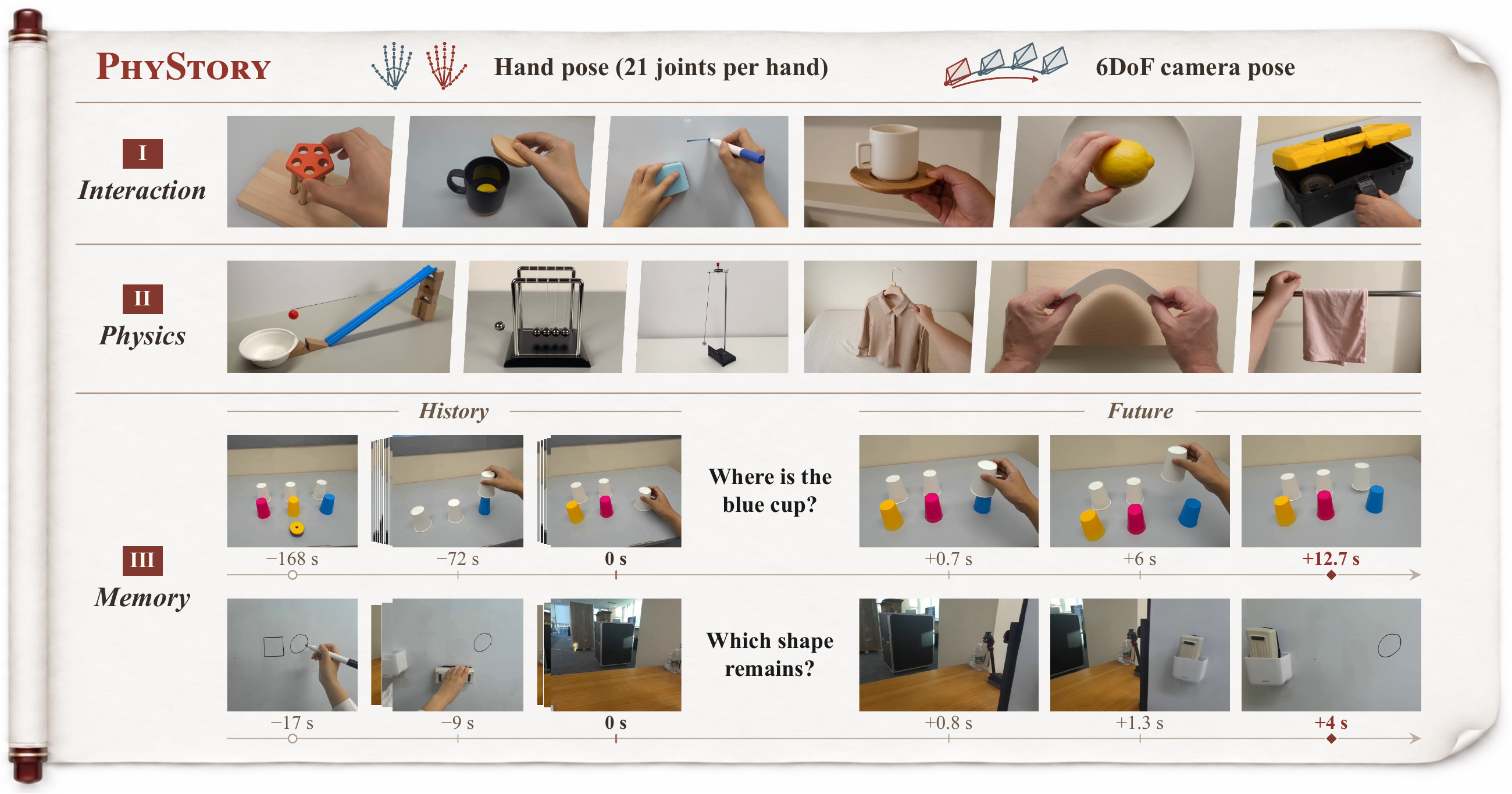}}}
       {\textbf{\method{} overview.} \method{} unifies dexterous bimanual manipulation (\emph{I.~Interaction}), rigid and deformable object dynamics (\emph{II.~Physics}), and minute-scale post-intervention causal state recall across occlusion and off-view camera turns (\emph{III.~Memory}) under real-time closed-loop head and hand control.\label{fig:teaser}}

\begin{document}
\maketitle
\tableofcontents

\section{Introduction}
\label{sec:intro}

\subsection{Motivation}
\label{sec:intro_motivation}

In egocentric manipulation, an object can move while it remains hidden from view. In \cref{fig:teaser}, a hand covers a blue cup with a white one and then rearranges the cups. Predicting where the blue cup will reappear requires tracking the subsequent motion of the white cup.

A short history window can omit the moment of occlusion. Retrieving past views by camera pose can miss the intervening actions that changed the object's location~\citep{chen2026out,wang2026old}.

We introduce \method{}, a 5B egocentric world model conditioned on head and hand motion. We separate chronological pre-training from memory selection for real-time generation. During pre-training, \method{} receives the full sequence of archived observations and actions within a window of up to 2{,}048 frames. This lets the model learn which past events are relevant to the next prediction. Streaming post-training and inference use a smaller set of active frames for each prediction.

Video generators often lose track of how earlier actions affect later events~\citep{brooks2024video,motamed2025generative,bansal2026videophy,meng2025towards}. Many interactive simulators focus on navigation through largely static scenes~\citep{valevski2025diffusion,bruce2024genie,he2025matrix,hu2023gaia,parkerholder2025genie,nvidia2025cosmos}. In this setting, a model can often reconstruct the current view from cached 3D geometry~\citep{ren2025gen3c} or earlier views with overlapping camera frusta~\citep{yu2025context}. During manipulation, however, the same camera pose can correspond to several different object configurations. Across 300 tabletop trajectories, 97\% of historical frames overlap the current field of view (\cref{sec:ablation}). Overlap alone gives little indication of when an object changed position.

A sliding window~\citep{xiao2025worldmem,sun2026worldplay} preserves the order of recent events but discards earlier observations as the interaction progresses. ReCast~\citep{ma2026recast} also uses chronological context over short intervals of passive video (Appendix~\ref{app:related_work}). To measure how access to earlier observations affects recall after manipulation, we conduct an ablation on a dense 5B backbone. We train six variants from the same initialization on a shared set of clips (\cref{fig:supp_memory}). Across 207 LotusTea-Bench cases, the Memory Score is 6.0 points higher with the full history (up to 512 frames) than with the most recent 32 frames.

Manipulation spans two time scales. A grasp can change within a few video frames, while the last unobstructed view of an object may precede the current action by several minutes. \method{} generates video at 30\,fps and archives observations at 2\,fps, so the 2{,}048-frame window spans about 17 minutes. Each archived frame carries its original timestamp, a camera pose, and the projected positions of 21 joints on each hand (\cref{sec:memory}).

At 480p, this history contains more than 160{,}000 visual tokens. Dense attention incurs quadratic cost in the sequence length, while a fixed-size recurrent state can lose fine spatial detail~\citep{xiao2025worldmem,chen2026out}. Our \archname{} uses \deltalayer{} to update a recurrent state once per frame. Interleaved block-sparse attention layers based on VSA and VSA2~\citep{zhang2025vsa,zhang2026improving} retrieve details directly from earlier observations. The memory representation is independent of the noisy target frames, so we encode the history once per chunk and reuse it throughout denoising (\cref{sec:architecture}).

To sustain real-time interaction at 30\,fps, the streaming model must deliver a new 16-frame chunk every $533.3$\,ms. The cost of encoding the entire history grows with each chunk. We therefore keep a session archive and select a bounded set of frames for each prediction. We retain a contiguous window of recent frames. For older observations, we combine samples spaced across the session with views selected by camera overlap. We retain the original timestamps so that the model can distinguish consecutive observations from those separated by a long gap. During streaming post-training, \posttrainname{} applies the same selection policy as the model generates successive chunks and writes its predictions back to memory (\cref{sec:training_realtime,sec:training_context}).

\subsection{Contributions}
\label{sec:intro_overview}
\label{sec:intro_contributions}

\begin{enumerate}
  \item \textbf{\wmdataname{} and unified egocentric action representation (\cref{sec:data}).} We standardize metric 6DoF camera poses and pixel-aligned hand skeletons across data sources totaling over 110 million raw clips. We split trajectories at discontinuities in camera pose and preserve both rapid hand--object contacts and intervals in which the hands and camera remain still.
  \item \textbf{Chronological memory with frame-synchronous hybrid attention (\cref{sec:architecture}).} We convert a pretrained video transformer into a hybrid with 23 \deltalayer{} blocks and seven block-sparse blocks. Each \deltalayer{} update integrates all spatial tokens in a frame jointly. The sparse blocks let the model revisit individual regions of earlier frames as it generates new video.
  \item \textbf{\posttrainname{} for closed-loop few-step generation (\cref{sec:training_realtime}).} We train a three-step student to generate two consecutive chunks with a memory update between them. Scoring both chunks together exposes errors that persist across the boundary. To control latent norm growth, we project the distribution matching gradient away from the critic--student residual separately for each frame.
  \item \textbf{Cross-platform real-time world modeling (\cref{sec:infra,sec:evaluation}).} Our CUDA and MUSA implementations sustain 30\,fps at 480p on NVIDIA and Moore Threads GPUs. With three denoising steps, \method{} matches the 25-step model on LotusTea-Bench~\citep{lotustea2026} (73.79 vs.\ 73.77 Mem) and trails it by 0.37 points on WorldOracle Human Hand~\citep{duan2026worldoracle} at two minutes.
\end{enumerate}
\Cref{tab:assets_contract} lists the released checkpoints, data tools, and runtime components.

\begin{table}[!htbp]
  \centering
  \caption{\textbf{Released models and open-source software stack of \method{}.}}
  \label{tab:assets_contract}
  \small\setlength{\tabcolsep}{5pt}\renewcommand{\arraystretch}{1.14}
  \begin{tabularx}{\textwidth}{>{\raggedright\arraybackslash}p{0.21\textwidth} >{\raggedright\arraybackslash}p{0.25\textwidth} >{\raggedright\arraybackslash}X}
    \toprule
    \textbf{Artifact} & \textbf{Release Name} & \textbf{Scope \& Reference} \\
    \midrule
    \oursrow \textbf{Foundation Weights} & \textbf{\method{} Base 5B} & 25-step ($K{=}8$, CFG $=1.0$) foundation checkpoint supporting up to 2{,}048 chronological memory frames (\cref{sec:architecture,sec:posttrain}). \\
    \oursrow \textbf{Streaming Weights} & \textbf{\method{} Streaming 5B} & 3-NFE ($K{=}4$, CFG $=1.0$) real-time checkpoint distilled via \posttrainname{}, plus optional single-GPU Epoch-Gauge ($E{=}4$) LoRA adapter (\cref{sec:training_realtime,sec:infra_streaming}). \\
    \textbf{Data Pipeline Code} & \textbf{\wmdataname{} Toolkit} & Trajectory standard, $SE(3)$/21-joint converters, quality checks, 4-layer decontamination, and policy adapter (\cref{sec:data}; \href{https://github.com/EvoPhys-AI/WMData}{\texttt{EvoPhys-AI/WMData}}). \\
    \textbf{Kernels \& Runtime} & \textbf{CUDA \& MUSA Stack} & \deltalayer{} and routed sparse kernels, HSDP/Muon~\citep{jordan2024muon} training, \posttrainname{} post-training, and real-time serving engines (\cref{sec:infra}; \href{https://github.com/EvoPhys-AI/PhyStory}{\texttt{EvoPhys-AI/PhyStory}}). \\
    \bottomrule
  \end{tabularx}
\end{table}

\section{Action Space and Data}
\label{sec:data}

Training an interactive world model for minute-scale causal memory and real-time closed-loop control requires three data foundations: a unified metric action--observation interface across heterogeneous capture devices (\cref{sec:data_action_space}), a trajectory-centric processing pipeline enforcing geometric consistency and strict train--evaluation separation (\cref{sec:data_corpus}), and curation criteria tailored to closed-loop state transitions rather than passive video aesthetics (\cref{sec:data_curation}).

\subsection{Egocentric Action--Observation Interface}
\label{sec:data_action_space}

Passive video corpora treat camera motion primarily as viewpoint re-projection over a static scene. Egocentric manipulation obeys a stricter causal structure: observer ego-motion and bimanual hand trajectories act concurrently on the environment, mutating object states that must persist long after leaving the viewing frustum. Capture platforms, however, span head-mounted XR devices, smart glasses, bimanual teleoperation rigs, mobile VIO/AR captures, and monocular egocentric videos---each with distinct lens models, coordinate conventions, and hand-tracking topologies. Mapping all recordings into a single metric interface unifies these sources into one causal training distribution and allows the same model weights to execute live closed-loop control and offline benchmark rollouts without domain-specific adapters (\cref{fig:data}, left).

\paragraph{Boundary-anchored $SE(3)$ camera and pixel-aligned hand representation}
Each trajectory is expressed in a right-handed metric reference frame $\mathcal{R}$ on a common timebase, pairing visual frames with two synchronized control streams anchored to each generation chunk's boundary conditioning frame $z^0$:
\begin{itemize}
  \item \textbf{Boundary-relative $SE(3)$ camera pose:} Camera poses are standardized in the OpenCV optical frame ($+X$ right, $+Y$ down, $+Z$ forward) as camera-to-reference transforms $T_{\mathcal{R}\leftarrow C}$, with pixel-bound intrinsics $K_{\mathrm{pix}}$ (pinhole or registered lens). Within each chunk, every latent receives the pose of its initial source frame expressed relative to the boundary camera $C_0$ and flattened into $p\in\mathbb{R}^{12}$~\citep{wang2024motionctrl}, placing timestamps, spatial tokens, and ego-motion in one local coordinate origin (\cref{sec:memory}).
  \item \textbf{Image-plane projected 21-joint bimanual skeletons:} Both hands map onto the 21-joint MediaPipe kinematic topology~\citep{zhang2020mediapipe}. Conditioning on raw 3D joint coordinates would require the network to regress camera intrinsics implicitly across diverse focal lengths. Instead, valid 3D joints are projected onto the image plane via $K_{\mathrm{pix}}$ and rendered as a chirality-distinct color-coded skeleton on a black canvas. Following Diffusion as Shader~\citep{gu2025diffusion}, the frozen video VAE encodes this skeleton video into spatially aligned keypoint latents $u$ (\cref{sec:memory}).
\end{itemize}
Unobserved or tracking-failed hands and out-of-frustum joints are left undrawn rather than zero-filled or extrapolated, keeping camera-only roaming sequences and partial frustum exits unambiguous.

\paragraph{Calibrated metric capture and monocular trajectory recovery}
Ingested recordings enter this interface through two pathways while retaining explicit provenance metadata (\cref{tab:data_corpus}). \emph{Calibrated metric platforms}---head-mounted XR SLAM with optical/OpenXR hand tracking, smart glasses, mobile 6DoF AR captures, and multi-camera bimanual teleoperation rigs---map native metric camera poses and bimanual skeletons directly into the optical frame via calibrated extrinsics. \emph{Monocular video archives} recover camera trajectories and intrinsics via dense structure-from-motion with metric depth priors, admitting only sequences whose poses pass joint dense optical-flow and epipolar consistency checks; verified camera trajectories are paired with WiLoR~\citep{potamias2025wilor} 21-joint bimanual hand reconstructions on manipulation clips, whereas camera-only roaming clips leave the hand canvas blank.

\subsection{The \wmdataname{} Pipeline and Corpus Composition}
\label{sec:data_corpus}

\begin{figure}[!t]
  \centering
  \includegraphics[width=\textwidth]{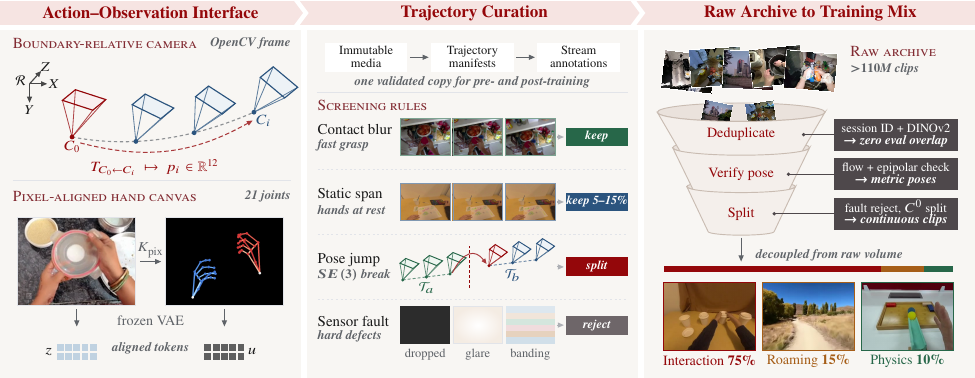}
  \caption{\textbf{Overview of the \wmdataname{} pipeline and capability mixture.} \emph{Left:} Boundary-anchored $SE(3)$ camera frustums ($p\in\mathbb{R}^{12}$) and pinhole-projected 21-joint bimanual skeleton canvases encoded into spatially aligned VAE tokens $(z, u)$. \emph{Middle:} Trajectory-level geometric normalization and visual--kinematic quality filtering that preserves contact motion blur and $5\%\text{--}15\%$ stationary intervals, splits internal $SE(3)$ pose discontinuities into continuous sub-trajectories, and rejects hard sensor faults. \emph{Right:} Multi-source raw archive ($>110\text{M}$ raw video clips) passing deduplication with session-level benchmark decontamination, pose verification, and splitting, paired with decoupled final training shares of 75\% interaction, 15\% roaming, and 10\% physical dynamics.}
  \label{fig:data}
\end{figure}

\paragraph{Corpus composition and decoupled capability sampling}
\wmdataname{} (\cref{fig:data}, middle) organizes immutable media files separately from versioned trajectory manifests and stream annotations so pre-training and post-training consume identical validated trajectories. Across five data categories (\cref{tab:data_corpus}), the upstream archive aggregates over $110\text{M}$ raw egocentric and action-associated video clips counted prior to cross-pool deduplication, geometric pose verification, and sub-trajectory filtering. Because raw pool volume is heavily skewed toward uncurated web navigation and broad teleoperation logs whose size correlates weakly with causal manipulation quality, pre-training decouples sampling weights from raw archive volume and converges in its final scaling stage (Curriculum~III, \cref{sec:pretrain}) to a fixed 75:15:10 capability mixture across hand--object interaction, 3D scene roaming, and physical dynamics (\cref{fig:data}, right).

\begin{table}[!t]
  \centering
  \caption{\textbf{Data categories, action provenance, and curation roles in \wmdataname{}} ($>110\text{M}$ raw clips prior to deduplication and filtering; final capability mixture shares shown in group headers).}
  \label{tab:data_corpus}
  \label{tab:supp_sources}
  \small\setlength{\tabcolsep}{5pt}\renewcommand{\arraystretch}{1.14}
  \begin{tabularx}{\textwidth}{>{\raggedright\arraybackslash}p{0.26\textwidth} >{\raggedright\arraybackslash}p{0.35\textwidth} >{\raggedright\arraybackslash}X}
    \toprule
    \textbf{Capability \& Data Category} & \textbf{Camera \& Hand Action Provenance} & \textbf{Curation \& Curriculum Role} \\
    \tablegroup{3}{Hand--Object Interaction (75\% final training mixture)} \\
    Head-Mounted XR \& Smart Glasses & Native 90\,Hz SLAM + calibrated extrinsics; optical/OpenXR $\to$ 21-joint hands & Session-level isolation and bone/wrist continuity; primary high-precision manipulation anchor \\
    Bimanual Teleop \& Tabletop Studios & Rig-calibrated metric 6DoF camera + synchronized bimanual 21-joint kinematics & Broad teleop tier used for kinematic warm-up; studio tier retained through final scaling \\
    Mobile AR \& In-the-Wild Manipulation & Mobile VIO/AR poses and epipolar-verified monocular ego-video; WiLoR 21-joint hands & Cross-pool deduplication, $SE(3)$ pose-jump splitting, and hand-projection consistency filtering \\
    \tablegroup{3}{Spatial Navigation (15\% final training mixture)} \\
    3D Scene \& Environment Roaming & Optical-flow \& epipolar-verified camera trajectories; blank hand canvas & Non-metric and synthetic-game pruning; dedicated to camera-conditioned scene navigation \\
    \tablegroup{3}{Physical Phenomena (10\% final training mixture)} \\
    Rigid, Deformable \& Fluid Dynamics & Real-world and controlled simulated interactions; verified camera pose + WiLoR hands & Contact motion-blur and post-release trajectory preservation under hard-defect screening \\
    \midrule
    \oursrow \textbf{Unified Training Corpus} & \textbf{Boundary-relative $SE(3)$ camera + pixel-aligned 21-joint skeleton latents} & \textbf{Decoupled 75 : 15 : 10 capability sampling} \\
    \bottomrule
  \end{tabularx}
\end{table}

\paragraph{Standardization and session-level benchmark decontamination}
Ingestion applies four automated preprocessing stages detailed in Appendix~\ref{app:hyperparams} (\cref{tab:wmdata_ops}): aspect-preserving resolution bucketing ($352{\times}640$, $480{\times}640$, $640{\times}640$) with exact intrinsic rescaling, optical-frame kinematic unification, joint radiometric and pose-continuity screening, and dual-rate VAE latent pre-encoding. Because any shared room or overlapping capture session between training and evaluation would let scene memorization masquerade as in-context memory, we enforce four-layer decontamination against all public benchmarks (LotusTea-Bench~\citep{lotustea2026}, WorldOracle~\citep{duan2026worldoracle}, and WorldMemBench~\citep{zhou2026worldmembench}) and held-out splits by recording ID, capture-time window, alias closure, and DINOv2~\citep{oquab2024dinov2} near-duplicate screening, discarding records with incomplete session metadata outright. Team-collected captures were acquired under institutional review with written informed consent and de-identified prior to training, and public datasets follow their respective licenses.

\subsection{World-Model Data Curation Principles}
\label{sec:data_curation}
\label{tab:data_curation}
\label{tab:supp_filter}

Preliminary closed-loop rollouts during corpus construction revealed four recurring failure modes when passive text-to-video filtering heuristics---sharpness quantiles, low-motion pruning, pixel-averaged rollout ranking, and volume-proportional sampling---are applied directly to action-conditioned world modeling:

\paragraph{Preserving contact blur while splitting pose discontinuities}
Per-frame sharpness and temporal-flicker quantile cutoffs systematically reject rapid bimanual contacts and fast head turns as motion blur---discarding the moments of causal state change---while bottom-quantile aesthetic pruning removes low-texture rooms and resting objects. Conversely, genuine sensor faults (dropped frames, SLAM tracking resets, or uncalibrated pose jumps) corrupt state transitions across memory. Rather than quantile aesthetic pruning, we reject hard sensor and kinematic faults (corrupt or extreme-exposure frames, color banding, dropped frames, or persistent wrist/bone outliers) and split internal $SE(3)$ pose discontinuities---via kinematic jump checks after flow/epipolar verification---into separate continuous sub-trajectories $\mathcal{T}_a, \mathcal{T}_b$ with re-anchored origins (\cref{fig:data}, middle). Mildly degraded spans (such as minor exposure shifts or high-slew blur) remain valid as historical context while being withheld from denoising targets via tiered policy views, avoiding the low-motion bias of soft quality reweighting.

\paragraph{Anchoring zero-action stationary equilibrium ($5\%\text{--}15\%$ static retention)}
Purging stationary intervals entirely instills a spurious non-zero velocity prior: when a user holds head and hands still to inspect an object during closed-loop control, a motion-biased model exhibits autonomous camera drift or object creep. Retaining $5\%\text{--}15\%$ tagged stationary segments during curriculum sampling anchors the zero-velocity fixed point of the transition dynamics without dulling responsiveness during rapid manipulation.

\paragraph{Trajectory continuity over pixel-averaged proxy ranking}
On multi-minute autoregressive rollouts, pixel-averaged metrics diverge from object permanence: under pose uncertainty, PSNR rewards blending a displaced object smoothly into background texture rather than risking a slight spatial offset, whereas high-frequency sharpness proxies reward ringing accumulated across writeback cycles. We therefore filter strictly for continuous, boundary-matched chronological trajectory windows and audit long-horizon retention directly on closed-loop rollouts.

\paragraph{Calibration fidelity over raw pool volume}
In preliminary rollouts, downstream manipulation accuracy and post-occlusion recall proved more sensitive to camera and hand calibration precision than to raw clip count. Unfiltered open-domain roaming pools often contain scale drift or game renders that degrade metric pose conditioning if mixed indiscriminately, yet isolating geometrically verified roaming clips within a dedicated 15\% navigation share preserves scene diversity and multi-minute color stability. Likewise, broad teleoperation logs accelerate early kinematic warm-up (\cref{sec:pretrain}), whereas final-stage pre-training (Curriculum~III) concentrates on high-precision calibrated captures under the 75:15:10 capability mixture (\cref{tab:data_corpus}).

\section{Architecture and Pre-Training}
\label{sec:architecture}
\label{sec:method}
\label{sec:prelim}
\label{sec:overview}

\begin{figure}[!t]
  \centering
  \includegraphics[width=\textwidth]{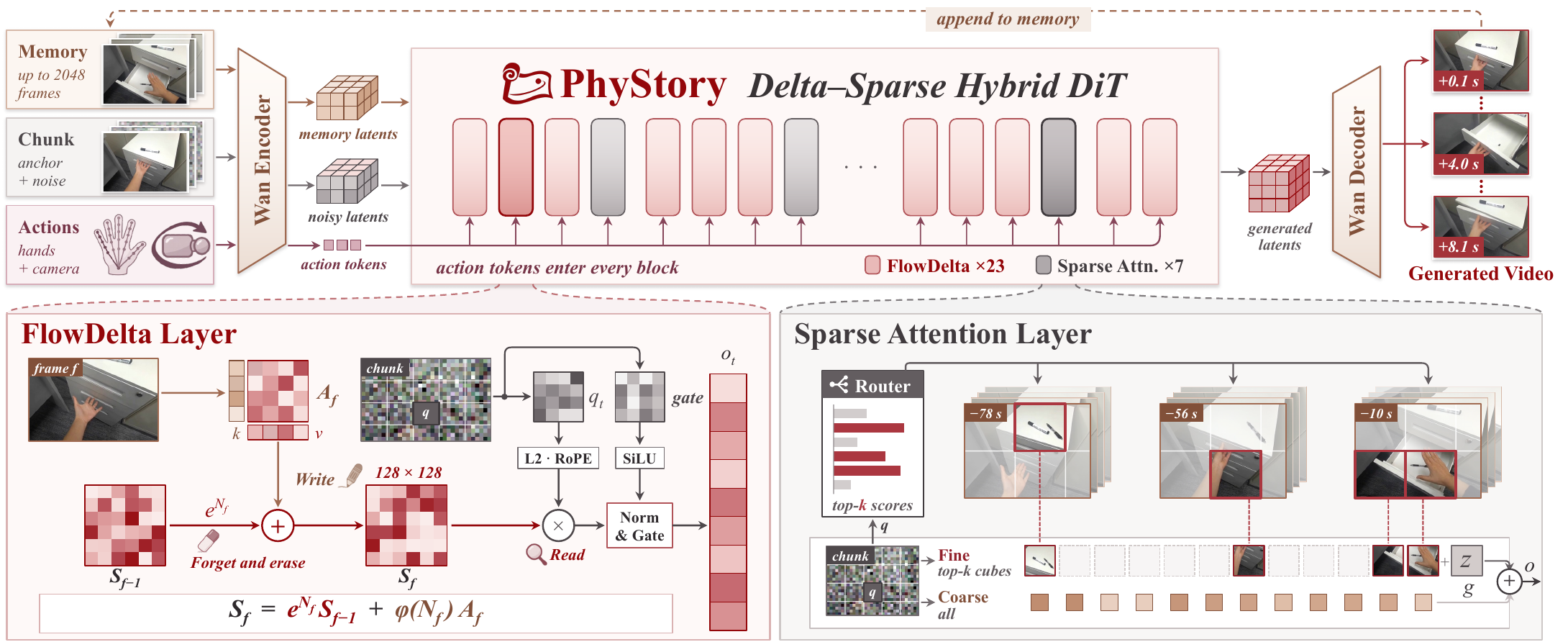}
  \caption{\textbf{Overview of \method{} (\archname{}).} \emph{Top:} chronological past frames and the target chunk form a unified sequence; the 30-block DiT denoises the chunk conditioned on bimanual hand and camera actions, and generated frames append back into chronological memory. \emph{Bottom left:} 23 \deltalayer{} layers maintain a fixed-size per-head state updated synchronously per frame along the exact delta-rule ODE flow ($S_f$ in the diagram denotes $H_f$ in the text). \emph{Bottom right:} 7 block-sparse layers built on VSA/VSA2~\citep{zhang2025vsa,zhang2026improving} route queries to historical memory tiles and merge fine and coarse branches via $O_{\mathrm{fine}} + \tanh(\gamma)\,O_{\mathrm{coarse}}$ in \eqref{eq:vsa_merge} (gate $g$ in the schematic).}
  \label{fig:arch}
  \label{fig:overview}
\end{figure}

This section presents the \archname{} backbone and the progressive pre-training pipeline underlying \method{} Base 5B ($K{=}8$, 25-step, CFG $=1.0$). Retaining an unpruned 2{,}048-frame chronological observation--action history alongside a 30\,fps $K{=}8$ generation chunk ($166{,}540$ tokens at $480{\times}640$) creates a direct architectural tension: dense quadratic self-attention is prohibitively expensive to train and serve beyond $160\text{k}$ tokens, whereas compressing minutes of history solely into a fixed-size recurrent state blurs fine spatial textures of small manipulated objects. Across 30 Diffusion Transformer blocks---with zero dense global-attention layers---\archname{} (\cref{fig:arch}) resolves this tension through two complementary mechanisms:
\begin{enumerate}
  \item \textbf{Functional state--texture dichotomy (23 \deltalayer{} $+$ 7 memory-routed sparse blocks):} \archname{} separates global state integration from spatial detail retrieval across depth. Twenty-three \deltalayer{} linear-attention blocks (\cref{sec:deltanet}) continuously update and overwrite mutable world state within a fixed $d{\times}d$ associative matrix per head, while every fourth block (indices 3, 7, 11, 15, 19, 23, 27; \cref{sec:sparse}) uses trainable coarse-to-fine block-sparse attention built on VSA/VSA2~\citep{zhang2025vsa,zhang2026improving} to retrieve exact spatial detail from a fixed budget of historical tiles.
  \item \textbf{Causal memory--chunk decoupling (Step-0 memory caching):} Within every DiT block, clean historical memory tokens ($\sigma=0$) attend bidirectionally across memory while never attending to noisy chunk tokens, whereas noisy chunk latents ($z^{1:K}_{\sigma}$) attend across both memory and the active chunk. Because clean memory representations remain invariant across a chunk's denoising trajectory, intra-memory states and projections are computed exactly once at Step~0 of each chunk---while target-to-memory sparse tile routes are likewise frozen at Step~0 with $\le 0.1\%$ latent perturbation (\cref{sec:sparse})---making remaining denoising steps $O(1)$ with respect to history length.
\end{enumerate}

\paragraph{Backbone and delta-rule preliminaries}
We initialize from Wan2.2-TI2V-5B~\citep{wan2025wan}, pairing a $4{\times}16{\times}16$ video VAE (48-channel latents) with a 30-block Diffusion Transformer~\citep{peebles2023scalable} ($D{=}3{,}072$, $24$ heads of dimension $d{=}128$, FFN width $14{,}336$). \method{} is purely vision- and action-conditioned without text prompts: Wan2.2's cross-attention projections are retained and fine-tuned on the fixed empty-prompt embedding, enabling single-pass guidance-free (CFG $= 1.0$) sampling. Under flow matching~\citep{lipman2023flow,liu2023flow}, noisy latents follow $z_\sigma=(1-\sigma)z+\sigma\epsilon$, the network $v_\theta$ predicts velocity $\epsilon-z$, and clean conditioning tokens receive diffusion timestep $0$.

Delta-rule linear attention~\citep{schlag2021linear,yang2024parallelizing} maintains a fixed-size associative matrix $H\in\mathbb{R}^{d\times d}$, queried via $o_i=H_i^{\top}q_i$, erasing the prior value bound to a key before writing a new association. Gated DeltaNet~\citep{yang2025gated} introduces scalar decay, and Kimi Delta Attention (KDA)~\citep{team2025kimi} extends decay to a per-channel gate $\alpha_i\in(0,1]^d$:
\begin{equation}
  H_i=\big(I-\beta_i k_i k_i^{\top}\big)\,\mathrm{Diag}(\alpha_i)\,H_{i-1}+\beta_i k_i v_i^{\top},
  \label{eq:kda}
\end{equation}
where $\beta_i\in(0,1)$ is a learned write strength.

\paragraph{Chunk-wise autoregressive formulation}
Following autoregressive video diffusion~\citep{chen2024diffusion,yin2025slow,huang2025self}, each generation chunk pairs one clean boundary latent $z^0$ from the end of the preceding chunk with $K\in\{4,8\}$ target latents $z^{1:K}$ spanning $4K$ frames at 30\,fps ($K{=}8$ in foundation pre-training; $K{=}4$ in real-time streaming). Every historical or target entry carries a uniform four-part record---visual latent, rendered bimanual skeleton, relative camera pose, and timestamp---with chronological past records forming memory $\mathcal{M}$ preceding the chunk. As in Context-as-Memory~\citep{yu2025context}, $\mathcal{M}$ and $z^0$ remain clean ($\sigma=0$) while $z^{1:K}$ are denoised under:
\begin{equation}
  \mathcal{L}(\theta)=\mathbb{E}\big[w(\sigma)\,\big\|v_\theta(z^{1:K}_{\sigma},\sigma;z^0,\mathcal{M},a^{0:K})-(\epsilon-z^{1:K})\big\|_2^2\big],
  \label{eq:fm_loss}
\end{equation}
with shifted noise levels $\sigma = \frac{5s}{1+4s}$ ($s\sim\mathrm{Uniform}(0,1]$ over 1{,}000 discrete steps) and unit-mean Gaussian bell weighting $w(\sigma)$. Completed chunks are decoded, re-encoded as single frames at 2\,fps, and appended to $\mathcal{M}$.

\subsection{Chronological Memory and Action Conditioning}
\label{sec:memory}
\label{sec:action}

\paragraph{Dual-rate temporal representation}
Interactive manipulation spans two distinct timescales: fine hand--object contact unfolds at sub-second granularity, whereas post-interaction object permanence must hold across tens of minutes. \method{} decouples these timescales by generating active chunks at 30\,fps while archiving completed observations in chronological order at 2\,fps up to the most recent $N_{\max}=2{,}048$ frames ($\approx 17$\,min). Shorter histories are left-padded with masked slots to the nearest power-of-two memory bin in $\{32,64,\dots,2{,}048\}$. Unlike camera-overlap retrieval~\citep{xiao2025worldmem,yu2025context}, viewpoint changes never evict observations within this pre-training window, keeping off-view action chains intact.

\paragraph{Reduced-density memory tokenization}
Because archived memory frames serve solely as clean read-only conditioning rather than denoising targets, we patchify them at lower per-latent token density in the spirit of FramePack~\citep{zhang2025frame}. At $480{\times}640$, each 2\,fps memory frame is encoded independently by the video VAE into a $30{\times}40$ latent, edge-padded to $32{\times}40$, and projected by a $4{\times}4$ patchifier into 80 tokens per memory frame---$3.75\times$ fewer tokens than the 300 tokens produced per 4-frame chunk latent by the $2{\times}2$ chunk patchifier (yielding $2{,}048{\times}80 + 9{\times}300 = 166{,}540$ tokens at full horizon). Initializing the $4{\times}4$ memory projection directly by spatial $2{\times}2$-neighborhood averaging of the pretrained Wan2.2 $2{\times}2$ patchifier preserves pretrained visual features from step zero.

\paragraph{Boundary-anchored coordinate system}
To keep temporal and geometric conditioning invariant to total session duration, all coordinates are anchored to the current chunk boundary $z^0$. Memory frame $j$ carries its source-frame index offset $\delta_j=\tau_j-\tau_0<0$ (in 30\,fps source-frame units) relative to the first source frame $\tau_0$ of $z^0$, injected redundantly through two channels: (i)~a continuous sinusoidal embedding of $\delta_j$ mapped through a two-layer MLP (zero-initialized output layer) and added prior to Block~0; and (ii)~3D RoPE~\citep{su2024roformer}, where memory tokens receive temporal index $\delta_j/4$ (matching 4-frame chunk latent units $0,\dots,K$) and spatial coordinates centered on their covered $2{\times}2$ chunk-patch neighborhood. Combined with boundary-relative 6DoF poses $p\in\mathbb{R}^{12}$ (\cref{sec:data_action_space}), temporal, image-plane, and 3D camera coordinates share $z^0$ as a single moving origin.

\paragraph{Zero-initialized action injection and parameter budget}
Rendered bimanual 21-joint hand skeletons are encoded by the frozen video VAE and patchified through matched memory ($4{\times}4$) and chunk ($2{\times}2$) tokenizers to yield one spatially aligned keypoint token $u$ per visual token. Prior to self-attention in every DiT block, relative camera pose $p$ and keypoint token $u$ modulate the hidden state $h$:
\begin{align}
  h &\leftarrow h + W_{\mathrm{cam}}\,p, \label{eq:cam}\\
  h &\leftarrow h + s\cdot W_2\,\mathrm{SiLU}\big(W_1[\,\mathrm{LN}(h);\mathrm{LN}(u)\,]\big), \label{eq:hand}
\end{align}
with learned scalar $s$, bottleneck width $128$ in $W_1\in\mathbb{R}^{128\times 6144}$, and zero-initialized $W_{\mathrm{cam}}, W_2$~\citep{zhang2023adding} so pretrained video features remain unperturbed at initialization. On chunk tokens, $(p, u)$ specify upcoming actions; on memory tokens, the same pathway records past interventions. To allow linear-attention conversion to realign inter-block feature bases without disturbing pretrained weights at initialization, each converted block includes an identity-initialized $3072{\times}3072$ residual adapter projection (283.2M parameters across 30 blocks); together with action-conditioning and \deltalayer{}/sparse gating projections (286.8M parameters) atop Wan2.2's 5.00B backbone, the full model totals 5.57B parameters (referred to concisely as 5B).

\subsection{\deltalayer{} Linear Attention}
\label{sec:deltanet}

\begin{table}[t]
  \centering
  \small
  \caption{\textbf{Frame-wise delta updates as expectations over $R$ explicit steps with $\mathbb{E}[R]=1$~\eqref{eq:poisson}.} The zero-step weight $\Pr(R{=}0)$ lower-bounds every eigenvalue of the single-frame transition. $^{\dagger}$Shown for $D_f=I$; VDN~\citep{xi2026video} decays before solving and omits $1/\sqrt{n}$ key scaling. Having $\Pr(R{=}0)=0$ allows a single saturated frame to zero out a state direction.}
  \label{tab:integrators}
  \setlength{\tabcolsep}{4pt}
  \begin{tabularx}{\textwidth}{l l >{\centering\arraybackslash}X c c}
    \toprule
    \textbf{Frame Update} & \textbf{Used In} & \textbf{Step Dist.\ $R$} & \textbf{Floor $\Pr(R{=}0)$} & \textbf{Extra Compute} \\
    \midrule
    Explicit Euler & SANA-WM~\citep{zhu2026sana} & $R \equiv 1$ & $0$ & none \\
    Implicit Euler & Video DeltaNet$^{\dagger}$~\citep{xi2026video} & $\mathrm{Geom}(\tfrac{1}{2})$ & $\tfrac{1}{2}$ & $d{\times}d$ matrix inverse \\
    \oursrow \textbf{Exact Flow (\deltalayer{})} & \textbf{\method{} (Ours)} & \textbf{$\mathrm{Pois}(1)$} & \textbf{$e^{-1}$} & \textbf{\mbox{P4-D}, 4 matmuls} \\
    \bottomrule
  \end{tabularx}
\end{table}

A video frame presents all $n$ spatial tokens simultaneously without an intrinsic 1D raster order, whereas token-wise delta rules~\eqref{eq:kda} scan tokens sequentially via intra-frame triangular solves~\citep{yang2024parallelizing,yang2025gated}. \deltalayer{} updates associative state synchronously across an entire frame and integrates the exact unit-time flow of the frame's delta-rule ODE via a fixed minimax polynomial that is provably stable for every gate (\mbox{\cref{tab:integrators}}).

\paragraph{Frame-synchronous delta regression}
For frame or chunk latent $f$ with $n{=}n_f$ spatial tokens ($80$ per memory frame and $300$ per 4-frame chunk latent at $480{\times}640$, adapting across resolution buckets), stack its queries, keys, and values row-wise into $\hat Q_f,\hat K_f,V_f\in\mathbb{R}^{n\times d}$ and define the frame-level weighted key--value regression objective $\mathcal{L}_f(H)=\tfrac{1}{2}\sum_{i=1}^{n}\beta_i\|H^{\top}\hat k_i-v_i\|_2^2$ with $B_f=\mathrm{Diag}(\beta)$. Applying per-channel decay $D_f=\mathrm{Diag}(g_f)$ ($g_f\in[0,1]^d$) followed by a unit gradient step on $D_f H_{f-1}$ gives the discrete frame update:
\begin{align}
  H_f &= T_f H_{f-1} + A_f, \qquad T_f = (I + C_f) D_f, \nonumber\\
  C_f &= -\hat K_f^{\top} B_f \hat K_f, \qquad A_f = \hat K_f^{\top} B_f V_f.
  \label{eq:frame}
\end{align}
All $n$ spatial tokens enter symmetrically through two matrix multiplications without a triangular solve. Head-wise L2 normalization combined with $1/\sqrt{n}$ key scaling~\citep{zhu2026sana} guarantees $\lambda_{\max}(\hat K_f^{\top}B_f\hat K_f)\le \sum_i\beta_i\|\hat k_i\|_2^2 < 1$, preventing single-frame gradient overshoot.

\paragraph{Continuous-time exact ODE flow}
\Cref{eq:frame} is one unit explicit Euler step of the linear matrix ODE $\dot H = N_f H + A_f$ with generator $N_f = T_f - I$ (coinciding with gradient flow of $\mathcal{L}_f$ when $D_f=I$). Whereas explicit Euler~\citep{zhu2026sana} and implicit Euler~\citep{xi2026video} take first-order discrete steps across a full-frame update (\cref{tab:integrators}), \deltalayer{} evaluates the exact unit-time flow:
\begin{equation}
  H_f = e^{N_f} H_{f-1} + \varphi(N_f) A_f, \qquad \varphi(N) = \int_0^1 e^{sN}\,ds,
  \label{eq:flow}
\end{equation}
integrating per-channel decay and key--value writing jointly over continuous time. For a single token and scalar gate, \cref{eq:flow} reduces to closed-form EFLA~\citep{lei2025exact}; across a full frame with vector gating, however, $C_f$ has rank up to $\min(n,d)$ and does not commute with $D_f$, ruling out a rank-one closed form.

\paragraph{Spectrum confinement and degree-4 minimax integration (\mbox{P4-D})}
Generic scaling-and-squaring matrix exponentials~\citep{higham2008functions} require data-dependent branching and linear solves across thousands of $d{\times}d$ heads per step. Our $1/\sqrt{n}$ key scaling confines the generator spectrum universally: because $T_f$ shares nonzero eigenvalues with the symmetric positive-semidefinite matrix $D_f^{1/2}(I+C_f)D_f^{1/2}$, all eigenvalues of $N_f = T_f - I$ are real and lie in $[-1,0]$ for any gate $g_f\in[0,1]^d$ (versus $(-n,0]$ without $1/\sqrt{n}$ scaling). Fitting a fixed degree-4 polynomial $P_4\approx\varphi$ on $[-1,0]$ via minimax derivative approximation (\mbox{P4-D}; Appendix~\ref{sec:supp_theory}) and applying $e^{N}=I+N\varphi(N)$ gives:
\begin{equation}
  H_f = (I + \Delta_f) H_{f-1} + U_f, \qquad
  \Delta_f = N_f P_4(N_f), \qquad U_f = P_4(N_f) A_f,
  \label{eq:p4d}
\end{equation}
which recovers explicit Euler when $P_4\equiv 1$ and requires four $d{\times}d$ tensor-core matrix products per head and frame (with the final two fused into one wide GEMM; \cref{sec:infra_pretrain}).

\paragraph{Poisson randomized-step stability and single-frame retention}
Although $N_f$ is non-normal, commuting $I$ and $T_f$ express explicit Euler, implicit Euler, exact flow, and \mbox{P4-D} in a common form as expectations over $R$ repeated explicit steps $F_f(H)=T_f H + A_f$ with unit mean step count:
\begin{equation}
  H_f = \mathbb{E}_{R\sim p}\big[F_f^{\,R}(H_{f-1})\big], \qquad \mathbb{E}[R]=1,
  \label{eq:poisson}
\end{equation}
under the step-count distributions in \cref{tab:integrators} (proofs and the gate-independent matrix error bound $\|P_4(N)-\varphi(N)\|\le 4{\times}10^{-5}$ appear in Appendix~\ref{sec:supp_theory}). This representation yields two gate-independent guarantees:
\begin{enumerate}
  \item \emph{Universal $1$-Lipschitz stability:} Every frame update satisfies $\|I+\Delta_f\|\le 1$ and $\|H_f\|_2 \le \|H_{f-1}\|_2 + \|A_f\|_2$, bounding state norm growth linearly with horizon length and preventing exponential amplification of polynomial approximation error.
  \item \emph{Single-frame retention without rigidity:} Under explicit Euler ($\Pr(R{=}0)=0$), a single high-energy frame can annihilate a state direction completely. Exact flow and \mbox{P4-D} lower-bound every single-frame transition eigenvalue by $\Pr(R{=}0)\approx e^{-1}$, preventing one-frame erasure while allowing strong decay gates to attenuate superseded state to $\approx 5\%$ ($e^{-3}$) across three 2\,fps frames ($1.5$\,s).
\end{enumerate}

\paragraph{Parameterization, leak-free bidirectional scan, and FP32 accumulation}
Per head, normalized queries and keys are parameterized as:
\begin{equation}
  \hat q = \mathrm{RoPE}\!\bigl(\mathrm{L2}(\mathrm{ReLU}(w_q\odot q))\bigr)/\sqrt{d}, \qquad
  \hat k = \mathrm{RoPE}\!\bigl(\mathrm{L2}(\mathrm{ReLU}(w_k\odot \mathrm{conv}_4(k)))\bigr)/\sqrt{n},
  \label{eq:qk_param}
\end{equation}
where $\mathrm{conv}_4$ is a 4-parameter symmetric 7-tap depthwise temporal convolution ($[f{-}3,f{+}3]$) applied separately within memory and within the chunk. Write strength is $\beta=\sigma(W_\beta x)$, and per-channel frame decay is $g_f=\exp\bigl(-e^{a}\,\mathrm{softplus}(W_g\bar x_f+b)\bigr)\in(0,1]^d$ computed from the frame mean $\bar x_f$ via rank-128 $W_g$. Clean memory frames are scanned bidirectionally reusing $(\Delta_f,U_f)$---combining an inclusive forward state $H_f^{\mathrm{fw}}$ ($1,\dots,f$) with an exclusive backward state $H_f^{\mathrm{bw}}$ ($f{+}1,\dots,N_{\mathrm{mem}}$, initialized to zero at $N_{\mathrm{mem}}$)---and read out via $O_f=\hat Q_f(H_f^{\mathrm{fw}}+H_f^{\mathrm{bw}})$, followed by head-wise FP32 RMSNorm, SiLU output gating, and linear projection. Initializing the memory backward scan at $H_{N_{\mathrm{mem}}}^{\mathrm{bw}}=0$ prevents chunk-to-memory leakage so intra-memory outputs and $H_{N_{\mathrm{mem}}}^{\mathrm{fw}}$ cache at Step~0; across the $1{+}K$ active chunk latents ($z^0, z^{1:K}_{\sigma}$), the forward scan continues from $H_{N_{\mathrm{mem}}}^{\mathrm{fw}}$ while a local intra-chunk backward scan initializes $H_K^{\mathrm{bw}}=0$ and terminates at $z^0$ without propagating back into memory. Because $e^{N_f}$ often lies near $I$---where BF16 spacing near unity is $2^{-7}$---forming $I+\Delta_f$ in BF16 would round away gradual state updates; storing $\Delta_f=N_f P_4(N_f)$ directly and accumulating $H_f=H_{f-1}+\Delta_f H_{f-1}+U_f$ in FP32 registers matches an all-FP32 full-layer reference within $0.269\%$ forward output and $0.674\%$ gradient relative L2 error.

\subsection{Memory-Routed Sparse Attention}
\label{sec:sparse}

\paragraph{VSA/VSA2 coarse-to-fine routing}
While \deltalayer{} tracks mutable global state in fixed $d{\times}d$ per-head matrices, linear associative memory cannot preserve fine spatial textures of small objects observed minutes earlier. Every fourth DiT block (7 of 30 layers) therefore adapts the trainable coarse-to-fine block-sparse attention mechanism of VSA~\citep{zhang2025vsa} and VSA2~\citep{zhang2026improving} to our asymmetric memory--chunk layout. Tokens are partitioned into $4{\times}4{\times}4$ spatiotemporal tiles. A learned router pools queries and keys onto $2{\times}2{\times}2$ sub-cubes, averages routing scores across the eight sub-cubes of each candidate key tile, and allocates an average budget of 32 historical key tiles per query tile across the sequence. A fine branch computes softmax attention over selected tiles while a coarse branch attends over tile summaries pooled via zero-initialized per-head intra-tile softmax weights, merging via:
\begin{equation}
  O = O_{\mathrm{fine}} + \tanh(\gamma)\,O_{\mathrm{coarse}},
  \label{eq:vsa_merge}
\end{equation}
with per-token, per-head gate $\gamma$ initialized at zero ($\tanh(0)=0$).

\paragraph{Step-0 route caching across denoising steps}
To maintain causal memory--chunk decoupling, only clean historical memory keys enter sparse tile routing: memory queries attend solely within memory, chunk queries attend densely within the active chunk alongside their routed memory tiles, and padded leading slots are masked per token. During inference, intra-memory projections, intra-memory attention outputs, and target-to-memory tile routes are computed once at Step~0 of each chunk and held fixed across all remaining denoising steps of that chunk (Steps~1--24 for Base 5B; Steps~1--2 for Streaming 5B), perturbing single-step velocity loss by $\le 0.01\%$ and single-chunk latents by $\le 0.1\%$ while keeping cached denoising cost $O(1)$ in history length (\cref{sec:infra_streaming}). At Step~0 of each subsequent chunk in closed-loop rollouts, target-to-memory tile selection refreshes in place inside pre-allocated graph buffers.

\subsection{Progressive Pre-Training}
\label{sec:training_pretrain}
\label{sec:pretrain}

Training a 5B hybrid linear--sparse video backbone from scratch would forfeit the visual and geometric priors encoded in pretrained video diffusion transformers~\citep{ghafoorian2026attention,huang2026linvideo,ghafoorian2026rehyat}. Foundation pre-training therefore proceeds through two phases (\cref{tab:stages}): \emph{prior-preserving \distillname{}} (Stages~C0--C2), which adapts Wan2.2-TI2V-5B~\citep{wan2025wan} into an action-conditioned dense teacher and transfers both its layer representations and guidance contrast into \archname{}; followed by \emph{teacher-free capability-scaled flow matching} (Curriculum~I--III, \cref{tab:supp_phases}), which scales the hybrid backbone up to 2{,}048 memory frames across \wmdataname{}.

\begin{table}[!ht]
  \centering
  \caption{\textbf{Foundation pre-training stages.} Each stage initializes from the preceding checkpoint. FM denotes velocity flow matching~\eqref{eq:fm_loss}.}
  \label{tab:stages}
  \small\setlength{\tabcolsep}{6pt}\renewcommand{\arraystretch}{1.14}
  \begin{tabularx}{\textwidth}{>{\raggedright\arraybackslash}p{0.39\textwidth} l >{\raggedright\arraybackslash}X}
    \toprule
    \textbf{Pre-Training Stage} & \textbf{Trainable Scope} & \textbf{Objective} \\
    \tablegroup{3}{Phase 1: Prior-Preserving Dense-to-Hybrid Conversion (Calibrated Core Pool)} \\
    Stage C0: Action-conditioned dense teacher & All 30 dense blocks & Flow matching~\eqref{eq:fm_loss} \\
    Stage C1: Layer-wise \deltalayer{} alignment & 23 \deltalayer{} layers & Per-layer relative $\ell_1$ to Stage-C0 attention \\
    Stage C2: Output \& guidance distillation & Full hybrid backbone & FM + teacher velocity + guidance differential~\eqref{eq:supp_distillation} \\
    \tablegroup{3}{Phase 2: Teacher-Free Capability-Scaled Flow Matching (\cref{tab:supp_phases})} \\
    \oursrow \textbf{Curriculum I--III scaling} & \textbf{Full hybrid backbone} & \textbf{Flow matching~\eqref{eq:fm_loss} up to 2{,}048 frames} \\
    \bottomrule
  \end{tabularx}
\end{table}

\paragraph{Phase 1: Prior-preserving \distillname{} (Stages C0--C2)}
Starting from Wan2.2-TI2V-5B with all 30 dense attention blocks intact, we attach the zero-initialized action-injection layers~\eqref{eq:cam}--\eqref{eq:hand} and identity-initialized residual adapters, supply the fixed empty-prompt embedding, and train all parameters under \cref{eq:fm_loss} on calibrated XR and teleoperation trajectories to form an action-conditioned dense teacher (\emph{Stage~C0}). We initialize the hybrid student directly from Stage-C0 weights---including $Q,K,V,O$ projections in the 23 converted layers---and execute conversion in two distillation steps:
\begin{enumerate}
  \item \textbf{Layer-wise alignment (Stage~C1):} Only the 23 \deltalayer{} blocks train while the 7 sparse blocks and surrounding layers remain frozen, minimizing per-layer relative $\ell_1$ discrepancy against Stage-C0 attention outputs (normalized separately over valid memory and target chunk tokens) to localize linear-attention conversion error.
  \item \textbf{Joint output and guidance-differential distillation (Stage~C2):} Unfreezing all 30 blocks co-adapts the hybrid backbone globally under:
  \begin{equation}
    \mathcal{L}_{\mathrm{FM}} + \|v - v_{T}\|^{2} + \lambda\,\|(v - v^{-}) - (v_{T} - v_{T}^{-})\|^{2},
    \label{eq:supp_distillation}
  \end{equation}
  where $v, v_T$ denote empty-prompt velocity predictions, $v^{-}, v_T^{-}$ denote predictions conditioned on Wan2.2's negative prompt (excluding boundary $z^0$), and $\lambda$ ramps linearly from $0$ to $1$. Matching the unscaled prompt differential $(v_T - v_T^{-})$ preserves the dense teacher's conditioning contrast across the converted layers during linearization; both the dense teacher and the negative-prompt pass are retired after Stage~C2, and Phase~2 adapts the empty-prompt branch directly for single-pass guidance-free (CFG $=1.0$) inference.
\end{enumerate}

\paragraph{Phase 2: Capability-scaled flow matching (Curriculum I--III)}
Without dense-teacher memory overhead, teacher-free flow matching~\eqref{eq:fm_loss} scales up to 2{,}048 memory frames across three progressive data stages (\cref{tab:supp_phases}): \emph{Curriculum~I} grounds hand--eye coordination and metric ego-motion on calibrated XR headsets, smart glasses, and bimanual teleoperation rigs; \emph{Curriculum~II} replaces broad warm-up teleoperation pools with high-precision studio captures while adding verified monocular manipulation and 3D scene roaming ($5:1$ interaction~:~roaming); and \emph{Curriculum~III} adds mobile AR manipulation and physical-dynamics trajectories under the final 75:15:10 capability mixture (\cref{tab:data_corpus}). Each batch is homogeneous in data category, resolution bucket, and power-of-two memory bin, with micro-batch size scaled inversely with bin length under a deterministic weighted-fair-queueing sampler. Non-gate 2D weights use orthogonalized Muon~\citep{jordan2024muon} (\cref{sec:ablation}), while gating projections and 1D parameters use AdamW~\citep{loshchilov2019decoupled} (Appendix~\ref{app:hyperparams}).

\begin{table}[!ht]
  \centering
  \caption{\textbf{Three-stage flow-matching capability curriculum.} $^{a}$Broad warm-up teleoperation tier replaced by studio captures; verified monocular manipulation and 3D scene roaming added ($5:1$ interaction~:~roaming). $^{b}$Interaction~:~roaming~:~physical dynamics.}
  \label{tab:supp_phases}
  \small\setlength{\tabcolsep}{6pt}\renewcommand{\arraystretch}{1.14}
  \begin{tabularx}{\textwidth}{l >{\raggedright\arraybackslash}X l}
    \toprule
    \textbf{Curriculum Stage} & \textbf{Active Data Categories} & \textbf{Target Mixture} \\
    \midrule
    I. Kinematic Grounding & Calibrated head-mounted XR, smart glasses, \& bimanual teleoperation & Calibrated interaction \\
    II. Open-Scene \& Roaming & High-precision XR/studio $+$ verified monocular manipulation \& 3D roaming$^{a}$ & 5 : 1 \\
    \oursrow \textbf{III. Capability-Balanced Scaling} & \textbf{All curated categories incl.\ mobile AR \& physical dynamics (\cref{tab:data_corpus})} & \textbf{75 : 15 : 10}$^{b}$ \\
    \bottomrule
  \end{tabularx}
\end{table}

\section{Post-Training}
\label{sec:training}
\label{sec:posttrain}

Following Curriculum~III (\cref{sec:pretrain}), we continue 25-step flow-matching post-training on focused distributions targeting long-horizon occlusion recall and contact-rich rigid-body dynamics, and consolidate the resulting specialists in weight space via norm-preserving weight merging~\citep{wortsman2022modelsoups} to obtain \textbf{\method{} Base 5B}. Interactive deployment introduces two further requirements: generating each $533.3$\,ms chunk in under $533.3$\,ms without closed-loop drift, and bounding active GPU memory once live sessions exceed working-slot capacity. We address them through \posttrainname{} closed-loop distillation into \textbf{\method{} Streaming 5B} (\cref{sec:training_realtime}) and architecture-aligned two-tier context paging (\cref{sec:training_context}).

\subsection{\posttrainname{}: Closed-Loop Streaming Post-Training}
\label{sec:training_realtime}

Consider a hand closing around a cup just as one video chunk ends. In the next chunk the hand rises. Whether the cup rises with it depends on the contact that the model generated a few frames earlier. We encode the last frame as the next boundary condition $z^0$ and add observations to visual memory $\mathcal{M}$ at 2\,fps. A missed grasp can therefore affect both the next movement and what the model recalls when the user looks back.

\begin{figure}[!t]
  \centering
  \includegraphics[width=\textwidth]{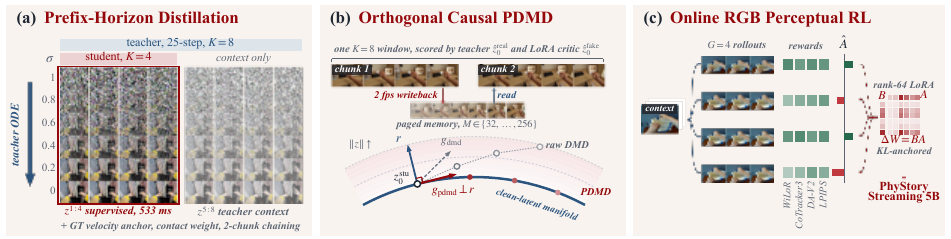}
  \caption{\textbf{How \posttrainname{} trains across chunk boundaries.} \emph{(a)} The teacher denoises eight target latents and supervises the student on the first four. \emph{(b)} The student generates two four-latent chunks, updating memory between them. The teacher and critic score the pair together, and we project the update away from the critic--student residual. \emph{(c)} Four rollouts from the same context provide relative rewards for contact, motion, depth, and background stability.}
  \label{fig:streaming_pipeline}
\end{figure}

\paragraph{Two predictions in 32 frames}
At 30\,fps, a 32-frame prediction requires just over a second of future head and hand motion. We halve the lookahead to 16 frames ($K{=}4$, $533.3$\,ms), so the model can incorporate a new action sequence halfway through the original window. The model now crosses chunk boundaries twice as often. To cover the same 32 frames, \method{} Streaming 5B uses $2\times3=6$ network evaluations, down from 25. \posttrainname{} trains the model for this shorter horizon, then for three-step generation on its own history, and finally for the quality of the interaction in the decoded video (\cref{fig:streaming_pipeline}).

\paragraph{S1. Prefix distillation at 25 steps}
We first shorten the prediction horizon while keeping both teacher and student at 25 denoising steps. Running the frozen teacher on just four latents changes its velocity predictions near the end of the window. The fourth latent, normally halfway through the video window, is now its endpoint.

We run the teacher on all eight latents and take the prefix of its denoising trajectory. At noise level $\sigma$, only the first four positions $z_{\sigma,T}^{1:4}$ of the teacher trajectory $z_{\sigma,T}^{1:8}$ supervise the student. The remaining four provide context for the teacher alone. Consider the grasp again. The teacher predicts both the closing fingers and the subsequent lift in one window. The student learns the closing motion from that prediction, then takes a new set of head and hand inputs before generating the lift.

We anchor the student to the ground-truth flow velocity in \cref{eq:fm_loss}, give extra weight to hand--object contact regions, and chain two student chunks so that the second starts from a generated boundary.

\paragraph{S2. Projected distribution matching across two chunks}
We now reduce the student to three denoising steps (3 NFE) at $\sigma\in\{1.00,0.80,0.34\}$ with $\text{CFG}=1.0$. We use Self-Forcing~\citep{huang2025self} to generate two successive chunks. After the first, we update $z^0$, write observations to $\mathcal{M}$ at 2\,fps, and rebase the camera and hand inputs for the next chunk. The teacher and critic score the concatenated pair as a single $K{=}8$ sequence.

Let $c_i=(z_i^0,\mathcal{M}_i)$ be the visual context at the start of chunk $i$, $a_i$ the corresponding action sequence, and $S_\theta$ the three-step student. The operator $W$ updates the boundary latent and the memory after the first chunk. Omitting the sampling noise, we form the scoring sequence as follows.
\[
  x_1=S_\theta(c_1,a_1),\qquad
  c_2=W(c_1,x_1,a_1),\qquad
  x_2=S_\theta(c_2,a_2),\qquad
  x_{1:2}=[x_1\,\Vert\,x_2].
\]
Here $x_i$ contains four target latents and $\Vert$ denotes temporal concatenation. Through $c_2$, the student sees the hand and object configuration it generated at the end of $x_1$.

S1 takes a short target from a long teacher trajectory. S2 assembles a long trajectory from two short student predictions. Scoring the two chunks together matters for a grasp. A hand closing around a cup and a hand rising empty can each look plausible in isolation. Seen together, the two chunks reveal the error if the fingers have already closed securely around the cup.

With standard distribution matching distillation (DMD)~\citep{yin2024one,yin2024improved}, we observed a gradual increase in latent norms and increasingly saturated colors over repeated writebacks. To see how this feedback enters the update, let $z_0^{\mathrm{stu}}$ be the student's clean prediction. On the re-noised sequence, the frozen teacher and a rank-64 LoRA~\citep{hu2022lora} critic produce denoised estimates $\hat z_0^{\mathrm{real}}$ and $\hat z_0^{\mathrm{fake}}$. Their difference defines the DMD gradient $g_{\mathrm{dmd}}\propto\hat z_0^{\mathrm{fake}}-\hat z_0^{\mathrm{real}}$. We isolate the part of this gradient that lies along the residual between the critic and the student, $r=\hat z_0^{\mathrm{fake}}-z_0^{\mathrm{stu}}$.

A sequence-wide projection can miss this feedback. For example, if the inner products of the gradient and residual on two successive frames are equal in magnitude and opposite in sign, they cancel over the pair. The projection would then leave both gradients unchanged. We therefore apply projected distribution matching (PDMD) to each latent frame independently,
\begin{equation}
  g_{\mathrm{pdmd}} = g_{\mathrm{dmd}} - \frac{\langle g_{\mathrm{dmd}}, r\rangle}{\|r\|_2^2 + \epsilon}\,r,
  \label{eq:pdmd_ortho}
\end{equation}
with $\epsilon=10^{-8}$. The projection leaves the component perpendicular to $r$ intact and scales the parallel component by $\epsilon/(\|r\|_2^2+\epsilon)$. This suppresses the feedback that amplifies the residual over repeated writes while retaining the rest of the teacher signal.

We update all student parameters and train the LoRA critic on a faster time scale (\cref{tab:posttrain_hyperparams}). We anchor the flow down to $\sigma_{\min}=0$, enforce velocity continuity across the boundary, and retain the contact weights from S1. We sample working memory budgets $M\in\{32,64,128,160,256\}$ under the paging policy in \cref{sec:training_context}. This exposes the student to the gaps in its own history that arise during streaming.

\paragraph{S3. Perceptual reinforcement learning on decoded video}
A stable rollout can still show fingers sliding past the cup or a small object disappearing behind the hand. These errors affect few pixels, yet they change the outcome of the interaction. In S3 we use critic-free online DiffusionNFT~\citep{zheng2025diffusionnft} to compare $G{=}4$ decoded rollouts from the same conditioning sequence. We balance one-chunk and two-chunk examples so that training covers both the instant of contact and the motion that follows it.

When the hand lifts the cup, the cup should move with it and the table should stay in place. The rewards measure both effects. WiLoR~\citep{potamias2025wilor} measures hand and held-object consistency. CoTracker3~\citep{karaev2024cotracker3} tracks whether motion continues smoothly as the hand lifts. Depth Anything~V2~\citep{yang2024depth} measures depth consistency up to an affine transformation, and AlexNet LPIPS~\citep{zhang2018unreasonable} measures how stable the background remains as the foreground moves.

We use the relative rewards within each group to update rank-64 LoRA adapters on 203 attention and feed-forward projections (123.1M trainable parameters). A KL penalty keeps the policy close to the S2 reference. We detach the 2\,fps memory writes and backpropagate through one sampled denoising transition. The reward can thus reflect a two-chunk interaction while only one transition requires a computation graph. With the reward models running off the training GPU, S3 peaks at 24.6\,GiB per GPU (\cref{sec:infra_rl}). We merge the adapters' exponential moving average into the FP32 master weights to obtain \method{} Streaming 5B.

\paragraph{Streaming configuration}
Training and serving use stateless single-frame VAE encoding in BF16 for the 2\,fps memory stream. Each archived frame can be encoded independently of the previous chunk's temporal cache. This avoids drift from reusing the VAE cache at chunk boundaries and reduces single-frame encoding time by 21\% relative to stateful encoding. We evaluate how often the model completes a revealing action and what it recovers afterward in \cref{sec:eval_results}, and measure the time to generate each 16-frame chunk in \cref{sec:eval_efficiency}.

\subsection{Architecture-Aligned Real-Time Context Paging}
\label{sec:training_context}

\begin{figure}[!htbp]
  \centering
  \includegraphics[width=\textwidth]{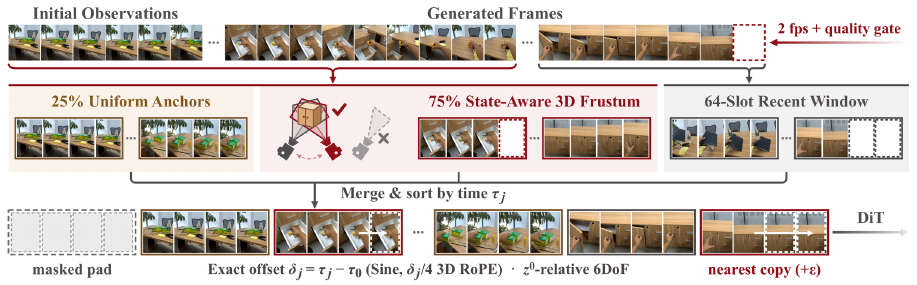}
  \caption{\textbf{Architecture-aligned real-time context paging.} \emph{Top:} Initial observations and generated frames passing a 2\,fps quality gate accumulate in an append-only session archive. \emph{Middle:} Beyond $M$ slots, the two-tier allocator retains a 64-slot contiguous recent window alongside 96 or 192 distant slots split across 25\% uniform timeline anchors and 75\% state-aware 3D frustum selection in four-frame atomic blocks. \emph{Bottom:} Retained blocks are merged and sorted by source timestamp $\tau_j$, left-padded in masked four-frame units when underfull, and completed within partial blocks via nearest-frame copies ($+\varepsilon$ subframe offset) while preserving exact offsets $\delta_j=\tau_j-\tau_0$ and $z^0$-relative 6DoF poses.}
  \label{fig:context_paging}
\end{figure}

\paragraph{Separating foundation causal learning from runtime slot eviction}
On offline benchmarks in \cref{sec:evaluation}, \method{} Base 5B evaluates its unpruned chronological window up to 2{,}048 frames directly, whereas \method{} Streaming 5B operates under a bounded active working set of $M\in\{160,256\}$ frame slots so Step-0 prefill stays within the $533.3$\,ms real-time chunk budget across arbitrarily long sessions. Analogous to page eviction in virtual memory and KV-cache management in language models~\citep{kwon2023efficient}, we separate an append-only 2\,fps session archive in device memory from the active DiT slot buffer (\cref{fig:context_paging}). Unlike pre-training retrieval heuristics (\cref{sec:intro_motivation})---which permanently discard off-frustum action chains during representation learning---foundation pre-training never uses paged contexts. At serving time, once session history exceeds $M$ frames, context paging acts strictly as a slot-eviction allocator deciding which archive blocks remain resident in bounded working memory while preserving contiguous recent actions, global timeline anchors, and chronological ordering; Stage~S2 merely exposes the 3-step student to the resulting timestamp gaps.

\paragraph{Four-frame block alignment and two-tier chronological packing}
The paging granularity is dictated by the backbone's temporal operators: the seven VSA2 layers group memory into $4{\times}4{\times}4$ routing tiles over fixed four-slot boundaries \texttt{[0..3]}, \texttt{[4..7]}, \dots{} (\cref{sec:sparse}), while the 23 \deltalayer{} layers apply symmetric 7-tap key convolutions ($\mathrm{conv}_4$, \cref{eq:qk_param}). Evicting single frames at arbitrary offsets would mix unrelated intervals inside one VSA2 routing tile. We therefore partition the 2\,fps session archive into non-overlapping four-frame atomic blocks. Once session length exceeds $M$ slots, active capacity splits into two tiers (\cref{fig:context_paging}):
\begin{itemize}
  \item \textbf{Contiguous recent window (64 slots):} The latest 16 consecutive blocks ($\approx 32$\,s) are always retained to preserve ongoing bimanual manipulation chains and immediate occlusion transitions.
  \item \textbf{Coverage-allocated distant pool (96 slots at $M{=}160$; 192 slots at $M{=}256$):} One quarter (25\%) of distant blocks are reserved as uniformly spaced global-timeline anchors, while the remaining 75\% prioritize archive blocks by 3D frustum co-visibility and camera proximity to the upcoming chunk, favoring updated post-interaction views when multiple visits compete for slots. Because allocation is recomputed transiently from the append-only archive at each chunk, evicted blocks become available again whenever the camera returns to an earlier workspace region.
\end{itemize}
Retained blocks from both tiers are merged and re-sorted by source timestamp before entering the DiT, keeping each frame's true temporal offset $\delta_j=\tau_j-\tau_0$ and $\delta_j/4$ RoPE index (\cref{sec:memory}) with 6DoF poses rebased to $z^0$ (left-padded in masked four-frame blocks when underfull, with partial blocks completed via nearest-frame copies carrying a $+\varepsilon$ subframe offset). On a 100-case long-horizon development subset with histories up to 512 frames scored by the two-stage LotusTea-Bench VLM memory judge (\cref{tab:context_paging}), two-tier eviction at $M{=}160$ recovers long-horizon recall on distant pre-eviction states ($71.67$ vs.\ $8.77$ for pure FIFO and $32.42$ for a 124-recent/36-covisible split) and matches the 512-slot un-evicted reference within subset variance ($75.10$ vs.\ $74.69$).

\begin{table}[!htbp]
  \centering
  \caption{\textbf{Slot-eviction policy ablation at $M{=}160$ active slots} on a 100-case long-horizon development subset (histories up to 512 frames at 2\,fps, scored by the two-stage LotusTea-Bench VLM judge) using the 3-NFE streaming student against the 512-slot un-evicted chronological reference. Long-Horizon Recall scores targets last observed $>80$\,s before reveal (outside a 160-slot FIFO window).}
  \label{tab:context_paging}
  \small\setlength{\tabcolsep}{6pt}\renewcommand{\arraystretch}{1.14}
  \begin{tabularx}{\textwidth}{>{\raggedright\arraybackslash}X c c c}
    \toprule
    \textbf{Slot-Eviction Policy} & \textbf{Active Slots} & \textbf{Overall Memory} $\uparrow$ & \textbf{Long-Horizon Recall} $\uparrow$ \\
    \midrule
    Un-Evicted Chronological Reference & 512 & 74.69 & -- \\
    \midrule
    Pure FIFO (Most Recent Only) & 160 & 64.56 & 8.77 \\
    Wide Recent (124 Recent + 36 Co-Visible Distant) & 160 & 67.90 & 32.42 \\
    \oursrow \textbf{Two-Tier Chronological (64 Recent + 96 Timeline/Co-Visible)} & \textbf{160} & \textbf{75.10} & \textbf{71.67} \\
    \bottomrule
  \end{tabularx}
\end{table}

\section{Infrastructure}
\label{sec:infra}

Each stage of \method{}'s lifecycle presents a distinct systems bottleneck: pre-training must scale hybrid attention and orthogonalized optimization over $>160\text{k}$-token sequences; post-training must co-schedule multiple 5B model roles, multi-chunk rollouts, and perceptual reward models on one accelerator; and interactive serving must sustain sub-second chunk generation in unquantized BF16. We address all three under a unified runtime spanning NVIDIA Blackwell/Hopper (B200, B300, H100) and Moore Threads MTT~S5000 (MUSA, 80\,GiB HBM) across pre-training (\cref{sec:infra_pretrain}), post-training (\cref{sec:infra_rl}), real-time streaming (\cref{sec:infra_streaming}), and native MUSA execution (\cref{sec:infra_musa}).

\subsection{Pre-Training Systems}
\label{sec:infra_pretrain}

\paragraph{HSDP, node-local Muon, and balanced bin scheduling}
Foundation pre-training runs on a multi-node B200 cluster under Hybrid Sharded Data Parallelism (HSDP), sharding parameters and optimizer states via FSDP2~\citep{zhao2023pytorch} within each NVLink node while replicating across nodes. Assigning each non-gate 2D weight matrix exclusively to one owning rank inside its node keeps Muon's~\citep{jordan2024muon} Newton--Schulz orthogonalization strictly intra-node, confining inter-node traffic to gradient all-reduce. Because memory horizons vary from 32 to 2{,}048 frames, grouping each global step homogeneously by data category, resolution bucket, and power-of-two memory bin (\cref{sec:training_pretrain}) mitigates rank stragglers. Stream projections run in BF16 while master weights, recurrent \deltalayer{} states, and chunk scans remain in FP32.

\paragraph{Blackwell long-context kernels}
Two custom kernels remove the quadratic cost of $>160\text{k}$-token vision-native training while preserving exact model semantics:
\begin{itemize}
  \item \textbf{Fused \deltalayer{} \mbox{P4-D} kernel:} Because the final two matrix products of \mbox{P4-D}~\eqref{eq:p4d} share their left operand, our kernel fuses them into one wide tensor-core GEMM and keeps each value column's FP32 state resident in registers across the bidirectional scan. Over a full DiT block (forward and backward) at 512 frames on B300, \mbox{P4-D} adds only 2.5\% runtime overhead over explicit scalar-gate Euler (53.6\,ms vs.\ 52.3\,ms; per-channel KDA Euler quality comparison in \cref{sec:ablation}).
  \item \textbf{Memory-routed sparse attention:} Building on VSA/VSA2~\citep{zhang2025vsa,zhang2026improving}, our CuTe kernel executes coarse routing and tile-score reduction on chip without materializing quadratic score matrices in HBM, using contention-free indexing for backward accumulation. A single sparse layer runs $4.1$--$4.4\times$ faster than dense FlashAttention-4 at 512 frames on B300; at 2{,}048 frames on B200, our top-$k$ sparse kernel benchmark reaches $5.18\times$ forward and $8.08\times$ forward+backward layer speedup (\cref{app:infra}).
\end{itemize}

\subsection{Post-Training Systems}
\label{sec:infra_rl}

Distilling a 25-step foundation teacher into \method{} Streaming 5B via Self-Forcing distribution matching and online reinforcement learning (\cref{sec:training_realtime}) requires co-resident execution of student, EMA weights, frozen teacher/KL reference, and auxiliary critic models alongside multi-chunk rollouts, VAE decoding, and four perceptual reward networks within an 80\,GiB per-GPU memory envelope.

\paragraph{Shared-weight multi-role orchestration}
A thin hardware-abstraction layer dispatches post-training workloads symmetrically to CUDA (CuTe/NCCL) or MUSA (TileLang~\citep{wang2025tilelang} SQMMA/MCCL), updating rank-64 LoRA adapters in FP32 master precision while base weights remain in BF16 and \deltalayer{} recurrences in FP32. Three mechanisms avoid multi-GPU model sharding during online rollouts: (i)~disabling LoRA branches evaluates the frozen teacher or KL reference policy directly on the shared base weights without duplicating backbone parameters; (ii)~prefix denoising steps and earlier rollout chunks execute under cached no-gradient inference with detached 2\,fps writebacks, activating autograd on a single sampled transition step so only one computation graph stays live regardless of rollout depth; and (iii)~decoded RGB chunks are scored by an off-GPU reward service, holding Stage-S3 online RL peak memory to 24.6\,GiB per GPU and leaving ample headroom for unsharded multi-chunk rollouts.

\subsection{Real-Time Streaming Engine}
\label{sec:infra_streaming}
\label{sec:infra_blackwell}

\begin{figure}[!htb]
  \centering
  \includegraphics[width=\textwidth]{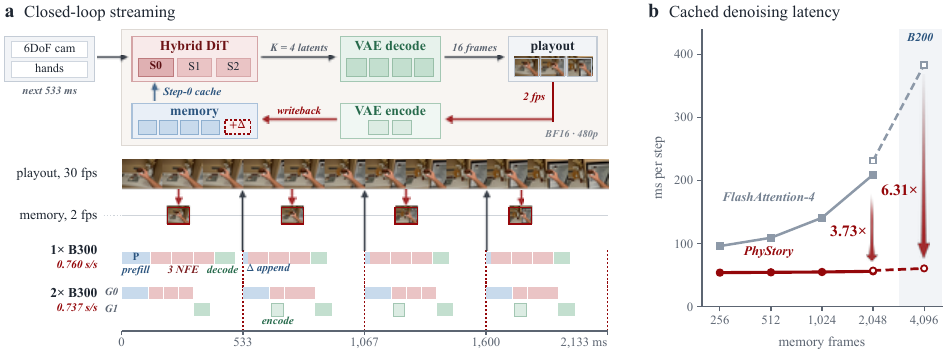}
  \caption{\textbf{Streaming pipeline and Step-0 cached scaling.} (a)~Closed-loop chunk execution flow (P: Step-0 prefill, $\Delta$: incremental update) and single- vs.\ dual-B300 serving timelines. (b)~Per-step cached denoising latency vs.\ memory length for \method{} Base 5B (2\,fps).}
  \label{fig:infra_streaming}
  \label{fig:efficiency}
\end{figure}

\paragraph{Step-0 caching and horizon scaling}
Because clean chronological memory never attends to noisy target latents, the inference engine encodes memory once at Step~0 of each chunk and caches all \deltalayer{} states, intra-memory sparse outputs, and Step-0 sparse tile routes across the chunk's remaining denoising steps (Steps~1--24 for Base 5B; Steps~1--2 for Streaming 5B) inside pre-allocated CUDA Graphs (\cref{sec:sparse}). As shown in \cref{fig:infra_streaming}(b) and \cref{tab:infra_latency}, cached denoising latency remains nearly flat at 54.1--56.2\,ms/step from 256 to 2{,}048 memory frames on B300 ($3.73\times$ faster than dense FlashAttention-4 at 2{,}048 frames, reducing peak VRAM by 34.7\%) and holds at 60.8\,ms/step in an extrapolated 4{,}096-frame systems scaling test on B200 ($6.31\times$ faster, $-35.1\%$ VRAM), while Step-0 prefill scales linearly with active slot count.

\begin{table}[!t]
  \centering
  \caption{\textbf{Step-0 cached hybrid scaling versus dense FlashAttention-4} for \method{} Base 5B ($K{=}8$, 25-step, DiT-only, unquantized BF16 with FP32 \deltalayer{} chunk scans at $480{\times}640$). Dense FA4 baselines appear in parentheses; cached step reports the median across Steps~1--24, and chunk totals include Step-0 prefill, 24 cached steps, and per-chunk boundary/action setup and Step-0 sparse-route indexing. $^{\dagger}$Extrapolated systems scaling test beyond the 2{,}048-frame pre-training horizon. End-to-end 3-NFE streaming latencies appear in \cref{tab:pareto}.}
  \label{tab:infra_latency}
  \label{tab:supp_decode_speed}
  \footnotesize\setlength{\tabcolsep}{5.5pt}\renewcommand{\arraystretch}{1.18}
  \begin{tabularx}{\textwidth}{@{} >{\raggedright\arraybackslash}X c c c c c c @{}}
    \toprule
    \textbf{Hardware} & \textbf{Memory} & \textbf{Cached Step} & \textbf{Step-0 Prefill} & \textbf{Chunk Total} & \textbf{Step / Chunk} & \textbf{Peak VRAM} \\
    & (frames) & (ms) $\downarrow$ & (ms) $\downarrow$ & (s) $\downarrow$ & \textbf{Speedup} $\uparrow$ & (GiB) $\downarrow$ \\
    \midrule
    1$\times$ B300 & 256 & \textbf{54.1} {\scriptsize(96.2)} & \textbf{327} {\scriptsize(382)} & \textbf{1.74} {\scriptsize(2.73)} & 1.78$\times$ / 1.56$\times$ & \textbf{16.7} {\scriptsize($-16.9\%$)} \\
    1$\times$ B300 & 512 & \textbf{54.6} {\scriptsize(109.4)} & \textbf{573} {\scriptsize(885)} & \textbf{2.02} {\scriptsize(3.55)} & 2.01$\times$ / 1.76$\times$ & \textbf{21.5} {\scriptsize($-24.9\%$)} \\
    1$\times$ B300 & 1{,}024 & \textbf{55.1} {\scriptsize(141.1)} & \textbf{1{,}118} {\scriptsize(2{,}471)} & \textbf{2.60} {\scriptsize(5.88)} & 2.56$\times$ / 2.26$\times$ & \textbf{31.4} {\scriptsize($-31.5\%$)} \\
    \oursrow 1$\times$ B300 & 2{,}048 & \textbf{56.2} {\scriptsize(209.4)} & \textbf{2{,}271} {\scriptsize(7{,}951)} & \textbf{3.82} {\scriptsize(13.04)} & \textbf{3.73$\times$ / 3.41$\times$} & \textbf{52.2} {\scriptsize($-34.7\%$)} \\
    1$\times$ B200 & 2{,}048 & \textbf{57.4} {\scriptsize(231.6)} & \textbf{2{,}457} {\scriptsize(9{,}016)} & \textbf{4.06} {\scriptsize(14.62)} & 4.04$\times$ / 3.60$\times$ & \textbf{50.6} {\scriptsize($-36.7\%$)} \\
    1$\times$ B200 & 4{,}096$^{\dagger}$ & \textbf{60.8} {\scriptsize(383.6)} & \textbf{5{,}168} {\scriptsize(31{,}542)} & \textbf{6.93} {\scriptsize(40.76)} & \textbf{6.31$\times$ / 5.89$\times$} & \textbf{96.2} {\scriptsize($-35.1\%$)} \\
    \bottomrule
  \end{tabularx}
\end{table}

\paragraph{Serving topologies and chunk-horizon closed-loop execution}
Live serving of \method{} Streaming 5B ($K{=}4$, 3-NFE, $533.3$\,ms video per chunk) runs in unquantized BF16 with stateless single-frame VAE encoding and decoding (\cref{fig:infra_streaming}a; full cross-hardware timings in \cref{tab:pareto}):
\begin{itemize}
  \item \textbf{Dual-GPU Decoupled VAE (exact per-chunk prefill):} Assigning DiT denoising (with exact per-chunk Step-0 prefill) and stateless VAE execution to two GPUs completes DiT synthesis and target RGB decoding in 393\,ms (0.737\,s/s) on $2\times$B300 at $M{=}160$ and 440--478\,ms (0.826--0.896\,s/s) on $2\times$H100 ($M\le 128$), while overlapping 2\,fps memory-writeback VAE encoding with the subsequent chunk's DiT step.
  \item \textbf{Single-GPU Epoch-Gauge ($E{=}4$ amortized prefill):} When DiT and VAE share a single GPU at $M{=}256$, unamortized Step-0 prefill plus three denoising steps and VAE decoding approaches the $533.3$\,ms chunk budget. Our Epoch-Gauge runtime amortizes full Step-0 prefill across $E{=}4$ consecutive chunks ($2.13$\,s), appending newly generated memory frames incrementally while triggering an immediate full refresh whenever camera motion exceeds $18^\circ$ rotation or $0.18$\,m translation. Because older cached slots retain their epoch-anchor coordinate frame without backward-scan updates between refreshes---relaxing the per-chunk re-anchoring of \cref{sec:memory} over bounded 4-chunk intervals---we release an optional lightweight 15-step LoRA adapter (\cref{tab:assets_contract,tab:posttrain_hyperparams}) that aligns Streaming 5B to this cache invariant, yielding 405\,ms mean chunk time (0.760\,s/s; 374\,ms / 0.701\,s/s P50) on a single B300.
\end{itemize}
Because each $K{=}4$ chunk conditions on 16 target frames of upcoming camera and hand inputs ($533.3$\,ms at 30\,fps), live closed-loop operation applies clamped, damped velocity extrapolation over the upcoming chunk window from real-time tracking streams while overlapping chunk synthesis with 30\,fps frame playout. Consequently, effective action-to-display latency includes this chunk-horizon lookahead and playout interval in addition to chunk synthesis time (\cref{sec:limitations}).

\subsection{Native MUSA Stack}
\label{sec:infra_musa}

\begin{figure}[!htbp]
  \centering
  \includegraphics[width=\textwidth]{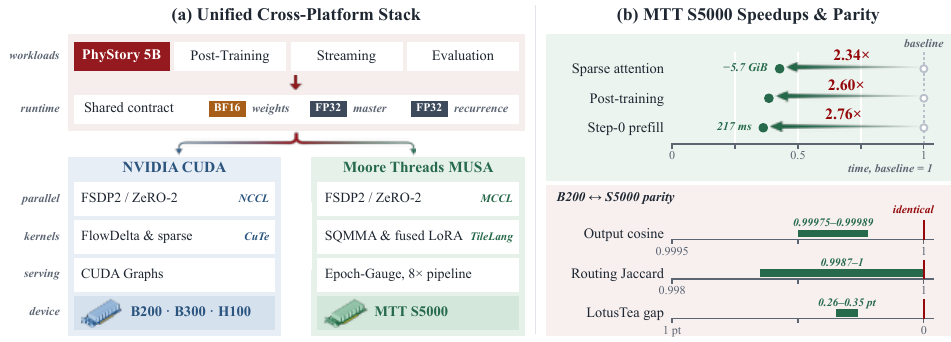}
  \caption{\textbf{Cross-platform runtime and MTT~S5000 acceleration.} (a)~Shared post-training, serving, and evaluation workflows dispatching symmetrically to CUDA and MUSA backends. (b)~Native MUSA kernel speedups and verified B200--MTT~S5000 parity.}
  \label{fig:infra_musa_stack}
\end{figure}

For cross-vendor hardware portability, our operator and runtime stack executes post-training, real-time streaming, and benchmark evaluation natively across CUDA and Moore Threads MTT~S5000 (MUSA) GPUs beneath a shared precision and memory-layout contract (\cref{fig:infra_musa_stack}a).

\paragraph{Numerical parity}
Integrating PyTorch-MUSA, muDNN, MCCL, and FSDP2/ZeRO-2 under identical FP32 recurrence and master-weight invariants (\cref{app:infra}), the 30-block backbone maintains $>0.9997$ end-to-end output cosine similarity and $\ge 0.9987$ sparse tile-routing Jaccard overlap against NVIDIA B200 across 11 length and resolution configurations, agreeing within 0.35 points on the 649-case LotusTea-Bench evaluation (\cref{fig:infra_musa_stack}b, \cref{tab:supp_musa_parity}) without hardware-specific quantization or hyperparameter retuning.

\paragraph{Native kernel acceleration and pipelined serving}
Co-designing attention and adapter kernels with MUSA hardware primitives accelerates both post-training and serving (\cref{fig:infra_musa_stack}b, \cref{tab:pareto}): (i)~a TileLang SQMMA block-sparse kernel tailored to left-padded memory bins speeds up sparse layers by $2.34\times$ while saving 5.7\,GiB peak memory; (ii)~fusing LoRA branches directly into MUSA linear kernels yields a $2.6\times$ steady-step post-training speedup; and (iii)~for serving, single-card camera-driven Epoch-Gauge accelerates Step-0 prefill by $2.76\times$ (800\,ms P50 chunk time), while scaling across one $8\times$MTT~S5000 node with parallelized DiT and pipelined VAE stages reaches a 409--450\,ms inter-chunk output cadence (0.77--0.84\,s/s throughput at 1.07--1.27\,s end-to-end pipeline latency) for bimanual 480p streaming up to $M{=}256$.

\section{Evaluation}
\label{sec:evaluation}
\label{sec:exp}

We evaluate \method{} along four questions:
\begin{itemize}
  \item \textbf{(Q1)} How accurately does \method{} track interaction-induced state updates and static scene geometry across public benchmarks (\cref{sec:eval_results})?
  \item \textbf{(Q2)} Does 3-NFE \posttrainname{} distillation preserve closed-loop world-modeling quality while achieving real-time cross-hardware streaming (\cref{sec:eval_efficiency})?
  \item \textbf{(Q3)} Does \method{} read historical visual memory causally rather than relying on scene priors or boundary-frame shortcuts (\cref{sec:eval_probes})?
  \item \textbf{(Q4)} How much does each memory-representation and hybrid-conversion component contribute under controlled ablations (\cref{sec:ablation})?
\end{itemize}

\subsection{Experimental Setup}
\label{sec:exp_setup}

\paragraph{Evaluated checkpoints}
We evaluate both released 5B checkpoints (\cref{tab:assets_contract}): \method{} Base 5B ($K{=}8$, 25 flow-matching steps, $\text{CFG}=1.0$, timestep shift $5$, unpruned 2\,fps chronological history up to 2{,}048 frames) and \method{} Streaming 5B ($K{=}4$, 3-NFE $\sigma\in\{1.00, 0.80, 0.34\}$, $\text{CFG}=1.0$, BF16 stateless VAE). All public benchmark scores for Streaming 5B are measured on the unadapted streaming weights with exact per-chunk prefill at $M{=}256$ two-tier paged slots (\cref{sec:training_realtime,sec:training_context}); serving latency profiles across exact-prefill ($M{=}160$ on $2\times$B300, $M\le 128$ on $2\times$H100, $M\le 256$ on $8\times$MTT~S5000) and single-GPU $E{=}4$ amortized-prefill ($M{=}256$ on $1\times$B300) operating modes are analyzed in \cref{sec:eval_efficiency}. Controlled ablations in \cref{sec:ablation} train matched checkpoints from shared initializations.

\begin{table}[!t]
\centering
\caption{\textbf{LotusTea-Bench results.} Mem denotes overall Memory Score ($\text{Gate}\times\text{M@P}$); sub-metrics are defined in Appendix~\ref{app:submetrics}. Baselines are reported from the official leaderboard~\citep{lotustea2026} at published decimal precision (omitting the four lowest-scoring text-control entries). \textbf{Bold}: best, \underline{underlined}: second best.}
\label{tab:lotustea_memory}
\small\setlength{\tabcolsep}{4.5pt}\renewcommand{\arraystretch}{1.14}
\resizebox{\textwidth}{!}{\begin{tabular}{lc*{12}{c}}
\toprule
 & & \multicolumn{10}{c}{\textbf{VLM-Judge}} & \multicolumn{2}{c}{\textbf{Automated}} \\
\cmidrule(lr){3-12}\cmidrule(l){13-14}
\textbf{Model} & \textbf{Size} & \textbf{Mem} $\uparrow$ & Gate $\uparrow$ & IP $\uparrow$ & Obs $\uparrow$ & M@P $\uparrow$ & Inv $\uparrow$ & App $\uparrow$ & Spa $\uparrow$ & Miss $\downarrow$ & Spur $\downarrow$ & LPIPS $\downarrow$ & MS-SSIM $\uparrow$ \\
\tablegroup{14}{Text-Control} \\
Seedance 2.5 & \raisebox{0.05ex}{\scalebox{0.78}{\faLock}} & 54.65 & 88.4 & 88.6 & \underline{99.8} & 61.79 & 64.4 & 78.2 & 57.0 & 34.6 & 4.3 & 0.426 & 0.399 \\
Seedance 2.0 & \raisebox{0.05ex}{\scalebox{0.78}{\faLock}} & 54.79 & 90.3 & 90.3 & \underline{99.8} & 60.68 & 63.1 & \underline{80.0} & 52.6 & 35.0 & 4.8 & 0.460 & 0.355 \\
Seedance 2.0 Mini & \raisebox{0.05ex}{\scalebox{0.78}{\faLock}} & 49.02 & 90.4 & 90.4 & \textbf{100.0} & 54.20 & 57.4 & 73.7 & 45.7 & 41.7 & 3.7 & 0.466 & 0.353 \\
MiniMax-H3 & 33B & 19.51 & 57.6 & 57.6 & 98.8 & 33.85 & 48.7 & 59.2 & 32.2 & 52.4 & 3.2 & 0.625 & 0.233 \\
SkyReels V3 & 14B & 13.69 & 46.1 & 46.5 & 98.6 & 29.72 & 38.7 & 57.4 & 20.8 & 60.6 & 6.2 & 0.555 & 0.267 \\
LongCat & 13.6B & 9.22 & 40.8 & 44.4 & 85.4 & 22.58 & 31.9 & 42.0 & 17.5 & 67.9 & 3.2 & 0.596 & 0.218 \\
\tablegroup{14}{Direct-Action} \\
GE-SIM & 2B & 33.68 & 52.8 & 55.8 & 76.8 & 63.79 & 75.2 & \textbf{86.2} & 65.6 & 25.6 & 3.6 & 0.239 & 0.705 \\
DreamDojo & 2B & 0.22 & 2.3 & 2.3 & 50.1 & 9.51 & 10.7 & 10.2 & 53.8 & 88.9 & 1.5 & 0.345 & 0.599 \\
\tablegroup{14}{Visual-Signal} \\
RynnWorld & 5B & 3.31 & 17.4 & 18.5 & 69.2 & 19.02 & 24.7 & 21.1 & 20.8 & 79.4 & \textbf{0.0} & 0.599 & 0.345 \\
Hand2World & 5B & 0.67 & 14.3 & 15.7 & 32.8 & 4.65 & 8.7 & 6.9 & 4.3 & 91.4 & \underline{0.2} & 0.542 & 0.303 \\
DWM & 5B & 1.28 & 4.5 & 4.6 & 93.5 & 28.76 & 35.6 & 29.3 & 27.7 & 69.4 & 1.5 & 0.623 & 0.315 \\
\midrule
\oursrow \textbf{\method{} Base 5B} & 5B & \underline{73.77} & \underline{94.45} & \underline{94.45} & \textbf{100.00} & \textbf{78.10} & \textbf{84.82} & 73.39 & \textbf{81.05} & \textbf{14.60} & 0.64 & \textbf{0.111} & \textbf{0.863} \\
\oursrow \textbf{\method{} Streaming 5B} (3-NFE) & 5B & \textbf{73.79} & \textbf{97.23} & \textbf{97.23} & \textbf{100.00} & \underline{75.89} & \underline{82.80} & 70.62 & \underline{78.63} & \underline{17.06} & 0.55 & \underline{0.117} & \underline{0.856} \\
\bottomrule
\end{tabular}}
\end{table}

\paragraph{Benchmarks and protocols}
Most world-model memory benchmarks test \emph{static scene persistence}---whether an unchanged room or object reappears after the camera turns away and returns. Under bimanual manipulation, hands relocate, enclose, or rearrange objects so that earlier views of the same location become outdated. We therefore evaluate across three complementary public benchmarks spanning 24 baseline models (protocols and sub-metrics in Appendix~\ref{app:submetrics}):
\begin{itemize}
  \item \textbf{LotusTea-Bench~\citep{lotustea2026}}, our companion public benchmark, evaluates \emph{interaction-induced state memory} across 649 session-disjoint cases over 53 task categories (histories up to 591\,s; \cref{sec:data_corpus}). After hands modify and occlude a workspace region, a revealing action is scored by a two-stage VLM judge (Pearson $r=0.92$ with human ratings) that checks interaction physics (IP) and target observability (Obs) to form a binary pass rate (Gate), then scores object inventory (Inv), appearance (App), and spatial layout (Spa) to compute gate-conditioned recall (M@P) and overall Memory Score ($\text{Mem} = \text{Gate}\times\text{M@P}$).
  \item \textbf{WorldMemBench~\citep{zhou2026worldmembench}} evaluates \emph{static 3D object persistence} across 210 single-image camera-revisit trajectories (70 each of LRLR, LRLRLR, and LRUD; 501 camera poses at 16\,fps resampled into our boundary-relative pose stream with turns up to $94^\circ$ and a blank hand canvas), measuring SAM~2~\citep{ravi2024sam2} silhouette overlap (Object Geometry) and DINOv2 similarity (Object Appearance) across revisits.
  \item \textbf{WorldOracle~\citep{duan2026worldoracle}} evaluates \emph{multi-minute hand--object causality} across 20 validation episodes of the Human Hand track (four tasks $\times$ five episodes), scoring closed-loop action-driven rollouts over Core (30\,s) and Long ($\approx 2$\,min) horizons.
\end{itemize}
Baseline scores on LotusTea-Bench and WorldMemBench come from their official published leaderboards~\citep{lotustea2026,zhou2026worldmembench}; on WorldOracle, all baselines are executed from released weights under one shared official VLM judge. Because Text-Control generators on LotusTea-Bench condition on history video and text prompts without ground-truth camera or hand reveal trajectories, pixel-aligned LPIPS~\citep{zhang2018unreasonable} and MS-SSIM~\citep{wang2003multiscale} penalize viewpoint variation for them; semantic VLM memory metrics (Mem and M@P) therefore serve as the primary cross-paradigm comparison, while LPIPS and MS-SSIM compare trajectory-conditioned models.

\subsection{Benchmark Results}
\label{sec:eval_results}
\label{sec:results}

\begin{figure}[!t]
  \centering
  \includegraphics[width=\textwidth]{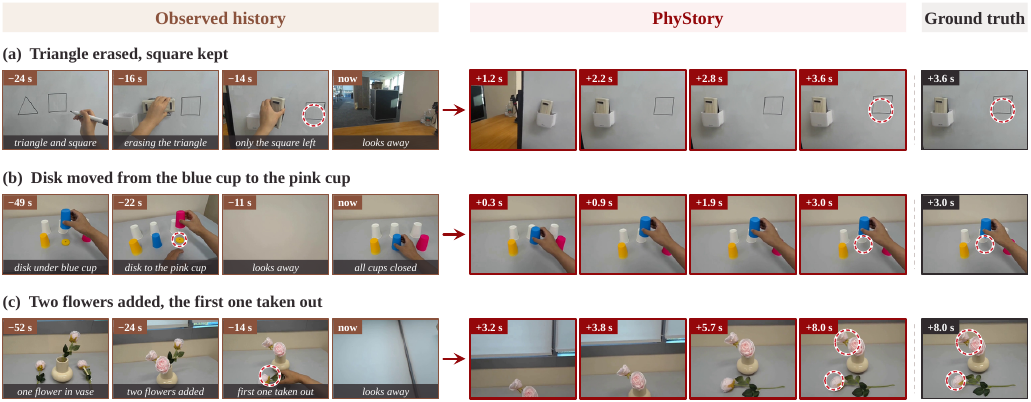}
  \caption{\textbf{Post-interaction state recall on LotusTea-Bench.} Hands modify the workspace and the altered region leaves view before generation begins. \method{} Base 5B restores the updated state left by the hands, matching the ground-truth recording (rightmost column; dashed circles indicate remembered targets).}
  \label{fig:lotustea_cases}
\end{figure}

\paragraph{Remembering what the hands changed (LotusTea-Bench)}
In \cref{fig:lotustea_cases}b, the correct prediction is an empty patch of tabletop. A yellow disk lay under the blue cup 49\,s earlier. The hand then moved the disk under a pink cup before the camera turned away. When the hand lifts the blue cup again, \method{} Base 5B leaves the spot empty. Restoring the disk from the earlier view would be a memory error.

In \cref{fig:lotustea_cases}a, the hand erases a triangle and leaves the adjacent square intact. Only the square reappears when the camera returns. In panel~c, the hand adds two flowers to a vase and takes the original one out. \method{} shows both new flowers in the vase and the original on the table.

Across 649 cases, \method{} Base 5B and Streaming 5B achieve Memory Scores of 73.77 and 73.79, respectively (\cref{tab:lotustea_memory}). Base leads Seedance~2.0 by 18.98 points and GE-SIM by 40.09. Two parts of the score explain these margins. The model must first carry out the action that exposes the target (\texttt{Gate}). The judge then scores what that action reveals (\texttt{M@P}).

For GE-SIM, the gate is a major obstacle. Even though it reaches 63.79 M@P when it reveals the target, it passes the gate in only 52.8\% of cases, compared with 94.45\% for Base and 97.23\% for Streaming. Seedance~2.0 passes 90.3\%, but often loses track of which objects remain and where they belong. Base scores 84.82 on inventory and 81.05 on spatial layout, compared with 63.1 and 52.6 for Seedance~2.0. Base also misses fewer objects (14.60\% vs.\ 35.0\%). Seedance~2.0 scores higher on appearance (80.0 vs.\ 73.39).

The nearly identical totals for Base and Streaming reflect a trade-off. Base has the highest recall once the target is visible (78.10 M@P). Streaming reaches 75.89 M@P, but passes the gate 2.78 percentage points more often. Under $\text{Mem}=\text{Gate}\times\text{M@P}$, these two effects almost exactly offset each other.

Among trajectory-conditioned models, Base and Streaming also achieve the two lowest LPIPS values (0.111 and 0.117) and the two highest MS-SSIM scores (0.863 and 0.856). \Crefrange{fig:lotustea_supp_1}{fig:lotustea_supp_4} show further examples.

\begin{table}[!t]
\centering
\caption{\textbf{WorldMemBench static object-memory results} across 210 trajectories~\citep{zhou2026worldmembench}. LRLR and LRLRLR denote two and three left--right turns; LRUD denotes left, right, up, and down turns. \textbf{Bold}: best, \underline{underlined}: second best.}
\label{tab:worldmembench}
\small\setlength{\tabcolsep}{4pt}\renewcommand{\arraystretch}{1.12}
\begin{tabularx}{\textwidth}{lc*{8}{>{\centering\arraybackslash}X}}
\toprule
 & & \multicolumn{4}{c}{\textbf{Object Geometry} $\uparrow$} & \multicolumn{4}{c}{\textbf{Object Appearance} $\uparrow$} \\
\cmidrule(lr){3-6}\cmidrule(l){7-10}
\textbf{Model} & \textbf{Size} & \textbf{Overall} & LRLR & LRLRLR & LRUD & \textbf{Overall} & LRLR & LRLRLR & LRUD \\
\midrule
HY-WorldPlay & 8B & \underline{0.761} & \underline{0.847} & \underline{0.772} & \underline{0.664} & \textbf{0.879} & \textbf{0.925} & \textbf{0.900} & \textbf{0.814} \\
LingBot World & 14B & 0.418 & 0.422 & 0.471 & 0.362 & 0.448 & 0.442 & 0.512 & 0.390 \\
LingBot World v2 & 14B & 0.506 & 0.559 & 0.542 & 0.417 & 0.564 & 0.626 & 0.576 & 0.491 \\
Evoke & 14B & 0.651 & 0.689 & 0.634 & 0.628 & 0.710 & 0.744 & 0.676 & 0.710 \\
SANA-WM & 2.6B & 0.314 & 0.303 & 0.464 & 0.175 & 0.328 & 0.311 & 0.485 & 0.186 \\
Matrix-Game 3 & 5B & 0.518 & 0.547 & 0.595 & 0.413 & 0.612 & 0.647 & 0.679 & 0.510 \\
Matrix-Game 3.5 & 5B & 0.457 & 0.501 & 0.540 & 0.329 & 0.471 & 0.510 & 0.540 & 0.363 \\
YUME & 5B & 0.449 & 0.411 & 0.590 & 0.345 & 0.531 & 0.498 & 0.686 & 0.409 \\
DreamX World & 5B & 0.491 & 0.421 & 0.592 & 0.459 & 0.569 & 0.486 & 0.688 & 0.534 \\
\midrule
\oursrow \textbf{\method{} Base 5B} & 5B & \textbf{0.793} & \textbf{0.882} & \textbf{0.826} & \textbf{0.671} & \underline{0.786} & \underline{0.846} & \underline{0.792} & \underline{0.721} \\
\bottomrule
\end{tabularx}
\end{table}

\paragraph{Revisiting a scene (WorldMemBench)}
\method{} Base 5B ranks first in Object Geometry overall (0.793) and on every camera path in WorldMemBench (\cref{tab:worldmembench}). Its score is 0.882 after two left--right turns and 0.826 after three. On the path that combines horizontal and vertical turns, Base scores 0.671. It ranks second overall in Object Appearance (0.786), behind HY-WorldPlay (0.879).

\begin{figure}[!t]
  \centering
  \begin{minipage}[c]{0.52\textwidth}
    \centering
    \captionsetup{justification=raggedright}
    \includegraphics[width=\linewidth]{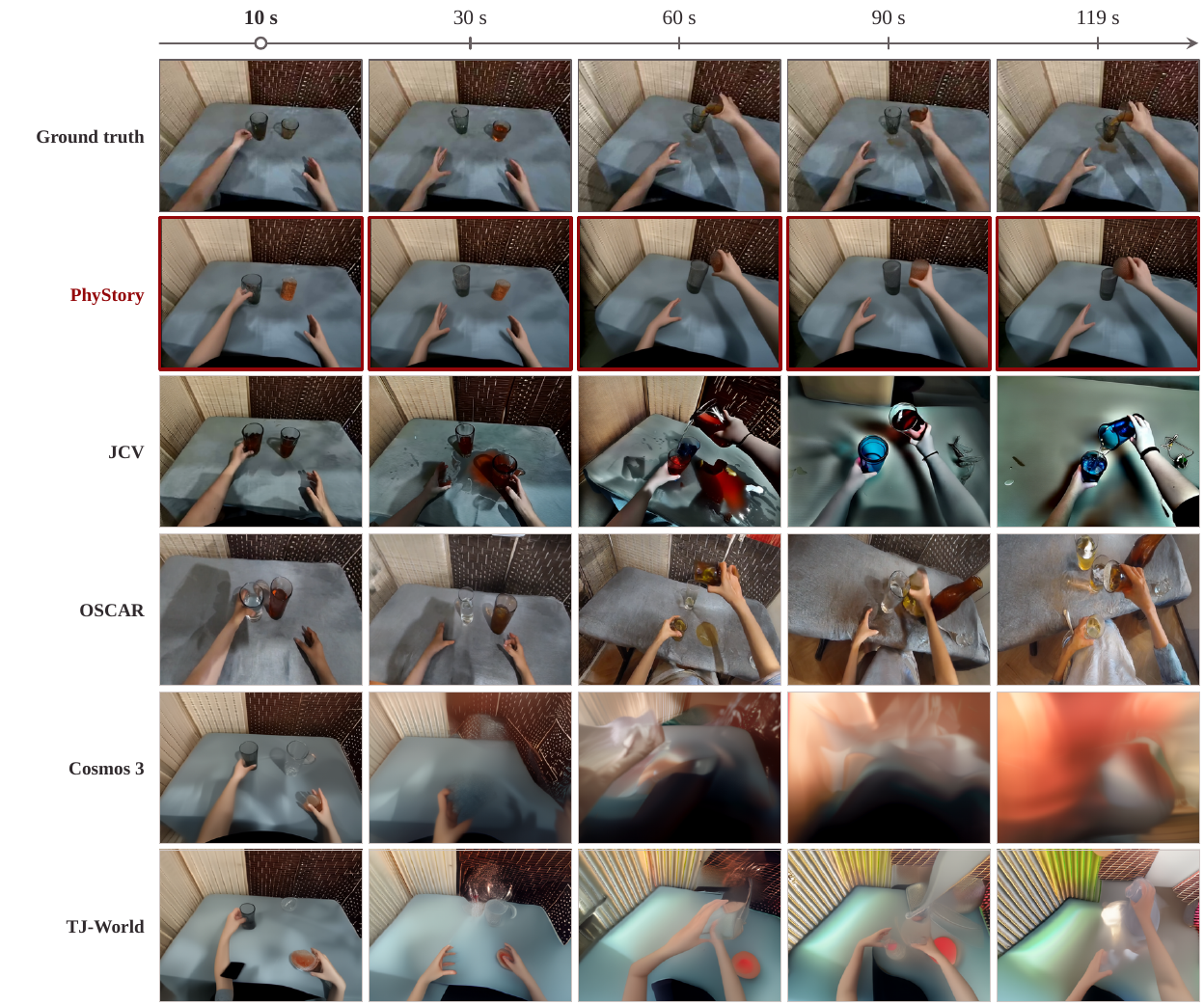}
    \captionof{figure}{\textbf{Two-minute hand-driven pouring on WorldOracle.} Conditioned on an initial frame and recorded hand trajectory, \method{} Base 5B preserves vessel identity and tabletop layout across 119\,s.}
    \label{fig:worldoracle_case}
  \end{minipage}\hfill
  \begin{minipage}[c]{0.46\textwidth}
    \centering
    \captionsetup{justification=raggedright}
    \captionof{table}{\textbf{WorldOracle Human Hand results} across 20 validation episodes under one shared official VLM judge for Core (30\,s) and Long ($\approx 2$\,min) horizons. \textbf{Bold}: best, \underline{underlined}: second best.}
    \label{tab:worldoracle}
    \footnotesize\setlength{\tabcolsep}{2.0pt}\renewcommand{\arraystretch}{1.12}
    \begin{tabularx}{\linewidth}{l*{4}{>{\centering\arraybackslash}X}}
    \toprule
    \textbf{Model} & \textbf{Overall} $\uparrow$ & Phys. $\uparrow$ & Visual $\uparrow$ & Inter. $\uparrow$ \\
    \tablegroup{5}{Core (First 30\,s)} \\
    JCV & 52.53 & 51.43 & 30.17 & \textbf{75.99} \\
    OSCAR & 51.62 & 52.36 & 35.83 & 66.68 \\
    Cosmos 3 & 36.08 & 39.29 & 26.89 & 42.05 \\
    TJ-World & 35.78 & 38.79 & 26.58 & 41.98 \\
    \oursrow \textbf{\method{} Base 5B} & \textbf{61.23} & \underline{58.05} & \textbf{50.10} & \underline{75.53} \\
    \oursrow \textbf{\method{} Streaming 5B} & \underline{60.47} & \textbf{58.09} & \underline{48.12} & 75.21 \\
    \addlinespace[2pt]
    \tablegroup{5}{Long ($\approx 2$\,min)} \\
    JCV & 39.07 & 42.09 & 15.93 & 59.21 \\
    OSCAR & 40.71 & \underline{46.46} & 26.20 & 49.48 \\
    Cosmos 3 & 18.06 & 29.49 & 13.30 & 11.39 \\
    TJ-World & 21.27 & 31.42 & 16.19 & 16.21 \\
    \oursrow \textbf{\method{} Base 5B} & \textbf{50.77} & 46.26 & \textbf{38.79} & \textbf{67.26} \\
    \oursrow \textbf{\method{} Streaming 5B} & \underline{50.40} & \textbf{48.83} & \underline{35.34} & \underline{67.04} \\
    \bottomrule
    \end{tabularx}
  \end{minipage}
\end{figure}

\paragraph{Following the hands for two minutes (WorldOracle)}
In \cref{fig:worldoracle_case}, the right hand tilts an amber cup over a dark cup at 60\,s, draws back at 90\,s, and tilts it again at 119\,s. \method{} keeps the dark cup on the table and the amber cup in the right hand across both pours.

\method{} Base 5B ranks first overall on WorldOracle Human Hand at both horizons (\cref{tab:worldoracle}). It leads JCV by 8.70 points at 30\,s (61.23 vs.\ 52.53) and OSCAR by 10.06 points at two minutes (50.77 vs.\ 40.71). Streaming scores 60.47 and 50.40, respectively. At two minutes, only 0.22 points separate the models on interaction alignment (67.26 vs.\ 67.04). Streaming leads on physical state consistency at both horizons, reaching 48.83 at two minutes. Base retains more visual detail in the interaction region, scoring 38.79 against 35.34.

\subsection{Streaming Quality and Efficiency}
\label{sec:eval_efficiency}

\begin{table}[!htbp]
\centering
\caption{\textbf{End-to-end streaming latency and real-time factor} at $480{\times}640$ in unquantized BF16 with stateless single-frame VAE encoding ($1{,}066.7$\,ms video per $K{=}8$ chunk; $533.3$\,ms per $K{=}4$ chunk; real-time factor $<1.0$\,s/s indicates faster-than-real-time synthesis). Base 5B rows report DiT-only cached chunk times (\cref{tab:infra_latency}); Streaming 5B rows report DiT + target RGB decode times (mean unless noted; on Decoupled VAE, 2\,fps memory-writeback encoding overlaps the next chunk's DiT step; $^{a}$uses optional $E{=}4$ Epoch-Gauge LoRA adapter, P50 is 374\,ms / 0.701\,s/s; $^{b}$DiT-only speed 0.781--0.838\,s/s; $^{c}$8-GPU pipelined inter-chunk cadence vs.\ end-to-end pipeline latency; $^{d}$camera-driven mode without hand VAE branch).}
\label{tab:pareto}
\small\setlength{\tabcolsep}{4.5pt}\renewcommand{\arraystretch}{1.15}
\begin{tabularx}{\textwidth}{>{\raggedright\arraybackslash}X c c c c c}
\toprule
\textbf{Model \& Serving Configuration} & \textbf{$K$ / NFE} & \textbf{Hardware} & \textbf{Cycle / Cadence} $\downarrow$ & \textbf{Pipeline Lat.} $\downarrow$ & \textbf{Factor (s/s)} $\downarrow$ \\
\midrule
\method{} Base 5B ($M{=}256$, DiT-only) & 8 / 25 & $1\times$ B300 & 1{,}745\,ms & 1{,}745\,ms & 1.64 \\
\method{} Base 5B ($M{=}2{,}048$, DiT-only) & 8 / 25 & $1\times$ B300 & 3{,}824\,ms & 3{,}824\,ms & 3.59 \\
\midrule
\oursrow \textbf{\method{} Streaming 5B (Decoupled VAE, $M{=}160$)} & 4 / 3 & $2\times$ B300 & \textbf{393\,ms} & \textbf{393\,ms} & \textbf{0.737} \\
\oursrow \textbf{\method{} Streaming 5B (Epoch-Gauge $E{=}4$, $M{=}256$)}$^{a}$ & 4 / 3 & $1\times$ B300 & 405\,ms & 405\,ms & 0.760 \\
\oursrow \textbf{\method{} Streaming 5B (Decoupled VAE, $M{=}32{\to}128$)}$^{b}$ & 4 / 3 & $2\times$ H100 & 440--478\,ms & 440--478\,ms & 0.826--0.896 \\
\oursrow \textbf{\method{} Streaming 5B (Parallel Pipeline, $M{=}32{\to}256$)}$^{c}$ & 4 / 3 & $8\times$ MTT~S5000 & 409--450\,ms & 1{,}070--1{,}270\,ms & 0.77--0.84 \\
\method{} Streaming 5B (Epoch-Gauge $E{=}4$, $M{=}128$)$^{d}$ & 4 / 3 & $1\times$ MTT~S5000 & 800\,ms (P50) & 800\,ms (P50) & 1.500 \\
\bottomrule
\end{tabularx}
\end{table}

\paragraph{Streaming at 30 frames per second}
Over the same 32 frames, \posttrainname{} makes two three-step predictions in place of one 25-step prediction (\cref{sec:training_realtime}). With exact prefill at $M{=}256$, Streaming scores 0.02 points above Base on LotusTea-Bench and 0.37 points below it on WorldOracle at two minutes (\cref{tab:lotustea_memory,tab:worldoracle}).

Each 16-frame chunk plays for $533.3$\,ms. Four 480p configurations sustain this cadence (\cref{tab:pareto}). The fastest configuration pairs two B300s, one for the DiT and one for the VAE. Together they generate and decode a chunk in 393\,ms with exact prefill at $M{=}160$, leaving 140\,ms before playback catches up. On one B300, the optional Epoch-Gauge adapter lets the model reuse a prefill for up to four chunks ($M{=}256$). The mean chunk time is 405\,ms and the median is 374\,ms (\cref{sec:infra_streaming}).

Two H100s take 440--478\,ms at $M\le128$. On eight MTT~S5000 GPUs, each chunk takes 1.07--1.27\,s to traverse the pipeline. Once the pipeline fills, it delivers a new chunk every 409--450\,ms at $M\le256$.

\paragraph{Recall beyond the active window}
At the 160-slot budget used by the fastest configuration, keeping the most recent observations at 2\,fps covers 80\,s. What happens when the last view of an object falls just outside that window? In the 100-case development study in \cref{tab:context_paging}, we score long-horizon recall on targets last seen more than 80\,s before the reveal. A first-in, first-out buffer scores 8.77. Reserving 36 slots for older views that overlap the current view raises the score to 32.42. Our two-tier policy keeps 64 recent slots and distributes the other 96 across the timeline and overlapping views. Long-horizon recall reaches 71.67.

This allocation also preserves overall recall on the development set. With 160 active slots the model scores 75.10, close to the 74.69 score of the 512-slot reference. The same 160 slots that support a 393\,ms chunk can therefore preserve information from much earlier than 80\,s ago.

\subsection{Causal Memory Probes}
\label{sec:eval_probes}
\label{sec:eval_probes_causal}

\begin{figure}[!htbp]
  \centering
  \includegraphics[width=\textwidth]{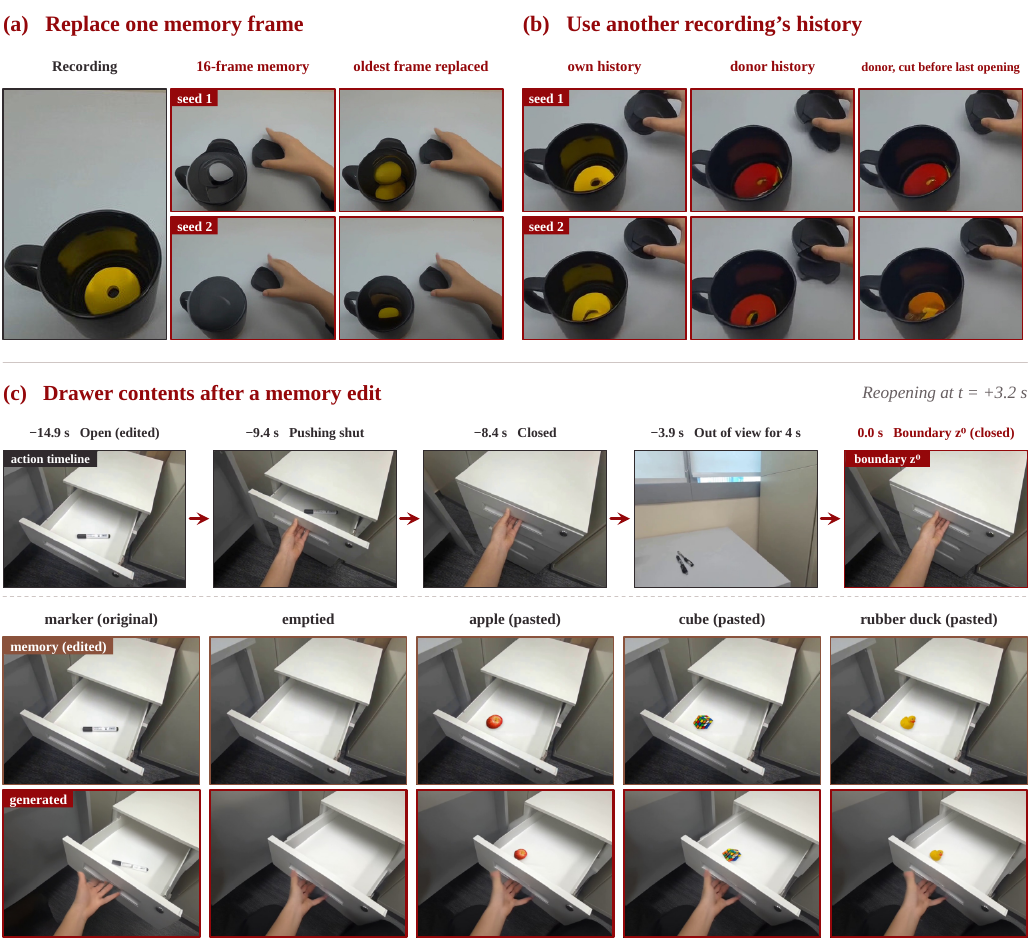}
  \caption{\textbf{Counterfactual memory editing.} Within each panel, hand/camera actions, boundary latent $z^0$, and sampling noise are held fixed while only historical memory frames are edited. (a)~Inserting one pre-closure frame from 33\,s earlier restores a hidden yellow ring. (b)~Donor-memory substitution transfers a red ring across recordings and depends on the latest open view. (c)~Inpainting out an occluded marker or pasting novel 2D cutouts (apple, Rubik's cube, rubber duck) before a 4\,s off-view turn alters the reopened drawer contents $\approx 12$\,s after closure ($t{=}{+}3.2$\,s relative to $z^0$).}
  \label{fig:supp_probes}
\end{figure}

We edit earlier observations or their timestamps and replay the same hand and camera motions, holding the boundary latent $z^0$ and sampling noise fixed (\cref{fig:supp_probes}).

\paragraph{One frame restores a hidden ring}
When all 16 stored views show the mug with its lid on, the model omits the yellow ring in all six trials. Replacing the oldest frame with one view from 33\,s earlier brings the ring back in both trials (\cref{fig:supp_probes}a). In a second test, we substitute earlier views from another recording of the same mug containing a red ring. After 137 generated frames, the ring is red in both trials. Cutting the donor history short of the last open view makes the result inconsistent across seeds (\cref{fig:supp_probes}b).

\paragraph{Editing the contents of a closed drawer}
In \cref{fig:supp_probes}c, the camera turns away for four seconds and returns to a closed drawer. We erase the marker in earlier views of the open drawer. When the hand reopens it about twelve seconds after closure, the drawer is empty. Pasting a flat cutout of an apple, a Rubik's cube, or a rubber duck into those earlier frames makes the corresponding object appear with shading and perspective appropriate to the reopened drawer.

\paragraph{Conflicting views of the same object}
A visible stapler provides a direct test. When its current color conflicts with memory, \method{} follows $z^0$ in all 16 paired trials (\cref{tab:supp_probes}).

\paragraph{Two signals for temporal order}
For a hidden object, we can test how the model decides which of two conflicting observations came last. Moving four of six observations closer to the present while preserving their order leaves the result unchanged. Reversing time in either the timestamp embedding $\delta_j$ or temporal RoPE alone preserves the correct state in both seeds. Reversing both produces an extra ring in both seeds. In these trials, either temporal signal suffices to recover the latest state.

\subsection{Ablation Studies}
\label{sec:ablation}

\begin{figure}[!htbp]
  \centering
  \includegraphics[width=0.96\textwidth]{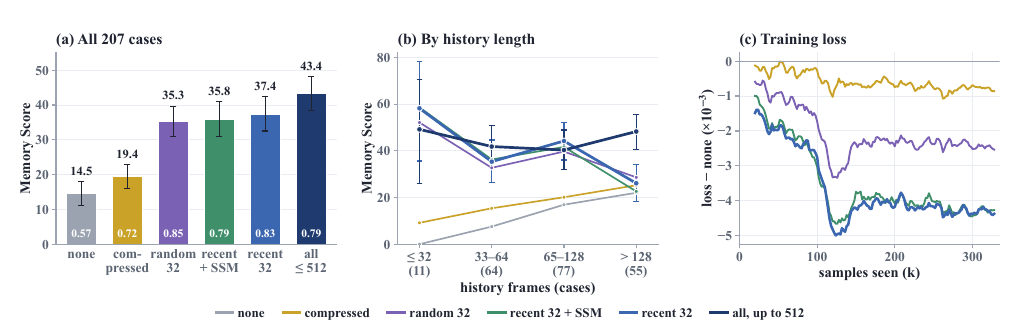}
  \caption{\textbf{Memory-design ablation.} (a)~Memory Score with 95\% bootstrap intervals and gate pass rates inside bars (`random 32' samples uniformly from FOV-overlapping frames). (b)~Memory Score stratified by history length, where full chronological history exceeds \emph{recent 32} by $+22.2$ points beyond 128 frames. (c)~Training loss relative to \emph{none} across shared-batch designs.}
  \label{fig:supp_memory}
\end{figure}

\paragraph{Recovering an event outside the recent window}
\label{sec:eval_ablation_memory}
The hand lifts a blue cup in both \cref{fig:lotustea_cases}b and \cref{fig:supp_memory_cases} (right). In the first example the disk has moved. In the second it stayed under the blue cup, last visible 20\,s earlier. A 32-frame window at 2\,fps covers only 16\,s. Of the six memory designs, only full chronological memory recovers the disk. Across the 55 cases with more than 128 history frames, full chronological memory leads the recent window by 22.2 points (48.3 vs.\ 26.1), up from 6.0 points over all 207 cases (\cref{fig:supp_memory}).

The Tower of Hanoi sequence in the left panel of \cref{fig:supp_memory_cases} shows when a short window suffices. The hand moves a green ring to the left peg six seconds before generation starts. Both models see the move, and both put the ring on the correct peg.

We train six dense 5B variants from the same Wan2.2-TI2V-5B initialization for one pass over the same clips. Full history (up to 512 frames) uses batches of 80 and the other five designs use batches of 16, giving full history one fifth as many updates. Its advantage comes from what appears after the reveal. The model using the recent window passes the gate more often (83.1\% vs.\ 79.2\%), but full history raises conditional recall from 45.0 to 54.8 and overall Mem from 37.4 to 43.4 (\cref{tab:supp_memory}).

Camera overlap offers little guidance at a fixed workspace. Across 300 tabletop trajectories, 97\% of past frames overlap the current $90^\circ$ field of view. Sampling 32 of them scores 35.3. A recent window augmented with state-space layers~\citep{gu2024mamba} scores 35.8. Packing 16 frames per slot scores 19.4, close to the anchor alone (14.5).

\begin{table}[!htbp]
  \centering
  \begin{minipage}[t]{0.53\textwidth}
    \centering
    \captionsetup{justification=raggedright}
    \captionof{table}{\textbf{Controlled hybrid-conversion ablation} (stage validation losses $\times 100 \downarrow$, averaged over final five checkpoints; noise floor 0.02--0.08). Runs d and e disable timestamps to isolate pure recurrent state integration.}
    \label{tab:ablation}
    \small\setlength{\tabcolsep}{3.5pt}\renewcommand{\arraystretch}{1.14}
    \begin{tabularx}{\linewidth}{c l c c *{3}{>{\centering\arraybackslash}X}}
      \toprule
      \textbf{Run} & \textbf{Update} & \textbf{Opt.} & \textbf{Time} & \textbf{C1 Align} & \textbf{C2 Distill} & \textbf{FM} \\
      \midrule
      a & KDA (Euler) & AdamW & \checkmark & 45.39 & 19.49 & 15.65 \\
      b & KDA (Euler) & AdamW & -- & 45.56 & 19.43 & 15.63 \\
      c & KDA (Euler) & Muon & \checkmark & 43.41 & 17.49 & 14.75 \\
      d & KDA (Euler) & Muon & -- & 43.66 & 17.53 & 14.76 \\
      \midrule
      \oursrow \textbf{e} & \textbf{\deltalayer{}} & \textbf{Muon} & -- & \textbf{42.21} & \textbf{17.19} & \textbf{14.43} \\
      \bottomrule
    \end{tabularx}
  \end{minipage}\hfill
  \begin{minipage}[t]{0.44\textwidth}
    \centering
    \captionsetup{justification=raggedright}
    \captionof{table}{\textbf{Equal-budget 768-frame trajectory-aligned rollout ablation} on 12 held-out XR recordings ($\uparrow$), isolating temporal coordinates (a vs.\ b) and recurrent integrator stability without timestamps (b $\to$ d $\to$ e).}
    \label{tab:supp_prelim}
    \small\setlength{\tabcolsep}{3.5pt}\renewcommand{\arraystretch}{1.14}
    \begin{tabularx}{\linewidth}{c l c c *{2}{>{\centering\arraybackslash}X}}
      \toprule
      \textbf{Run} & \textbf{Update} & \textbf{Opt.} & \textbf{Time} & \textbf{PSNR} & \textbf{SSIM} \\
      \tablegroup{6}{Effect of Temporal Coordinates} \\
      a & KDA (Euler) & AdamW & \checkmark & \textbf{17.44} & \textbf{0.737} \\
      b & KDA (Euler) & AdamW & -- & 15.59 & 0.649 \\
      \tablegroup{6}{Optimizer \& Integrator (Timestamps Disabled)} \\
      b & KDA (Euler) & AdamW & -- & 15.59 & 0.649 \\
      d & KDA (Euler) & Muon & -- & 16.65 & 0.716 \\
      \oursrow \textbf{e} & \textbf{\deltalayer{}} & \textbf{Muon} & -- & \textbf{16.97} & \textbf{0.718} \\
      \bottomrule
    \end{tabularx}
  \end{minipage}
\end{table}

\FloatBarrier
\paragraph{Timestamps matter over repeated predictions}
\label{sec:eval_ablation_conversion}
The largest gain in rollout PSNR among the paired comparisons is barely visible in the single-chunk loss. Adding memory timestamps changes the final flow-matching loss from 15.63 to 15.65 in the units of \cref{tab:ablation} (runs b and a). Over 768 frames, or 25.6\,s, the same change raises PSNR by 1.85\,dB and SSIM from 0.649 to 0.737 (\cref{tab:supp_prelim}). We replay the recorded hand and camera trajectories from 12 held-out XR sequences to compare the predictions frame by frame.

\paragraph{Optimizer and recurrent update}
All conversion runs start from one Stage-C0 teacher and retain seven dense anchor blocks. We train for 5k alignment steps, 15k distillation steps, and 10k flow-matching steps with a batch size of 64 (\cref{fig:ablation}). Switching from AdamW to Muon reduces distillation loss by 10.3\% with timestamps (a to c) and 9.8\% without them (b to d).

With timestamps disabled, we can follow the contributions of the optimizer and integrator separately. Muon raises rollout PSNR from 15.59 to 16.65\,dB (b to d). Replacing explicit Euler integration with \deltalayer{} raises it to 16.97\,dB (d to e). The same change lowers validation loss by 1.9--3.3\% across all three stages, with a 2.5\% increase in block runtime (\cref{app:infra}).

\section{Limitations and Conclusion}
\label{sec:conclusion}

\subsection{Limitations}
\label{sec:limitations}
\label{sec:supp_limits}

Several scale, representational, and systems boundaries remain in \method{}:
\begin{itemize}
  \item \textbf{Compact 5B scale and visual fidelity:} We chose a text-free 5B backbone so $>160\text{k}$-token chronological contexts and sub-533\,ms closed-loop streaming fit on a single accelerator. Compared with larger 8B--33B open models and proprietary video generators (\cref{tab:lotustea_memory,tab:worldmembench,tab:worldoracle}), this compact parameter budget renders fine surface textures, small typography, and speculative novel views (such as large vertical pitch tilts or $180^\circ$ turns into unseen regions; Appendix~\ref{app:qualitative}) less sharply. Reduced-density memory tokenization (80 tokens per memory frame vs.\ 300 tokens per 4-frame chunk latent; \cref{sec:memory}), manipulation-weighted sampling (15\% roaming), and 3-NFE step compression (\cref{tab:worldoracle}, 2\,min \texttt{Visual} $38.79 \to 35.34$) compound this detail gap. Scaling backbone capacity and spatial latent resolution is the primary path to higher visual sharpness.
  \item \textbf{Uniform 2\,fps memory archiving:} Synthesizing active chunks at 30\,fps while archiving completed observations at a uniform 2\,fps allows 2{,}048 slots to span 17 minutes (\cref{sec:memory}), but undersamples rapid sub-second motion trajectories across chunk boundaries.
  \item \textbf{Multi-minute closed-loop drift and control scope:} Because generated chunks re-enter memory without external 3D geometric re-anchoring, residual pose and contact errors still accumulate across dense multi-minute manipulations (\cref{tab:worldoracle}). In addition, \method{} conditions exclusively on head pose and 21-joint hand kinematics without language instructions, full-body motion, or force/tactile feedback, and our two-tier slot-eviction allocator is tuned primarily around workspace-centric scenes.
  \item \textbf{Step-0 prefill scaling and chunk-horizon latency:} Anchoring coordinates to each chunk's boundary frame $z^0$ and scanning memory bidirectionally makes cached denoising steps $O(1)$ in history length, but unamortized Step-0 prefill scales as $O(N)$ (\cref{tab:infra_latency}), requiring bounded-slot paging ($M\in\{160,256\}$) or $E{=}4$ amortized prefill during extended live sessions. Moreover, generating 16-frame ($533.3$\,ms) chunks in closed loop adds chunk-horizon pose extrapolation and playout buffering beyond raw chunk synthesis time (\cref{sec:infra_streaming}).
\end{itemize}

\subsection{Concluding Remarks}
\label{sec:final_conclusion}

In the drawer experiment, the motion of the hand tells \method{} \emph{when} to reveal the contents. The history tells it \emph{what} to reveal. In the cup experiment, each shuffle changes \emph{where} the blue cup should reappear, even as it stays hidden from view.

We train \method{} on sequences of observations and actions spanning up to 17 minutes. The model learns which events to draw on as the scene changes. For real-time interaction, it keeps recent actions in view and reaches further back for details that may have disappeared minutes ago. In tests on LotusTea-Bench, WorldOracle, and WorldMemBench, \method{} tracks objects as the camera moves and the hands rearrange the scene. The three-step model closely matches the 25-step model on post-interaction recall while generating 480p video faster than real time on NVIDIA and Moore Threads GPUs.

We release \method{} Base 5B and Streaming 5B, the \wmdataname{} toolkit, and our CUDA and MUSA kernels and runtime. Our goal is a world model that remembers the consequences of our actions, so we can walk away from a task and pick up where we left off.

\par\vspace{5pt}\noindent\begin{minipage}{\linewidth}
\vspace{-3pt}\section*{\phantomsection Contributors}
\addtocontents{toc}{\protect\evotocbackmatter}%
\addcontentsline{toc}{evoback}{Contributors}%

\begingroup
\setlength{\parskip}{0pt}%
\newcommand{\contribgroup}[2][8.5pt]{%
  \par\vspace{#1}\noindent{\sffamily\bfseries\footnotesize\color{evosubheading}\MakeUppercase{#2}}\par\nopagebreak
  \vspace{2pt}{\color{evoredline}\hrule height 0.55pt}\nopagebreak\vspace{4.5pt}}%
\newcommand{\coreentry}[2]{%
  \textbf{#1}\ifx\relax#2\relax\else\ {\footnotesize\color{evogray}(#2)}\fi}%

\contribgroup[2pt]{Project Lead}
\noindent\begin{tabular}{@{}p{0.235\linewidth}@{\hspace{0.02\linewidth}}p{0.235\linewidth}@{}}
  \textbf{Hongyang Cheng} & \textbf{Huajie Tan} \\
\end{tabular}

\contribgroup{Core Contributors}
\renewcommand{\arraystretch}{1.22}%
\noindent\begin{tabular}{@{}p{0.49\linewidth}@{\hspace{0.02\linewidth}}p{0.49\linewidth}@{}}
  \coreentry{Yijie Xu}{Pre-Training, Infrastructure} &
  \coreentry{Sicheng Hu}{Data, Pre-Training, Infrastructure} \\
  \coreentry{Meihao Fan}{Data, Post-Training, Evaluation} &
  \coreentry{Hao Jiang}{Data, Pre-Training, Post-Training} \\
  \coreentry{Gyeryung Oh}{Post-Training} &
  \coreentry{Yutong Chen}{Data, Post-Training} \\
\end{tabular}

\contribgroup{Contributors}
\renewcommand{\arraystretch}{1.18}%
\noindent\begin{tabular}{@{}p{0.235\linewidth}@{\hspace{0.02\linewidth}}p{0.235\linewidth}@{\hspace{0.02\linewidth}}p{0.235\linewidth}@{\hspace{0.02\linewidth}}p{0.235\linewidth}@{}}
  Zhijun Yin & Larry Di & Yaoxu Lyu & Qianran Li \\
  Weimin Ouyang & Peterson Co & Dongliang Li & Henghua Liu \\
  Chunxuan Jiao & Sixiang Chen & Yulin Luo & Guoliang Liu \\ 
  Chief Hsieh & Gaole Dai & Jiaming Liu & Zhongxia Zhao \\
\end{tabular}

\contribgroup{Advisor}
\renewcommand{\arraystretch}{1.0}%
\noindent\begin{tabular}{@{}l@{}}
  \textbf{Shanghang Zhang (Peking University)} \\
\end{tabular}

\endgroup
\end{minipage}\par

\bibliographystyle{plainnat}
\bibliography{refs}

\appendix
\section{Related Work}
\label{app:related_work}
\label{sec:related}
\label{sec:supp_related}

\paragraph{Interactive video world models}
Video diffusion models increasingly act as action-conditioned world simulators~\citep{brooks2024video} responding to keyboard controls in games~\citep{valevski2025diffusion,bruce2024genie,he2025matrix,li2025hunyuan,parkerholder2025genie}, ego-motion in autonomous driving~\citep{hu2023gaia,hassan2025gem}, and robot actions~\citep{yang2024learning,nvidia2025cosmos,liao2026genie,guo2026ctrl}. Most synthesize rollouts autoregressively in chunks~\citep{chen2024diffusion,song2025history,sandai2025magi} and distill into chunk-wise few-step generators~\citep{yin2024one,yin2024improved,yin2025slow,huang2025self}, a paradigm we extend with residual-orthogonalized Self-Forcing PDMD and online DiffusionNFT~\citep{zheng2025diffusionnft} (\cref{sec:training_realtime,sec:infra_rl}). Whereas navigation simulators primarily move a camera through a static scene, \method{} models hands that actively alter world state.

\paragraph{Hand-conditioned egocentric generation}
Hand--object interaction has been driven by hand masks~\citep{sudhakar2024controlling,akkerman2025interdyn} and rendered hand geometry~\citep{pang2025manivideo}, typically over short clips, while egocentric simulators condition on body pose~\citep{bai2025whole,tu2025playerone} or head and hand trajectories~\citep{xie2026generated,wang2026hand2world,gao2026lome,chen2026handsonworld,yan2026egogenesis,kim2026dexterous}; concurrent work explores numeric hand features~\citep{yu2026touche}, unified action spaces~\citep{xue2026uniaction,wu2026perceive,jin2026egogeneralist}, or decoupled pose conditioning~\citep{ma2026decoupling}. Following Diffusion as Shader~\citep{gu2025diffusion}, we encode rendered 21-joint skeletons with the frozen video VAE so control shares latent resolution; whereas prior hand simulators rely on short windows or static scene caches~\citep{tu2025playerone,yan2026egogenesis,kim2026dexterous}, \method{} conditions on up to 17 minutes of chronological observation--action history.

\paragraph{Memory for dynamic scenes and long videos}
Most world-model memories organize history by place: retrieving frames via camera-frustum overlap or geometry~\citep{yu2025context,xiao2025worldmem,li2025vmem,sun2026worldplay,zheng2026memworld}, fusing observations into explicit 3D caches~\citep{ren2025gen3c,huang2025voyager,wu2025video,zhao2026spatia}, or keying fast weights by camera pose~\citep{wu2026world}. Others compress history into recurrent states~\citep{po2025long,dalal2025one,savov2025statespacediffuser} or packed token budgets~\citep{zhang2025frame,hong2025relic,wu2026infinite}. WorldMem incorporates timestamps~\citep{xiao2025worldmem}, while recent benchmarks and analyses expose failures of place-keyed memory under state reversals, off-screen dynamics, and manipulated objects~\citep{wang2026old,chen2026out,savov2026momentum,yu2026grome,zhou2026worldmembench,chen2026memobench,yu2026memlearner,lotustea2026}. Extending the chronological in-context principle explored over shorter windows in ReCast~\citep{ma2026recast}, we pair every archived frame with boundary-relative 6DoF camera poses, bimanual hand actions, and timestamps across $>160\text{k}$-token histories so attention resolves action-driven state updates directly without overriding chronological order~\citep{wang2026old}.

\paragraph{Efficient attention for long-context video}
Linear and recurrent attention layers make long video modeling tractable~\citep{wang2025lingen,chen2026sana,po2025long}, and pretrained video DiTs can be converted into hybrid or linear architectures~\citep{ghafoorian2026attention,huang2026linvideo,long2026linmorph}. SANA-WM~\citep{zhu2026sana} applies an explicit frame-wise gated delta rule next to softmax layers, Video DeltaNet~\citep{xi2026video} uses an implicit per-frame solve, and HLA-WM~\citep{chen2026hla} and LOCI~\citep{xia2026loci} tie linear memories to camera geometry. Trainable sparse attention routes queries to selected key tiles~\citep{zhang2025vsa,zhang2026improving,cai2026mixture}, complementing fixed sparsity patterns~\citep{zhang2025fast,li2025radial} and intra-layer sparse--linear hybrids~\citep{zhang2026sla,zhang2026worldattention}. \method{} assigns global state evolution and fine-detail retrieval to separate layers with zero dense layers: 23 \deltalayer{} layers integrate the exact continuous-time delta-rule ODE flow via a fixed polynomial (\cref{sec:deltanet}), and 7 VSA2 layers retrieve historical spatial tiles (\cref{sec:sparse}).

\FloatBarrier
\section{Theoretical Analysis of \deltalayer{}}
\label{app:theory_arch}
\label{sec:supp_theory}

This section proves the spectral, stability, retention, and approximation guarantees stated for \deltalayer{} in \cref{sec:deltanet}. The argument follows one thread: the discrete frame update~\eqref{eq:frame} is a unit explicit Euler step of a linear matrix ODE (\cref{sec:supp_flow}); $1/\sqrt{n}$ key scaling confines the generator spectrum to $[-1,0]$ for any gate (\cref{sec:supp_spectrum}); every integrator analyzed---explicit Euler, implicit Euler, exact flow, and \mbox{P4-D}---is an expectation of repeated explicit steps with mean count one (\cref{sec:supp_poisson}), yielding universal $1$-Lipschitz stability, eigenvalue retention, and a gate-independent matrix error bound for \mbox{P4-D} (\cref{sec:supp_forward}). \Cref{tab:supp_roadmap} maps each claim to its proof.

\begin{table}[htbp]
\centering
\caption{\textbf{Proof roadmap for \deltalayer{} guarantees in \cref{sec:deltanet}.}}
\label{tab:supp_roadmap}
\small\setlength{\tabcolsep}{5pt}\renewcommand{\arraystretch}{1.14}
\begin{tabularx}{\textwidth}{>{\raggedright\arraybackslash}X l l}
\toprule
\textbf{Claim in \cref{sec:deltanet}} & \textbf{Proved In} & \textbf{Main Tool}\\
\midrule
\Cref{eq:frame} is a unit Euler step; for $D=I$, gradient flow & Lemma~\ref{lem:euler} & direct computation\\
Exact flow $e^{N}H+\varphi(N)A$ & Proposition~\ref{prop:flow} & variation of constants\\
Curvature bound: a unit step never overshoots & Lemma~\ref{lem:gram} & trace bound\\
Eigenvalues of $N$ are real in $[-1,0]$ for any gate & Proposition~\ref{prop:spectrum} & $XY$ and $YX$ share eigenvalues\\
Every update averages explicit steps (\eqref{eq:poisson}, \cref{tab:integrators}) & Theorem~\ref{thm:poisson}, Proposition~\ref{prop:implicit} & Lemma~\ref{lem:mix}\\
Stability: 1-Lipschitz, at most linear growth & Corollary~\ref{cor:stable}\,(i)--(ii) & $\|T\|\le 1$ and $\mathbb{E}[R]=1$\\
Retention: eigenvalues $\ge \Pr(R{=}0)$ & Corollary~\ref{cor:stable}\,(iii) & Schur triangularization\\
\mbox{P4-D} matrix error bound ($\le 4{\times}10^{-5}$) & Proposition~\ref{prop:fwd}, Corollary~\ref{cor:p4err} & Lemma~\ref{lem:pushthrough}\\
Frame-wise additive error accumulation & Corollary~\ref{cor:accum} & Corollaries~\ref{cor:stable}\,(i) and~\ref{cor:p4err}\\
\bottomrule
\end{tabularx}
\end{table}

\subsection{Setup and Notation}
\label{sec:supp_setup}

Fix one frame of one head and drop the frame subscript $f$. The frame has $n\ge 1$ tokens with keys $\hat k_i\in\mathbb{R}^{d}$, values $v_i\in\mathbb{R}^{d_v}$, and write strengths $\beta_i\in(0,1)$. Stack keys and values as rows of $\hat K\in\mathbb{R}^{n\times d}$ and $V\in\mathbb{R}^{n\times d_v}$, let $H\in\mathbb{R}^{d\times d_v}$ be the state, $B=\mathrm{Diag}(\beta)$, and $g\in[0,1]^d$ be the per-channel gate (allowing $g_j=0$ under FP32 underflow). Head-wise L2 normalization, orthogonal RoPE, and $1/\sqrt{n}$ scaling give:
\begin{equation}
  \|\hat k_i\|_2^2 \le \frac{1}{n} \qquad \text{for every token } i.
  \label{eq:supp_keyscale}
\end{equation}
Define the frame Gram matrix $G$ (so $C = -G$ in \cref{eq:frame}) and operators:
\begin{align}
  G &= \hat K^{\top} B \hat K = \sum_{i=1}^{n}\beta_i \hat k_i \hat k_i^{\top}, & A &= \hat K^{\top} B V, & D &= \mathrm{Diag}(g), & S &= D^{1/2}, \nonumber\\
  T &= (I - G)D, & N &= T - I, & T_{\mathrm{sym}} &= S(I - G)S, & g_{\max} &= \max_j g_j,
\end{align}
with $F(H) = TH + A$ and $F^k$ its $k$-fold composition ($F^0 = \mathrm{id}$). Let $\varphi(x)=(e^x-1)/x$ ($\varphi(0)=1$). \mbox{P4-D} uses $P_4(x)=1+\sum_{m=1}^{4}a_m x^m$ with $(a_1,\dots,a_4)=(0.4999642,\,0.1660685,\,0.0395664,\,0.0055803)$ (double precision in code), scalar errors $\varepsilon_0=\max_{x\in[-1,0]}|P_4(x)-\varphi(x)|$ and $\varepsilon_1=\max_{x\in[-1,0]}|P_4'(x)-\varphi'(x)|$, and spectral norm $\|\cdot\|$.

\subsection{The Frame Update and Exact Flow}
\label{sec:supp_flow}

\begin{slem}[Euler step and regression view]
\label{lem:euler}
Let $\mathcal{L}(H)=\tfrac{1}{2}\sum_i\beta_i\|H^{\top}\hat k_i - v_i\|_2^2$. Then:
(a) $F(H)=H+(NH+A)$, \ie{} one unit explicit Euler step of $\dot H = NH + A$;
(b) $\nabla\mathcal{L}(H)=GH-A$ and $F(H)=DH-\nabla\mathcal{L}(DH)$;
(c) for $D=I$, $NH+A=-\nabla\mathcal{L}(H)$, so the ODE is exact gradient flow of $\mathcal{L}$.
\end{slem}
\begin{sproof}
(a) $H+NH+A=(I+N)H+A=TH+A$. (b) $\nabla\mathcal{L}(H)=\sum_i\beta_i\hat k_i(\hat k_i^\top H - v_i^\top)=GH-A$, giving $DH-\nabla\mathcal{L}(DH)=(I-G)DH+A=F(H)$. (c) With $D=I$, $N=-G$, so $NH+A=-(GH-A)=-\nabla\mathcal{L}(H)$.
\end{sproof}

\begin{sprop}[Exact flow]
\label{prop:flow}
The solution of $\dot H(t)=NH(t)+A$ with $H(0)=H_0$ satisfies
\begin{equation}
  H(1) = e^N H_0 + \varphi(N)A, \qquad \varphi(N) = \int_0^1 e^{sN}\,ds = \sum_{m\ge 0}\frac{N^m}{(m+1)!},
  \label{eq:supp_flow}
\end{equation}
and for every $N$ (invertible or not),
\begin{equation}
  \exp\begin{pmatrix} N & A \\ 0 & 0 \end{pmatrix} = \begin{pmatrix} e^N & \varphi(N)A \\ 0 & I \end{pmatrix}.
  \label{eq:supp_aug}
\end{equation}
\end{sprop}
\begin{sproof}
\suppstep{1} Variation of constants with $s=1-u$ yields $H(1)=e^N H_0 + (\int_0^1 e^{sN}\,ds)A$, and termwise integration gives the power series for $\varphi(N)$.
\suppstep{2} Letting $Z$ denote the block matrix in \cref{eq:supp_aug}, induction gives $Z^m=\bigl(\begin{smallmatrix}N^m & N^{m-1}A \\ 0 & 0\end{smallmatrix}\bigr)$ for $m\ge 1$, so $e^Z$ has $(1,2)$ block $\sum_{m\ge 1}\frac{N^{m-1}}{m!}A=\varphi(N)A$ without requiring $N^{-1}$.
\end{sproof}

\subsection{Spectrum}
\label{sec:supp_spectrum}

\begin{slem}[One frame never overshoots]
\label{lem:gram}
$0\preceq G\preceq I$. Consequently $0\preceq I-G\preceq I$, $\|I-G\|\le 1$, and $\|T\|\le g_{\max}\le 1$.
\end{slem}
\begin{sproof}
$G\succeq 0$ as a sum of PSD matrices, and $\lambda_{\max}(G)\le \mathrm{tr}(G)=\sum_i\beta_i\|\hat k_i\|_2^2\le \tfrac{1}{n}\sum_i\beta_i < 1$ by \cref{eq:supp_keyscale}. Hence $0\preceq I-G\preceq I$ and $\|T\|\le\|I-G\|\,\|D\|\le g_{\max}$.
\end{sproof}

\begin{sprop}[{Real spectrum in $[-1,0]$}]
\label{prop:spectrum}
For every gate, $\sigma(T)\subset[0,g_{\max}]$ and $\sigma(N)\subset[-1,g_{\max}-1]\subset[-1,0]$. All eigenvalues are real.
\end{sprop}
\begin{sproof}
Write $T=XY$ with $X=(I-G)S$ and $Y=S$. Then $YX=S(I-G)S=T_{\mathrm{sym}}$ is symmetric with $x^\top T_{\mathrm{sym}} x = (Sx)^\top(I-G)(Sx)\in[0, g_{\max}\|x\|_2^2]$ by Lemma~\ref{lem:gram}. Since $XY$ and $YX$ share nonzero eigenvalues with multiplicities~\citep{horn2012matrix} (even when $S$ is singular), $\sigma(T)\subset[0,g_{\max}]$ and $\sigma(N)=\sigma(T)-1\subset[-1,0]$.
\end{sproof}

\subsection{Every Update Averages Repeated Explicit Steps}
\label{sec:supp_poisson}

\begin{slem}[Averaging repeated steps]
\label{lem:mix}
For $k\ge 0$, $F^k(H)=T^k H + \sum_{j=0}^{k-1}T^j A$. For any random $R\in\{0,1,2,\dots\}$ with $\mathbb{E}[R]<\infty$,
\begin{equation}
  \mathbb{E}\big[F^R(H)\big] = \mathbb{E}\big[T^R\big]H + \sum_{j\ge 0}\Pr(R>j)\,T^j A,
  \label{eq:supp_mix}
\end{equation}
with both series converging absolutely.
\end{slem}
\begin{sproof}
Induction gives $F^k(H)$; $\|T\|\le 1$ guarantees absolute convergence bounded by $\|H\|$ and $\mathbb{E}[R]\|A\|$; swapping the sum over $k$ and $j$ yields $\sum_{j\ge 0}(\sum_{k>j}\Pr(R=k))T^j A$.
\end{sproof}

\begin{sthm}[Exact flow and \mbox{P4-D} as randomized steps]
\label{thm:poisson}
\begin{enumerate}[label=(\alph*)]
\item \emph{Exact flow (uniformization \citep{jensen1953markoff}):} $e^N H + \varphi(N)A = \allowbreak \mathbb{E}_{R\sim\mathrm{Pois}(1)}[F^R(H)]$.
\item \emph{Polynomial with $P(0)=1$:} Expand $P(t-1)=\sum_{k=0}^{p}b_k t^k$ and set $c_0=1-b_0$, $c_k=b_{k-1}-b_k$ ($1\le k\le p$), $c_{p+1}=b_p$. Then $\sum_k c_k=1$, $\sum_k k\,c_k=1$, and $(I+NP(N))H+P(N)A = \allowbreak \sum_{k=0}^{p+1}c_k F^k(H)$. If $1\ge b_0\ge\dots\ge b_p\ge 0$, then $c$ is a valid PMF with mean 1.
\item \emph{\mbox{P4-D}:} For $P_4$, $b=(0.63212,\allowbreak 0.26421,\allowbreak 0.08085,\allowbreak 0.01725,\allowbreak 0.00558)$ is nonincreasing, giving PMF $c=(0.36788,\allowbreak 0.36791,\allowbreak 0.18335,\allowbreak 0.06361,\allowbreak 0.01167,\allowbreak 0.00558)$ (\cref{tab:supp_weights}).
\end{enumerate}
\end{sthm}
\begin{sproof}
(a) $\mathbb{E}[T^R]=e^{-1}e^T=e^{T-I}=e^N$, and $\varphi(N)=\int_0^1 e^{-s}e^{sT}ds=\sum_{j\ge 0}\gamma_j T^j$ where $\gamma_j=\int_0^1 e^{-s}\tfrac{s^j}{j!}ds=\Pr(\mathrm{Pois}(1)>j)$.
(b) Expanding $I+(T-I)\sum_k b_k T^k$ gives $\sum_{k=0}^{p+1}c_k T^k$; telescoping $\sum_{k>j}c_k=b_j$ gives the input term; $\sum_k k c_k=\sum_j b_j = P(0)=1$.
(c) Follows by binomial expansion of $P_4(T-I)$.
\end{sproof}

\begin{sprop}[Explicit and implicit steps]
\label{prop:implicit}
Explicit Euler corresponds to $R\equiv 1$. Implicit Euler $(I-N)^{-1}(H+A)$ equals $\mathbb{E}_{R\sim\mathrm{Geom}(1/2)}[F^R(H)]$ with $\Pr(R=k)=2^{-(k+1)}$ and $\mathbb{E}[R]=1$, matching Video DeltaNet~\citep{xi2026video} when $D=I$.
\end{sprop}
\begin{sproof}
$I-N=2I-T$ with $\|T/2\|\le \tfrac{1}{2}$, so $(I-N)^{-1}=\sum_{k\ge 0}2^{-(k+1)}T^k=\mathbb{E}[T^R]$ and $\Pr(R>j)=2^{-(j+1)}$.
\end{sproof}

\begin{scor}[Stability and retention for any gate]
\label{cor:stable}
For any $\Psi(H)=\mathbb{E}[F^R(H)]$ with $\mathbb{E}[R]=1$:
(i) $\|\Psi(H)-\Psi(H')\|\le \|H-H'\|$ (in particular $\|I+\Delta\|\le 1$, $\|e^N\|\le e^{g_{\max}-1}$);
(ii) $\|\Psi(H)\|\le \|H\|+\|A\|$ with $\|A\|\le\|V\|$, $\|U\|\le\|A\|$, so $\|H_f\|\le\|H_0\|+\sum_{j=1}^f\|V_j\|$;
(iii) every eigenvalue of $\mathbb{E}[T^R]$ is at least $\Pr(R=0)$ ($0$ explicit, $\tfrac{1}{2}$ implicit, $e^{-1}$ exact, $c_0\approx e^{-1}$ for \mbox{P4-D}).
\end{scor}
\begin{sproof}
(i)--(ii) Follow directly from \cref{eq:supp_mix}, $\|T\|\le 1$, and $\|B^{1/2}\hat K\|=\lambda_{\max}(G)^{1/2}\le 1$. (iii) Because all eigenvalues of $T$ are real in $[0,1]$ (Proposition~\ref{prop:spectrum}), $T = Q U Q^{\top}$ admits a real upper-triangular Schur decomposition with diagonal entries $\lambda_1,\dots,\lambda_d\in[0,1]$; hence $\mathbb{E}[T^R] = Q\,\mathbb{E}[U^R]\,Q^{\top}$ is upper-triangular with eigenvalues $\sum_{k\ge 0} \Pr(R=k)\lambda_j^k \ge \Pr(R=0)$.
\end{sproof}

\subsection{Construction and Matrix Error Bound of \texorpdfstring{\mbox{P4-D}}{P4-D}}
\label{sec:supp_p4d}
\label{sec:supp_forward}

Using Remez exchange we compute the cubic $q_3$ minimizing $\max_{x\in[-1,0]}|q_3(x)-\varphi'(x)|$ and set $P_4(x)=1+\int_0^x q_3(t)\,dt$, yielding $\varepsilon_0=5.5{\times}10^{-6}$ and $\varepsilon_1=3.6{\times}10^{-5}$ (\cref{tab:supp_weights}).

\begin{table}[htbp]
\centering
\caption{\textbf{Step-count distribution of \mbox{P4-D} vs.\ $\mathrm{Pois}(1)$.} Both have mean 1; \mbox{P4-D} folds the tail into $k\le 5$.}
\label{tab:supp_weights}
\small\setlength{\tabcolsep}{5pt}\renewcommand{\arraystretch}{1.12}
\begin{tabularx}{0.74\textwidth}{c *{4}{>{\centering\arraybackslash}X}}
\toprule
 & \multicolumn{2}{c}{\textbf{Step-Count PMF}} & \multicolumn{2}{c}{\textbf{Tail Probability}} \\
\cmidrule(lr){2-3}\cmidrule(l){4-5}
$k$ & $c_k$ (\mbox{P4-D}) & $\Pr(\mathrm{Pois}(1){=}k)$ & $b_k$ (\mbox{P4-D}) & $\Pr(\mathrm{Pois}(1){>}k)$ \\
\midrule
0 & 0.36788 & 0.36788 & 0.63212 & 0.63212 \\
1 & 0.36791 & 0.36788 & 0.26421 & 0.26424 \\
2 & 0.18335 & 0.18394 & 0.08085 & 0.08030 \\
3 & 0.06361 & 0.06131 & 0.01725 & 0.01899 \\
4 & 0.01167 & 0.01533 & 0.00558 & 0.00366 \\
5 & 0.00558 & 0.00307 & -- & 0.00059 \\
\bottomrule
\end{tabularx}
\end{table}

\begin{slem}[Push-through to symmetric matrix]
\label{lem:pushthrough}
For any entire $f$ and $h(t)=(f(t-1)-f(-1))/t$, $f(N)=f(-1)I + (I-G)S\,h(T_{\mathrm{sym}})\,S$.
\end{slem}
\begin{sproof}
$f(N)=f(-1)I + T h(T)$, and induction gives $T^{k+1}=(I-G)S T_{\mathrm{sym}}^k S$; summing the series yields the identity.
\end{sproof}

\begin{sprop}[Gate-independent matrix bound]
\label{prop:fwd}
For every real entire $f$ and every gate, $\|f(N)\|\le |f(-1)| + \max_{x\in[-1,0]}|f'(x)|$.
\end{sprop}
\begin{sproof}
From Lemma~\ref{lem:pushthrough}, $\|I-G\|\le 1$, $\|S\|^2\le 1$, symmetry of $T_{\mathrm{sym}}$ with spectrum in $[0,1]$, and the mean value theorem $h(t)=f'(\xi)$ for $\xi\in[-1,0]$.
\end{sproof}

\begin{scor}[Single-frame matrix error of \mbox{P4-D}]
\label{cor:p4err}
With $e=P_4-\varphi$ and $\varepsilon_\varphi=|e(-1)|+\varepsilon_1$,
\begin{equation}
  \|P_4(N)-\varphi(N)\|\le \varepsilon_\varphi \approx 4{\times}10^{-5}, \qquad \|\Delta-(e^N-I)\|\le 2\varepsilon_0+\varepsilon_1.
\end{equation}
\end{scor}
\begin{sproof}
Apply Proposition~\ref{prop:fwd} directly to $e(x)$ and $x\,e(x)$ (noting $(x e(x))' = e(x) + x e'(x)$ on $[-1,0]$).
\end{sproof}

\begin{scor}[Additive frame-wise error accumulation]
\label{cor:accum}
Between the exact flow $H_f$ and the \mbox{P4-D} recurrence $\tilde H_f$ initialized at $\tilde H_0 = H_0$,
\begin{equation}
  \|\tilde H_f - H_f\|\le \sum_{j=1}^f \big[(2\varepsilon_0+\varepsilon_1)\|H_{j-1}\| + \varepsilon_\varphi\|A_j\|\big],
\end{equation}
so local polynomial errors accumulate additively without exponential amplification.
\end{scor}
\begin{sproof}
Unroll $\tilde H_j - H_j = (I+\Delta_j)(\tilde H_{j-1}-H_{j-1}) + (\Delta_j-(e^{N_j}-I))H_{j-1} + (P_4(N_j)-\varphi(N_j))A_j$ and apply $\|I+\Delta_j\|\le 1$ from Corollary~\ref{cor:stable}\,(i) together with Corollary~\ref{cor:p4err}.
\end{sproof}

\paragraph{Empirical spectral and backward verification}
Across $90{,}528$ generators $N_f$ collected from all 23 layers over four held-out clips (512--783 history frames), all $1.16{\times}10^7$ eigenvalues lie in $[-0.995,-0.0005]\subset[-1,0]$ (with only 192 numerical rounding imaginary parts $\le 2{\times}10^{-5}$). Testing the standalone matrix-polynomial kernel in BF16 against the FP64 matrix-exponential reference~\eqref{eq:supp_aug} across four regimes (typical, strong decay, correlated keys, near identity), forward and vector--Jacobian execution match within a maximum relative L2 deviation of 0.249\% (complementing the full-layer end-to-end mixed-precision error reported in \cref{sec:deltanet}).

\FloatBarrier
\section{Pipeline Specifications and Hyperparameters}
\label{app:hyperparams}
\label{sec:supp_recipe}

\Cref{tab:wmdata_ops} summarizes the four preprocessing stages of the \wmdataname{} pipeline (\cref{sec:data_corpus}). \Cref{tab:supp_recipe} lists foundation pre-training optimization and distributed systems settings across Stages~C0--C2 and Curriculum~I--III (\cref{sec:training_pretrain,sec:infra_pretrain}), \Cref{tab:posttrain_hyperparams} lists \posttrainname{} streaming post-training settings for \method{} Streaming 5B (\cref{sec:training_realtime,sec:infra_rl}), and \Cref{app:infra} compiles supplementary kernel timings, extended-horizon VRAM figures, and the cross-platform numerical parity audit (\cref{tab:supp_musa_parity}).

\begin{table}[htbp]
  \centering
  \caption{\textbf{Preprocessing and quality-control stages in \wmdataname{}.}}
  \label{tab:wmdata_ops}
  \small\setlength{\tabcolsep}{6pt}\renewcommand{\arraystretch}{1.12}
  \begin{tabularx}{\textwidth}{>{\raggedright\arraybackslash}p{0.28\textwidth} >{\raggedright\arraybackslash}X}
    \toprule
    \textbf{Preprocessing Stage} & \textbf{Operations \& Canonical Outputs} \\
    \midrule
    Aspect-Preserving Geometry & Wide-FOV/Double-Sphere rectification or registered-lens projection, frame-rate alignment, and zero-crop letterboxing into $352{\times}640$, $480{\times}640$, or $640{\times}640$ buckets. \\
    Kinematic Unification & OpenCV optical-frame camera transforms ($T_{\mathcal{R}\leftarrow C}$), pixel-bound camera calibration, 21-joint hand skeleton projection, and provenance tagging. \\
    Visual--Kinematic Filtering & Exposure/stripe/slew-blur screening, capture-gap and visual--pose checks, $SE(3)$ pose-jump tagging (after flow/epipolar verification), static-span tagging, and wrist/bone continuity checks (\cref{sec:data_curation}). \\
    Decontamination \& Pre-Encoding & Four-layer benchmark exclusion (ID/metadata, capture window, alias closure, DINOv2~\citep{oquab2024dinov2}), tiered context/target policy views, and dual-rate VAE visual/skeleton pre-encoding. \\
    \bottomrule
  \end{tabularx}
\end{table}

\begin{table}[htbp]
  \centering
  \caption{\textbf{Pre-training optimization and distributed systems settings for \method{} Base 5B.}}
  \label{tab:supp_recipe}
  \small\setlength{\tabcolsep}{8pt}\renewcommand{\arraystretch}{1.12}
  \begin{tabularx}{0.90\textwidth}{l >{\raggedright\arraybackslash}X}
    \toprule
    \textbf{Setting} & \textbf{Value} \\
    \tablegroup{2}{Optimization} \\
    Optimizer & Muon~\citep{jordan2024muon} for non-gate 2D matrix weights; AdamW~\citep{loshchilov2019decoupled} for 2D gate projections and 1D parameters \\
    Learning rate & $2{\times}10^{-4}$ for \deltalayer{} $Q,K,V,O$; $10^{-4}$ for all other parameters \\
    Weight decay & 0.01 (Muon), 0.0 (AdamW) \\
    Schedule & Linear warm-up followed by constant rate; deterministic validation on whole-recording holdouts \\
    Diffusion timestep & Shifted schedule ($\sigma = \tfrac{5s}{1+4s}$) over 1{,}000 discrete steps with unit-mean Gaussian bell loss weighting \\
    Batching & Homogeneous per-step category, resolution, and memory bin ($\{32,64,\dots,2{,}048\}$); inverse micro-batch scaling across bins \\
    \tablegroup{2}{Distributed Systems} \\
    Parallelism & HSDP (FSDP2 sharded intra-node, DDP replicated inter-node) with node-local Muon \\
    Activation checkpointing & All 30 DiT blocks (on-the-fly backward $N_f$ reconstruction in \deltalayer{}) \\
    Numerical precision & FP32 master weights, \deltalayer{} states, and chunk scans; BF16 stream projections \\
    \bottomrule
  \end{tabularx}
\end{table}

\begin{table}[htbp]
  \centering
  \caption{\textbf{\posttrainname{} streaming post-training configuration for \method{} Streaming 5B.}}
  \label{tab:posttrain_hyperparams}
  \small\setlength{\tabcolsep}{8pt}\renewcommand{\arraystretch}{1.12}
  \begin{tabularx}{0.90\textwidth}{l >{\raggedright\arraybackslash}X}
    \toprule
    \textbf{Setting} & \textbf{Value} \\
    \tablegroup{2}{Streaming Target} \\
    Chunk horizon & $K{=}4$ target latents $+$ 1 boundary latent (16 frames $= 533.3$\,ms at 30\,fps) \\
    Denoising schedule & 3 NFE with explicit noise levels $\sigma\in\{1.00, 0.80, 0.34\}$, CFG $=1.0$ \\
    Visual encoding & Unquantized BF16 stateless single-frame VAE encoding \\
    \tablegroup{2}{Stage S1 (Prefix Horizon Distillation) \& Stage S2 (Residual-Orthogonalized PDMD)} \\
    Stage-S1 supervision & Native $K{=}8$ 25-step teacher ODE prefix ($K{=}4$) $+$ GT velocity \& contact-mask weighting, 2-chunk chaining \\
    Stage-S2 student \& critic & Full-parameter FSDP2/ZeRO-2 student $+$ rank-64 LoRA critic ($2$--$4\times$ TTUR), residual-orthogonalized PDMD ($\langle g_{\mathrm{pdmd}}, r\rangle = 0$) with flow anchoring down to $\sigma_{\min}=0$ \\
    Stage-S2 memory budgets & Multi-budget sampling across $M \in \{32, 64, 128, 160, 256\}$ under two-tier context paging (\cref{sec:training_context}) \\
    \tablegroup{2}{Stage S3 (Closed-Loop Perceptual RL) \& Optional Single-GPU Adaptation} \\
    LoRA parameterization & Rank-64 across 203 attention and FFN linear projections (123.1M trainable params atop 5.57B base DiT); FP32 EMA weight merge \\
    Stage-S3 RL rollouts & DiffusionNFT group size $G{=}4$ (balanced 1- and 2-chunk closed-loop rollouts), shared-weight KL regularization toward Stage-S2 policy, 24.6\,GiB peak VRAM \\
    Stage-S3 reward models & WiLoR~\citep{potamias2025wilor} hand/held-object consistency, CoTracker3~\citep{karaev2024cotracker3} motion continuity, Depth-Anything~V2~\citep{yang2024depth} depth consistency, AlexNet LPIPS~\citep{zhang2018unreasonable} background stability \\
    Single-GPU Epoch-Gauge mode & 15 LoRA steps at $\mathrm{lr}{=}8{\times}10^{-6}$ under $E{=}4$ amortized prefill ($18^\circ / 0.18$\,m $SE(3)$ refresh gate) \\
    \bottomrule
  \end{tabularx}
\end{table}

\subsection{Supplementary Kernel, Scaling, and Parity Details}
\label{app:infra}

\paragraph{Kernel and extended-horizon details}
In \deltalayer{}, fusing the final two matrix products of \mbox{P4-D}~\eqref{eq:p4d} and keeping FP32 states in registers brings a full DiT block (forward + backward) at 512 frames on B300 to 53.6\,ms vs.\ 52.3\,ms for explicit scalar-gate Euler ($+2.5\%$), while our memory-routed sparse kernel achieves $4.1$--$4.4\times$ single-layer speedup at 512 frames on B300 and $5.18\times$ forward / $8.08\times$ forward+backward layer speedup in a 2{,}048-frame B200 benchmark over dense FlashAttention-4. In \cref{tab:infra_latency}, \method{} Base 5B reduces peak VRAM relative to dense FlashAttention-4 from 79.91 to 52.16\,GiB at 2{,}048 frames on B300 and from 148.18 to 96.20\,GiB at 4{,}096 frames on B200; doubling memory from 2{,}048 to 4{,}096 frames on B200 scales Step-0 prefill by $2.10\times$ (2.46\,s $\to$ 5.17\,s) versus $3.50\times$ (9.02\,s $\to$ 31.54\,s) for dense FlashAttention-4. Beyond the 480p operating points in \cref{tab:pareto}, $2\times$B300 Decoupled VAE reaches 0.681\,s/s at $352{\times}640$ (and 0.538\,s/s when combined with amortized refresh epochs), while single-card camera-driven Epoch-Gauge on MTT~S5000 (80\,GiB HBM) reduces Step-0 prefill to 217\,ms ($2.76\times$ over unamortized prefill), yielding 800\,ms P50 (1.500\,s/s) and 870\,ms mean (1.631\,s/s) chunk times.

\paragraph{MUSA numerical invariants and verification suite}
MTT~S5000 execution enforces four cross-platform numerical invariants matching CUDA: (i) FP32 rotary embeddings, RMSNorm, and \deltalayer{} chunk recurrences; (ii) FP32 master-weight optimization; (iii) matched chronological memory-packing kernels in MUSA~C; and (iv) identical $\tanh(\gamma)$-gated coarse--fine sparse merging \eqref{eq:vsa_merge}. \Cref{tab:supp_musa_parity} summarizes numerical and benchmark agreement against NVIDIA B200.

\begin{table}[!htbp]
  \centering
  \caption{\textbf{Cross-platform numerical and benchmark parity between NVIDIA B200 (CUDA) and MTT~S5000 (MUSA)} across all 30 DiT blocks over 11 length (16--512 frames) and resolution configurations under the shared unquantized BF16/FP32 precision contract.}
  \label{tab:supp_musa_parity}
  \small\setlength{\tabcolsep}{8pt}\renewcommand{\arraystretch}{1.14}
  \begin{tabularx}{0.88\textwidth}{>{\raggedright\arraybackslash}X l l}
    \toprule
    \textbf{Verification Metric} & \textbf{Scope} & \textbf{Measured Range} \\
    \midrule
    End-to-end output cosine similarity & 30 blocks, 11 configs & 0.99975--0.99989 \\
    Flow-matching loss relative difference & 30 blocks, 11 configs & $3.6{\times}10^{-5}$--$1.7{\times}10^{-3}$ \\
    Sparse block-routing Jaccard overlap & 7 sparse layers, 11 configs & 0.9987--1.0000 \\
    LotusTea-Bench Memory Score delta & 649 held-out cases & 0.26--0.35\,pt \\
    \bottomrule
  \end{tabularx}
\end{table}

\FloatBarrier
\section{Evaluation Protocols and Supplementary Results}
\label{app:submetrics}
\label{sec:supp_eval}

\subsection{Benchmark Protocols and Baselines}

\paragraph{LotusTea-Bench~\citep{lotustea2026}}
LotusTea-Bench comprises 649 session-disjoint held-out cases spanning 53 task categories (histories up to 591\,s; \cref{sec:data_corpus}). A two-stage VLM judge first evaluates interaction physics (IP) and target observability (Obs); Gate is the fraction passing both. On gate-passing cases, the judge scores object inventory (Inv), appearance (App), and spatial layout (Spa), whose normalized geometric mean defines the per-case score; M@P averages over gate-passing cases while Mem assigns 0 to failed gates ($\text{Mem}=\text{Gate}\times\text{M@P}$; Pearson $r=0.92$ with human preference). Missing (Miss) and spurious (Spur) object rates, LPIPS~\citep{zhang2018unreasonable}, and MS-SSIM~\citep{wang2003multiscale} are also reported. Each baseline family receives its native conditioning modality:
\begin{itemize}
  \item \emph{Text-Control:} Seedance~2.5 / 2.0 / 2.0~Mini \citep{seedance2026} (proprietary multimodal reference-\allowbreak conditioned generators), MiniMax-H3 (33B), SkyReels~V3 (14B)~\citep{li2026skyreelsv3}, and LongCat (13.6B)~\citep{meituan2025longcat}.
  \item \emph{Direct-Action:} GE-SIM (GE-Sim~2.0, 2B)~\citep{qiu2026gesim2} and DreamDojo (2B)~\citep{gao2026dreamdojo}.
  \item \emph{Visual-Signal:} RynnWorld (RynnWorld-Teleop, 5B)~\citep{zhao2026rynnworld}, Hand2World (5B)~\citep{wang2026hand2world}, and DWM (5B)~\citep{kim2026dexterous}.
\end{itemize}
We evaluate \method{} Base 5B using 25 flow-matching steps ($K{=}8$, CFG $=1.0$, timestep shift $5$, BF16 stateless VAE, unpruned 2\,fps chronological history up to 2{,}048 frames) and \method{} Streaming 5B using 3 NFE ($\sigma \in \{1.00, 0.80, 0.34\}$, $K{=}4$, CFG $=1.0$, BF16 stateless VAE, exact per-chunk prefill at $M{=}256$ paged slots) under the official two-stage VLM judge~\citep{lotustea2026}.

\paragraph{WorldOracle~\citep{duan2026worldoracle}}
We evaluate all four Human Hand leaderboard models alongside closed-loop rollouts of \method{} Base 5B ($K{=}8$, 25-step, unpruned history) and \method{} Streaming 5B ($K{=}4$, 3-NFE, $M{=}256$) from released weights under one shared official VLM judge across 20 validation episodes (four tasks $\times$ five episodes), averaging physical state consistency (Phys.), key-region visual quality (Visual), and interaction alignment (Inter.) on a 0--100 scale: JCV~\citep{zhang2026jointcontrolvideo}, OSCAR~\citep{wu2026oscar}, Cosmos~3 (Cosmos3-Nano, 16B)~\citep{nvidia2026cosmos3}, and TJ-World (3.4B Cosmos3-Edge checkpoint).

\paragraph{WorldMemBench~\citep{zhou2026worldmembench}}
This benchmark evaluates 210 single-image camera-revisit trajectories (70 each of LRLR, LRLRLR, LRUD; 501 poses at 16\,fps, turns up to $94^\circ$), scoring normalized silhouette overlap (Object Geometry) and DINOv2~\citep{oquab2024dinov2} mask similarity (Object Appearance) via SAM~2~\citep{ravi2024sam2} tracking across every revisit (0 if undetected). Published baselines in \cref{tab:worldmembench} span HY-WorldPlay (8B)~\citep{sun2026worldplay}, LingBot World / v2 (14B)~\citep{robbyant2026lingbotworld,gao2026lingbotworldv2}, Evoke (14B)~\citep{yin2026evoke}, SANA-WM (2.6B)~\citep{zhu2026sana}, Matrix-Game~3 / 3.5 (5B)~\citep{wang2026matrixgame3,qian2026matrixgame35}, YUME (5B)~\citep{mao2025yume}, and DreamX World (5B)~\citep{dreamx2026world}.

\subsection{Supplementary Probe and Ablation Results}
\label{app:supp_ablations}

\begin{figure}[!htbp]
  \centering
  \includegraphics[width=0.90\textwidth]{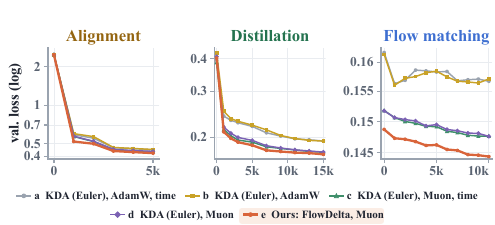}
  \caption{\textbf{Conversion ablation validation curves} across Stage~C1 alignment (5k), Stage~C2 output distillation (15k), and flow matching (10k) on a log scale. Final stage averages appear in \cref{tab:ablation}.}
  \label{fig:ablation}
\end{figure}

\Cref{tab:supp_probes} details the single-input counterfactual interventions referenced in \cref{sec:eval_probes}. \Cref{tab:supp_memory} reports the numerical breakdown of the controlled dense-backbone memory-design ablation from \cref{sec:ablation}, and \cref{fig:ablation} plots the conversion validation loss curves corresponding to \cref{tab:ablation}.

\begin{table}[!htbp]
  \centering
  \caption{\textbf{Single-input counterfactual probes.} Holding all other inputs fixed isolates boundary-latent priority over stale memory and dual-channel temporal ordering.}
  \label{tab:supp_probes}
  \small\setlength{\tabcolsep}{6pt}\renewcommand{\arraystretch}{1.08}
  \begin{tabularx}{\textwidth}{l >{\raggedright\arraybackslash}p{0.44\textwidth} >{\raggedright\arraybackslash}X}
    \toprule
    \textbf{Probed Input} & \textbf{Intervention} & \textbf{Observed Outcome} \\
    \midrule
    Boundary latent $z^0$ & Visible stapler where $z^0$ and memory disagree on its color & Follows $z^0$ color in 16 / 16 pairs \\
    \addlinespace[2pt]
    Timestamps & 4 of 6 frames shifted closer to present with order preserved & Unchanged \\
     & Order reversed in embedding $\delta_j$ \emph{or} temporal RoPE only & Correct state in 2 / 2 seeds each \\
     & Order reversed in \emph{both} channels simultaneously & Hallucinated extra ring in 2 / 2 seeds \\
    \bottomrule
  \end{tabularx}
\end{table}

\begin{table}[!htbp]
  \centering
  \caption{\textbf{Controlled ablation of memory designs on a dense 5B backbone.} Evaluated on 207 LotusTea-Bench memory cases (histories of 9 to 512 frames, median 81) after one pass over a shared clip subset. MoC: Mixture-of-Context routing~\citep{cai2026mixture}. \textbf{Bold}: best, \underline{underlined}: second best.}
  \label{tab:supp_memory}
  \small\setlength{\tabcolsep}{7pt}\renewcommand{\arraystretch}{1.14}
  \begin{tabularx}{0.94\textwidth}{l >{\raggedright\arraybackslash}X c c c c}
    \toprule
    \textbf{Design} & \textbf{Memory Selection} & \textbf{Slots} & \textbf{Mem} $\uparrow$ & \textbf{Gate} $\uparrow$ & \textbf{M@P} $\uparrow$ \\
    \midrule
    none & anchor frame only & 1 & 14.5 & 57.0 & 25.4 \\
    compressed & 16 frames/slot (FramePack + MoC) & ${\le}32$ & 19.4 & 72.5 & 26.8 \\
    random 32 & uniform sample over FOV-overlapping frames (97\% overlap) & 32 & 35.3 & \textbf{84.5} & 41.7 \\
    recent 32 + SSM & most recent 32 frames + causal SSM~\citep{gu2024mamba} in 8 blocks & 32 & 35.8 & 78.7 & \underline{45.5} \\
    recent 32 & most recent 32 frames & 32 & \underline{37.4} & \underline{83.1} & 45.0 \\
    \midrule
    \oursrow \textbf{all, up to 512} & \textbf{every chronological history frame} & ${\le}512$ & \textbf{43.4} & 79.2 & \textbf{54.8} \\
    \bottomrule
  \end{tabularx}
\end{table}

\clearpage
\section{Additional Qualitative Results}
\label{app:qualitative}
\label{sec:supp_lotustea_cases}
\label{sec:supp_wmb_cases}

\subsection{Memory-Design Qualitative Comparisons}
\label{app:memory_cases}

\begin{figure}[!htbp]
  \centering
  \includegraphics[width=0.84\textwidth]{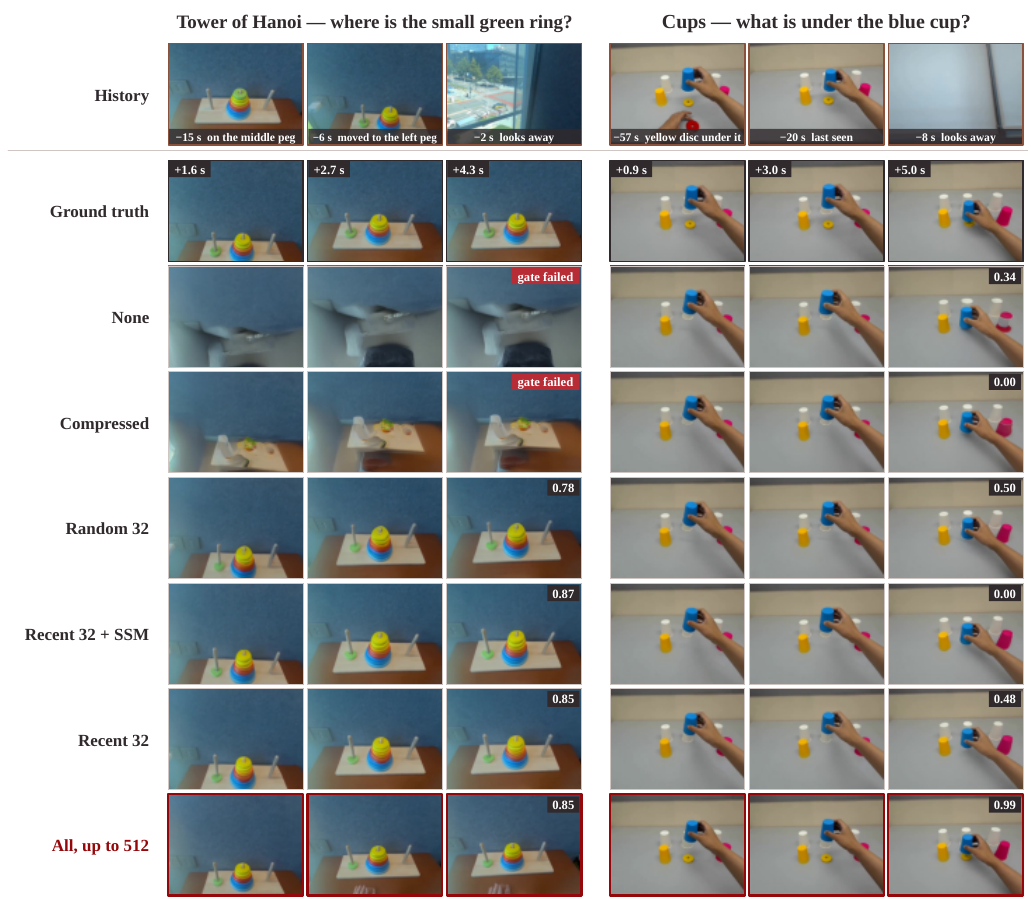}
  \caption{\textbf{Qualitative comparison across memory designs.} \emph{Left (32-frame history):} \emph{none} and \emph{compressed} fail to restore the moved green ring. \emph{Right (143-frame history):} the yellow disc under the blue cup was last visible 20\,s earlier, beyond a 32-frame (16\,s) window, and only retaining full chronological history reveals it upon lifting.}
  \label{fig:supp_memory_cases}
\end{figure}

\Cref{fig:supp_memory_cases} illustrates qualitative differences across the dense-backbone memory designs ablated in \cref{sec:ablation}, contrasting short-window truncation and multi-frame slot compression against unpruned chronological history.

\FloatBarrier
\subsection{Extended LotusTea-Bench Cases}

Figures~\ref{fig:lotustea_supp_1}--\ref{fig:lotustea_supp_4} show eight additional LotusTea-Bench cases spanning office drawers, kitchen cabinets, home shelves, nested cups, Tower of Hanoi, whiteboard drawing, and a toolbox (histories 26--413\,s). Across these cases, baseline failures repeatedly exhibit \emph{stale-state recall}: both Seedance models show three bottles in a drawer after two were removed (a), stand a moved bottle upright as it was initially (b), recall a figurine shelf from six minutes earlier instead of newly stored bags (c), leave a Hanoi ring on an earlier peg (f), or redraw an erased square (g), whereas \method{} restores the latest post-intervention state.

\newcommand{\lotuscase}[3]{%
\begin{figure}[p]
  \centering
  \includegraphics[width=\textwidth]{figures/lotustea_supp_#1.pdf}
  \caption{\textbf{LotusTea-Bench, #2.} #3 Upper strip: observed history with timestamps before generation and remembered targets circled. Lower rows: ground truth vs.\ \method{} and baselines at matched timestamps.}
  \label{fig:lotustea_supp_#1}
\end{figure}
\clearpage}

\lotuscase{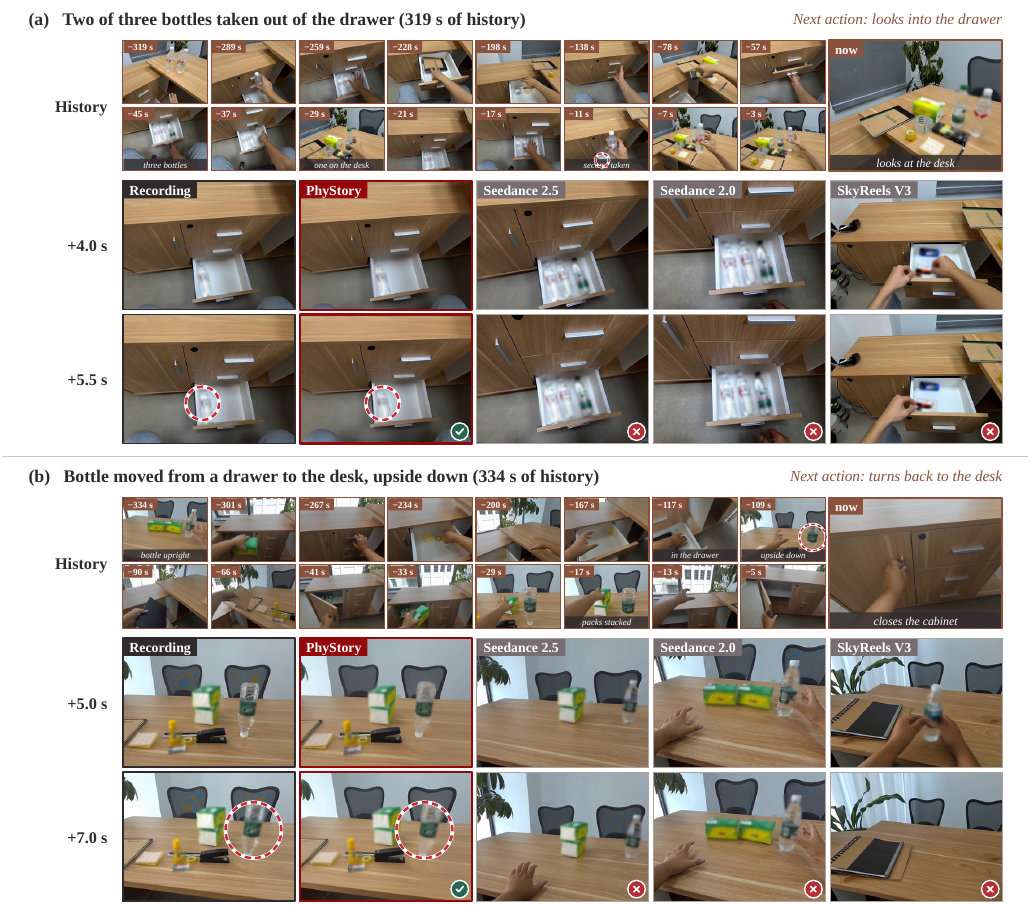}{cases a and b}{An office drawer from which two of three bottles were removed, and a bottle moved from a drawer to the desk and stood upside down.}
\lotuscase{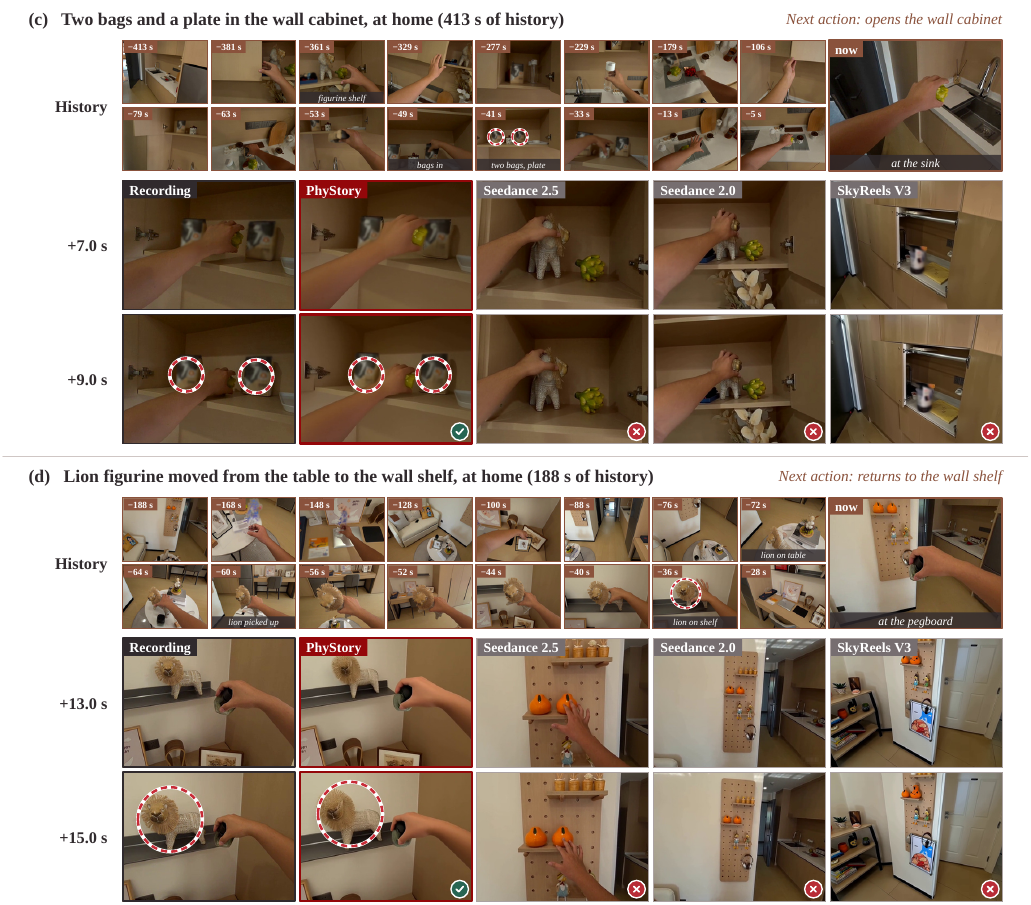}{cases c and d}{Two bags and a plate stored in a kitchen wall cabinet, and a lion figurine moved from the table to a wall shelf.}
\lotuscase{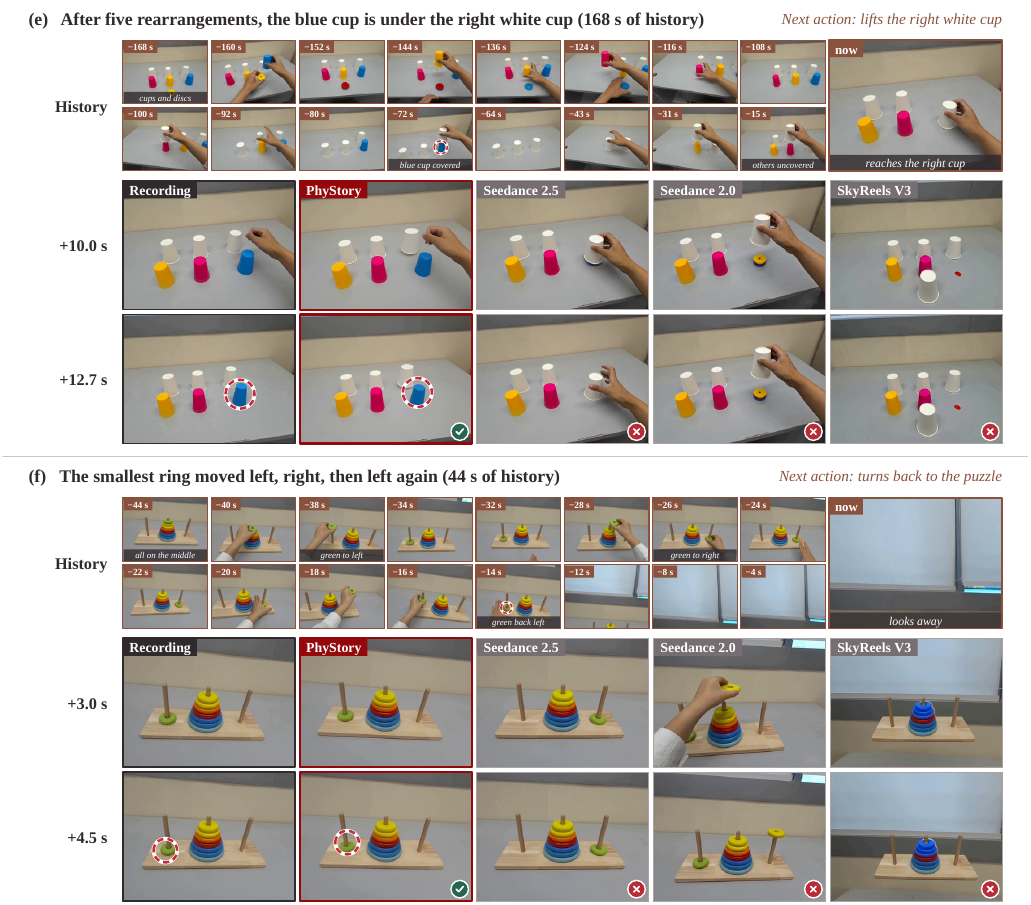}{cases e and f}{A blue cup covered by the right white cup after five rearrangements, and the smallest ring of a Tower of Hanoi moved left, right, and left again.}
\lotuscase{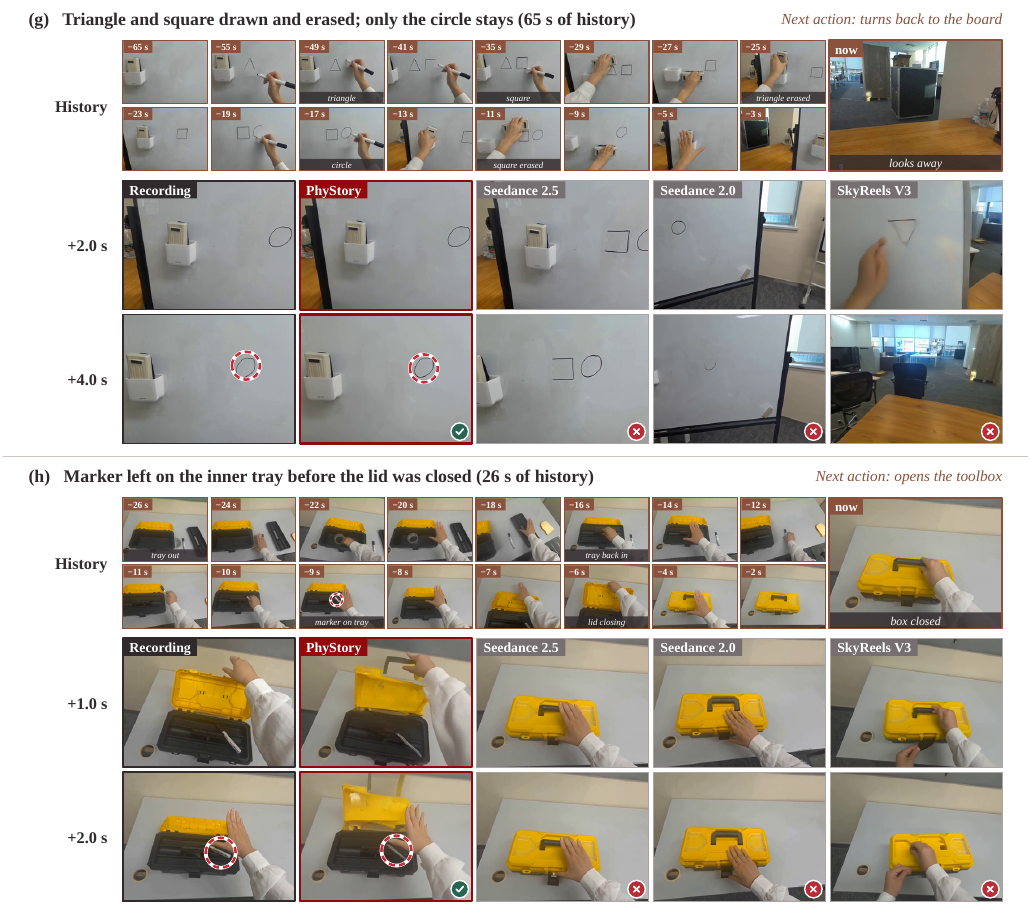}{cases g and h}{A whiteboard on which a triangle and square were drawn and erased so only the circle remains, and a marker left on a toolbox tray before closure.}

\subsection{WorldMemBench Object Cases and Off-View Analysis}

Figures~\ref{fig:wmb_case_01}--\ref{fig:wmb_case_15} compare \method{} Base 5B against released baselines on fifteen WorldMemBench trajectories (LRLR, LRLRLR, and LRUD). Turning away from a single starting image by up to $94^\circ$ illustrates the scale and training-domain trade-off noted in \cref{sec:limitations}: whereas larger 8B--14B roaming models synthesize sharper novel off-view background detail, our 5B manipulation-focused model produces softer off-view extrapolations and lower typographic sharpness (particularly on vertical LRUD pitch turns, Figures~\ref{fig:wmb_case_14}--\ref{fig:wmb_case_15}) while preserving target object placement and silhouette geometry when returning to the initial view.

\newcommand{\wmbcaseintro}[5][0.96\textwidth]{%
\begin{figure}[!htbp]
  \vspace{4pt}
  \centering
  \includegraphics[width=#1]{figures/wmb_cases/wmb_#3.pdf}
  \caption{\textbf{WorldMemBench, #4.} Target object: #5. Shaded columns mark prescribed revisits.}
  \label{fig:wmb_case_#2}
\end{figure}
\clearpage}

\newcommand{\wmbcasepair}[9][0.78\textwidth]{%
\begin{figure}[p]
  \centering
  \includegraphics[width=#1]{figures/wmb_cases/wmb_#3.pdf}
  \caption{\textbf{WorldMemBench, #4.} Target object: #5. Shaded columns mark prescribed revisits.}
  \label{fig:wmb_case_#2}
  \vspace{6pt}
  \includegraphics[width=#1]{figures/wmb_cases/wmb_#7.pdf}
  \caption{\textbf{WorldMemBench, #8.} Target object: #9. Shaded columns mark prescribed revisits.}
  \label{fig:wmb_case_#6}
\end{figure}
\clearpage}

\newcommand{\wmbcasemixedpair}[8]{%
\begin{figure}[p]
  \centering
  \includegraphics[width=0.78\textwidth]{figures/wmb_cases/wmb_#2.pdf}
  \caption{\textbf{WorldMemBench, #3.} Target object: #4. Shaded columns mark prescribed revisits.}
  \label{fig:wmb_case_#1}
  \vspace{8pt}
  \includegraphics[width=0.95\textwidth]{figures/wmb_cases/wmb_#6.pdf}
  \caption{\textbf{WorldMemBench, #7.} Target object: #8. Shaded columns mark prescribed revisits.}
  \label{fig:wmb_case_#5}
\end{figure}
\clearpage}

\wmbcaseintro{01}{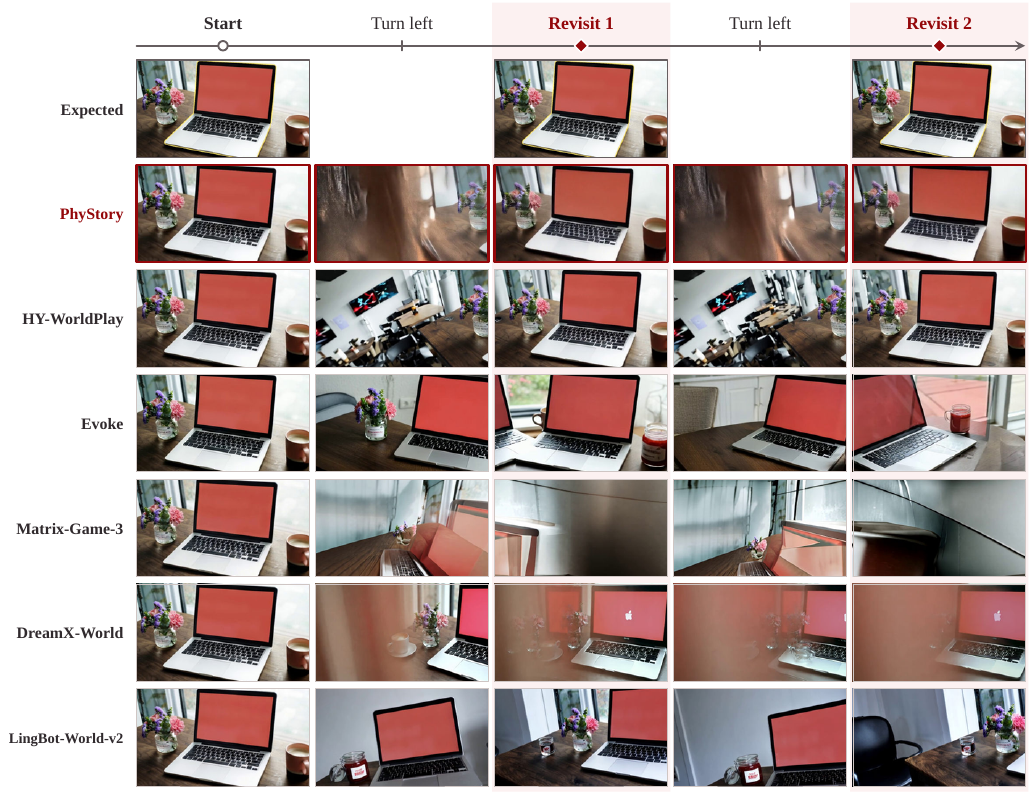}{LRLR}{laptop}
\wmbcasepair{02}{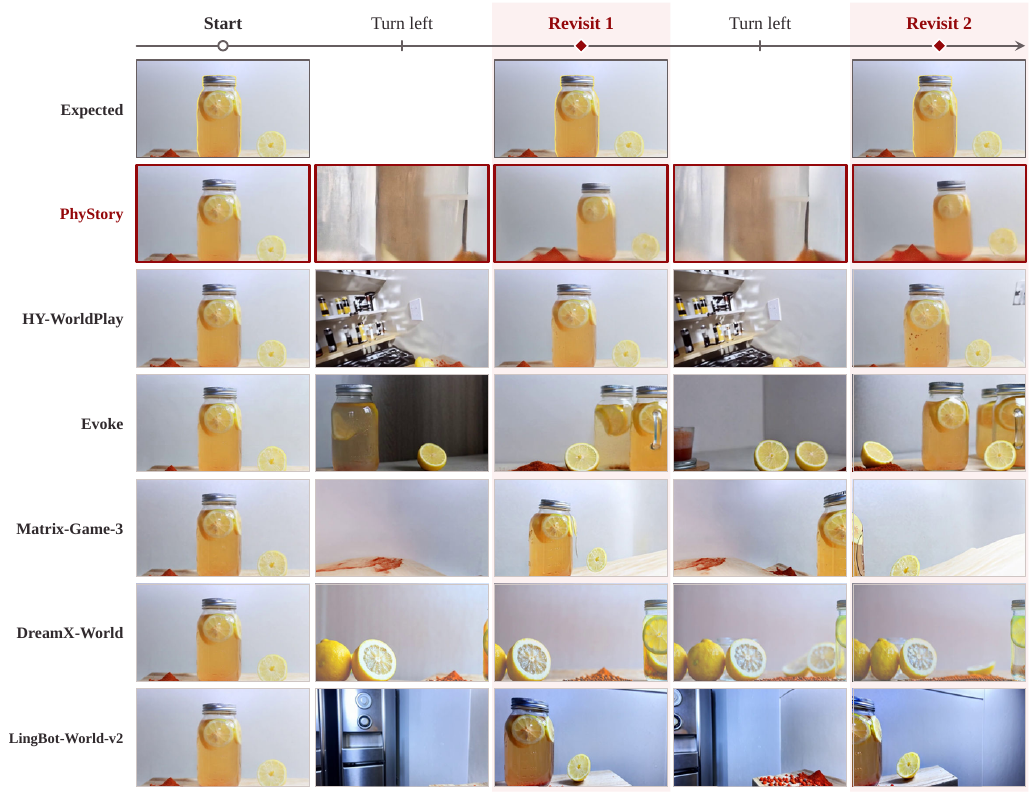}{LRLR}{sealed jar with a lemon}{03}{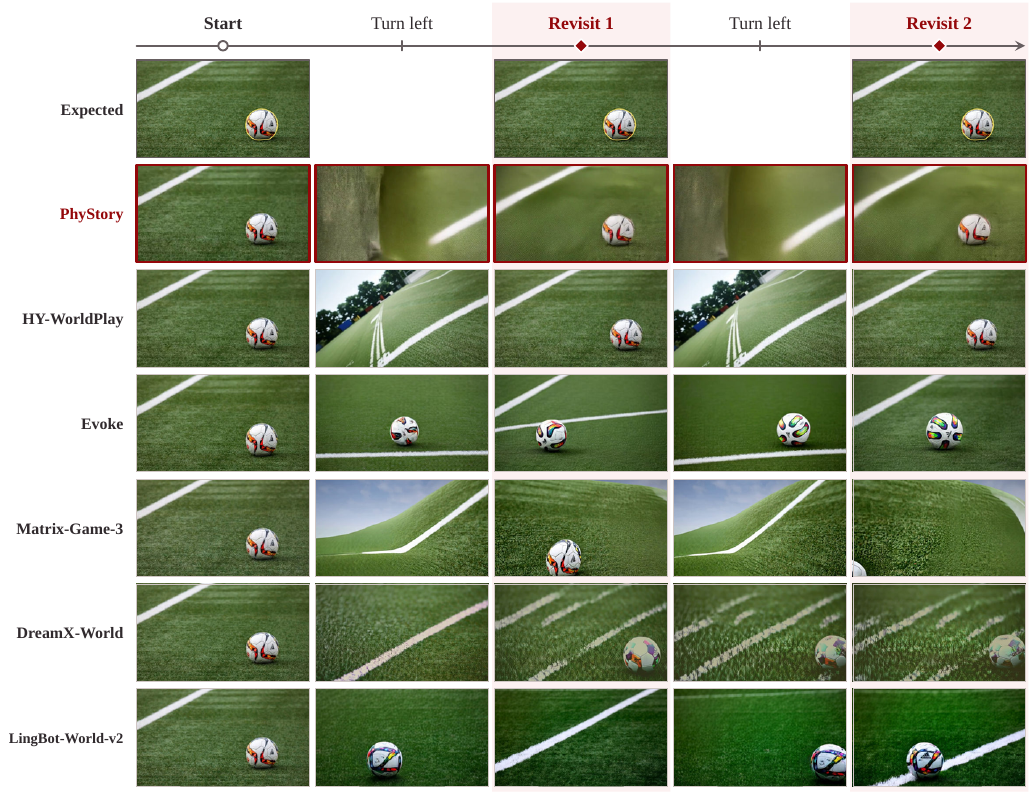}{LRLR}{colorful soccer ball}
\wmbcasepair{05}{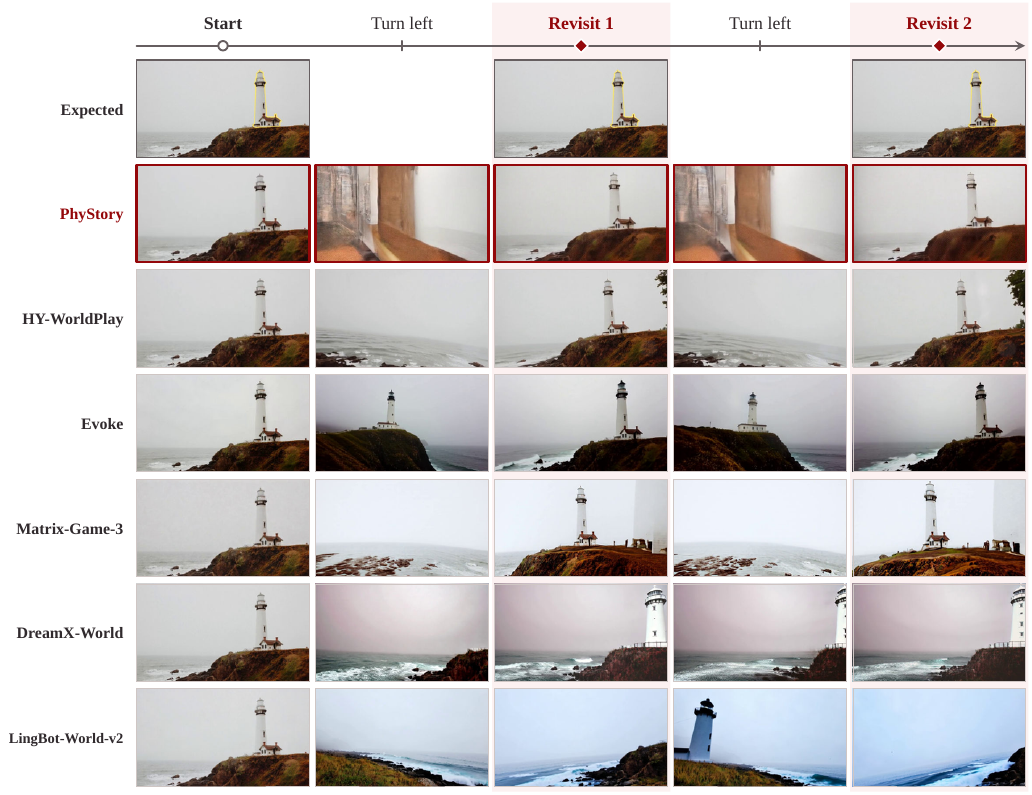}{LRLR}{white lighthouse}{06}{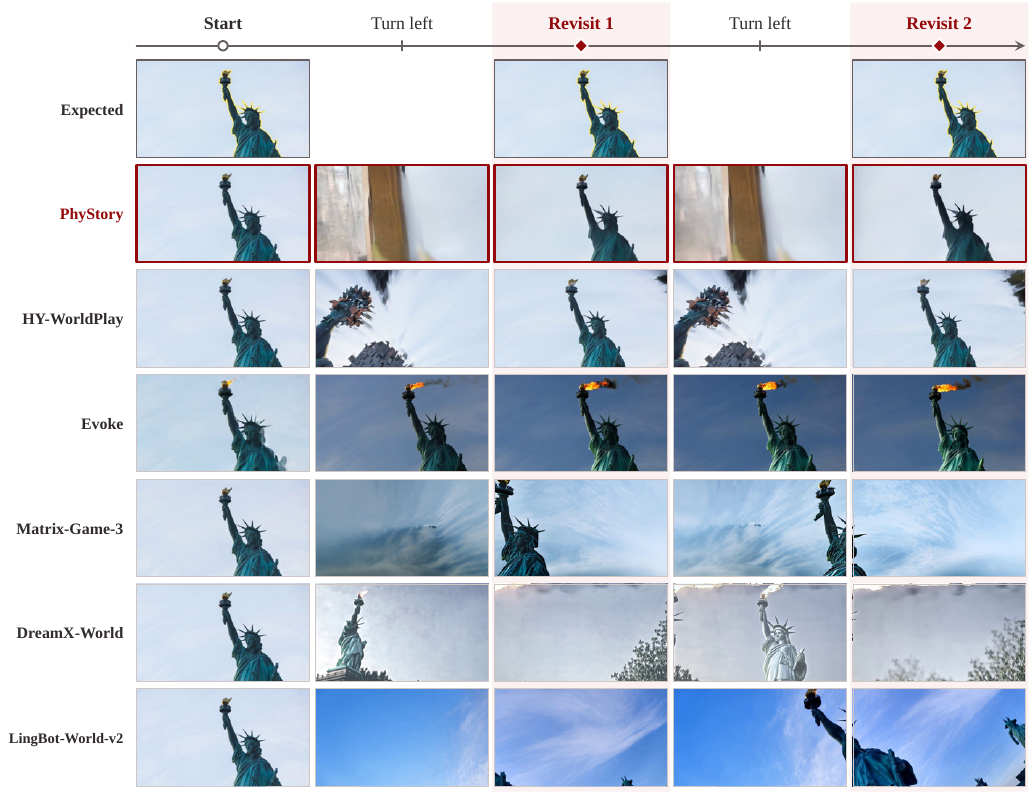}{LRLR}{Statue of Liberty}
\wmbcasepair{07}{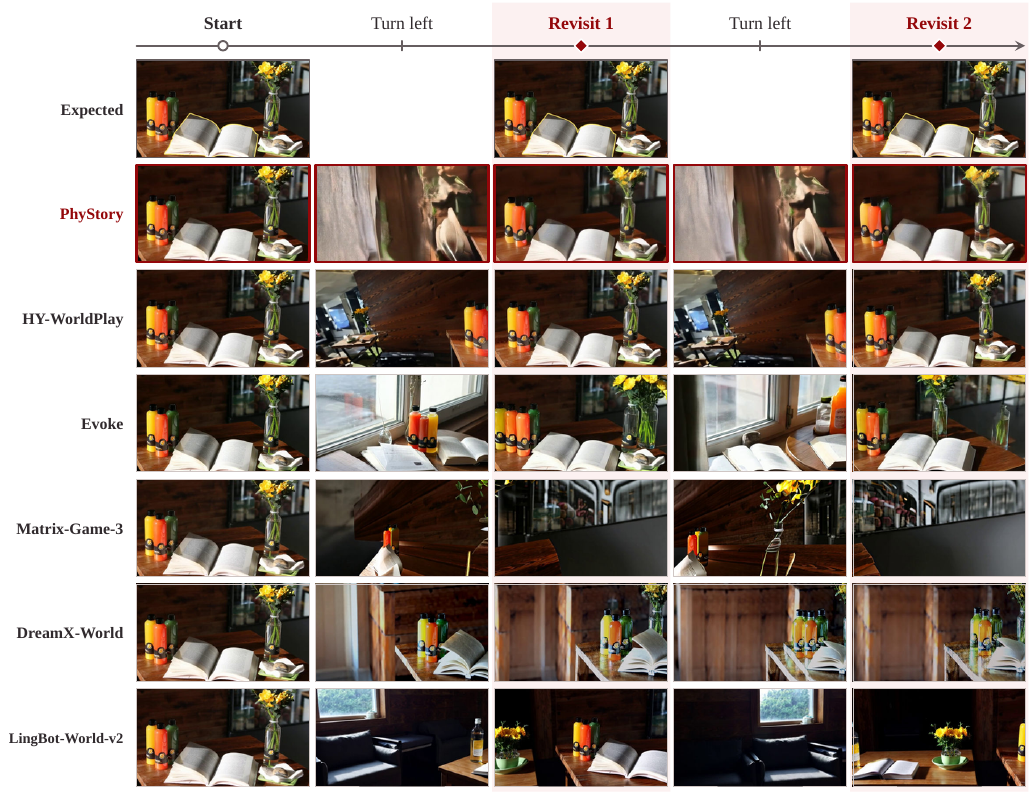}{LRLR}{open book}{09}{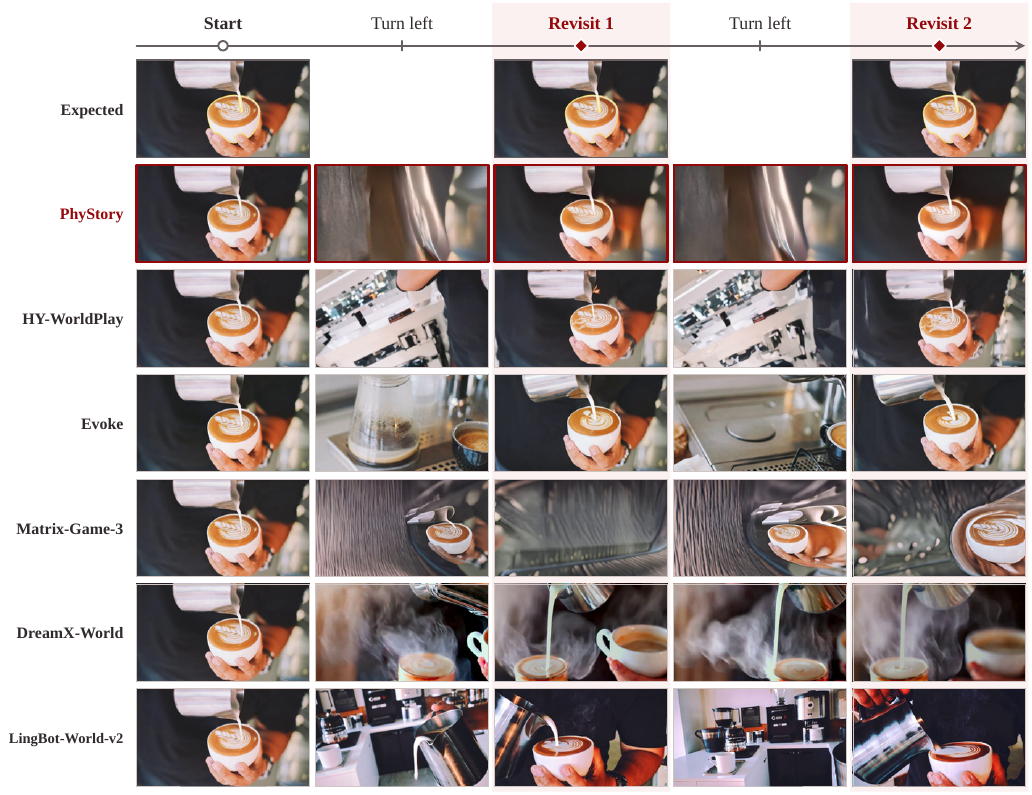}{LRLR}{coffee cup}
\wmbcasemixedpair{10}{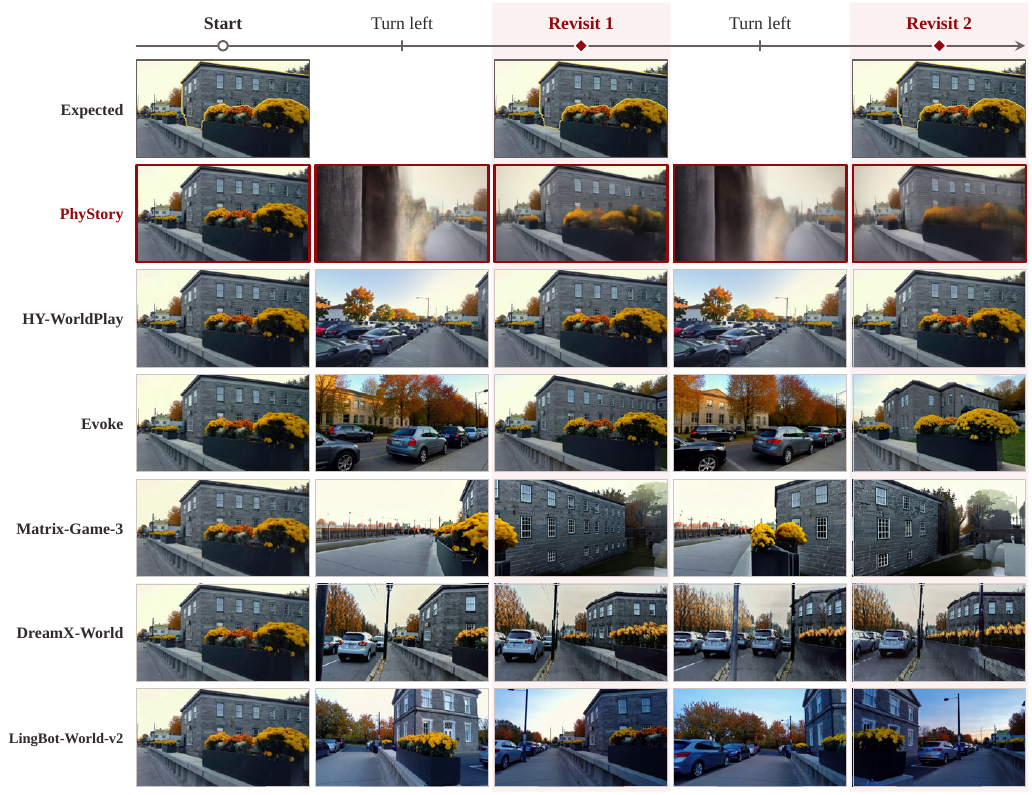}{LRLR}{grey stone building}{04}{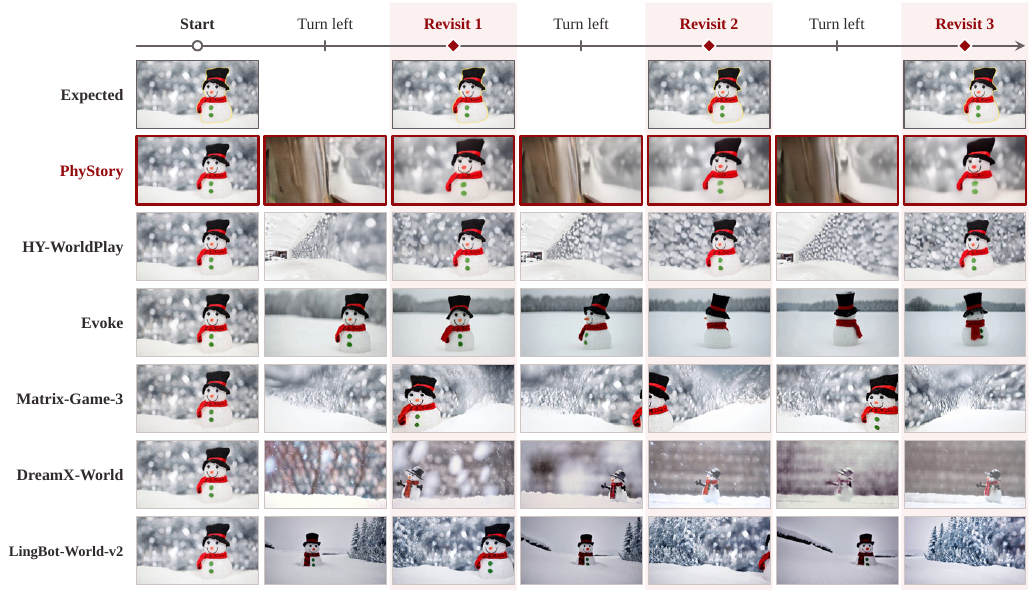}{LRLRLR}{snowman with a black top hat}
\wmbcasepair[0.95\textwidth]{08}{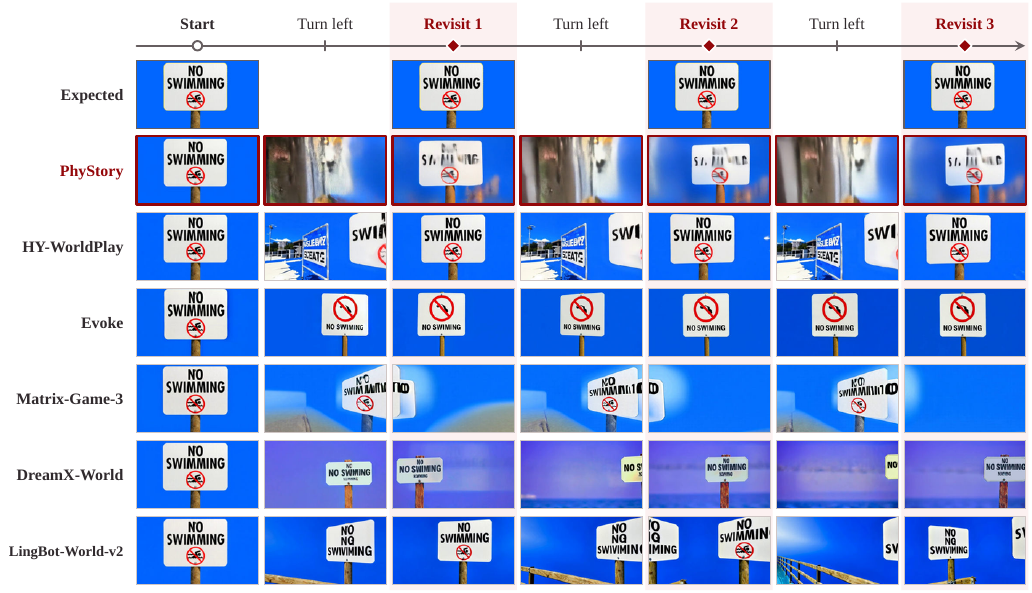}{LRLRLR}{no-swimming sign}{11}{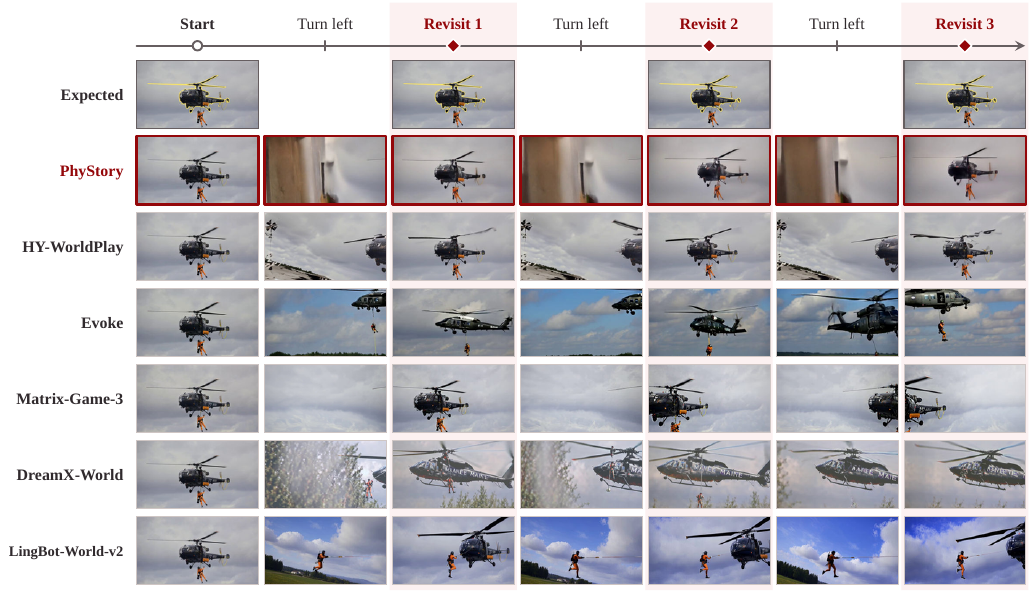}{LRLRLR}{helicopter}
\wmbcasepair[0.95\textwidth]{12}{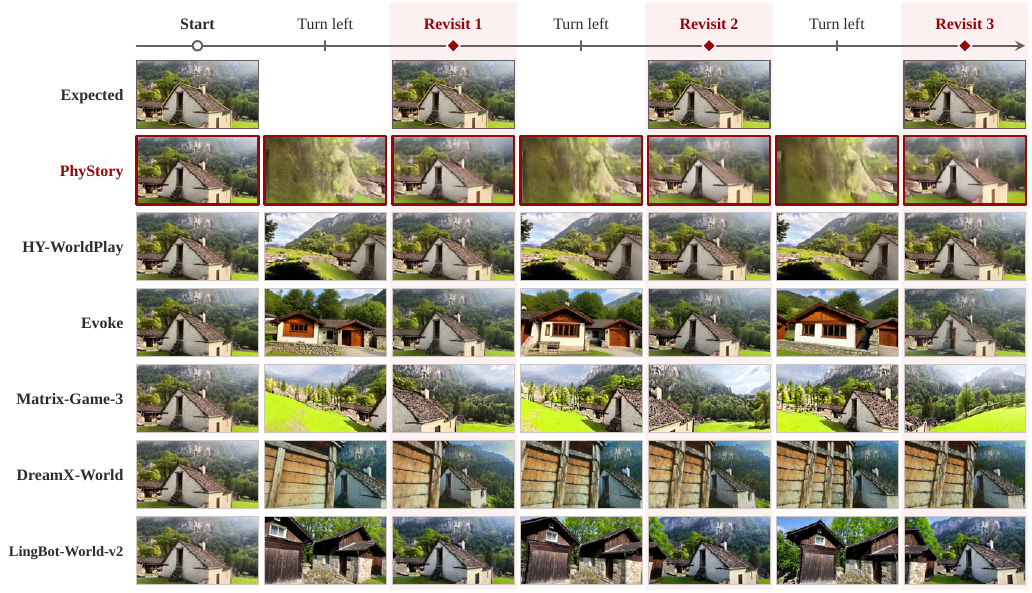}{LRLRLR}{white stucco house}{13}{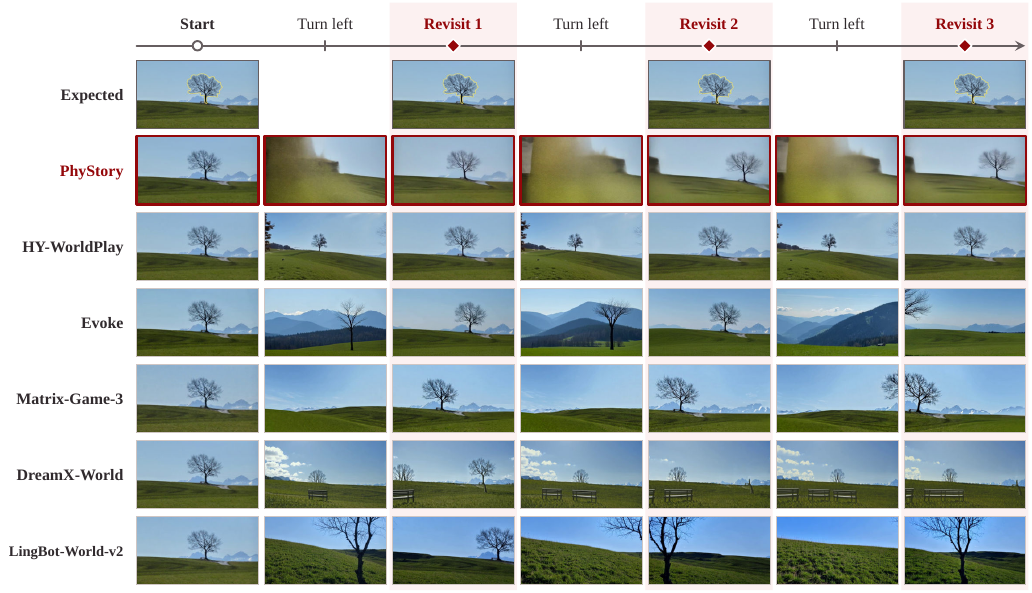}{LRLRLR}{bare tree}
\wmbcasepair{14}{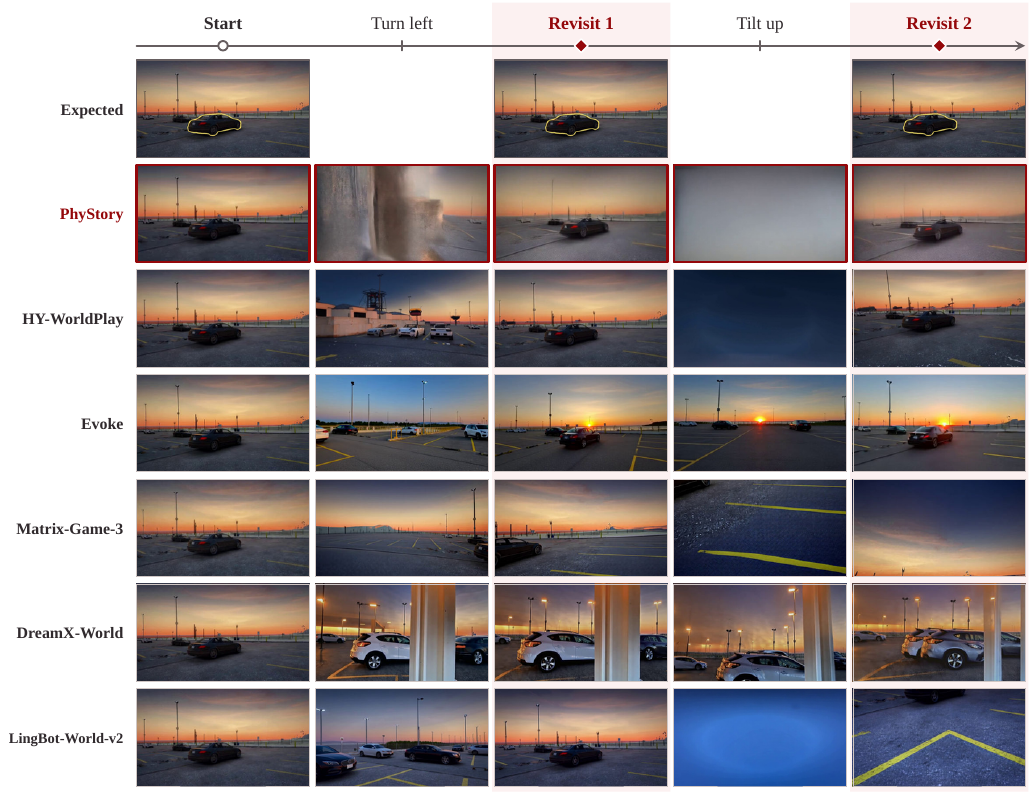}{LRUD}{dark sedan facing away}{15}{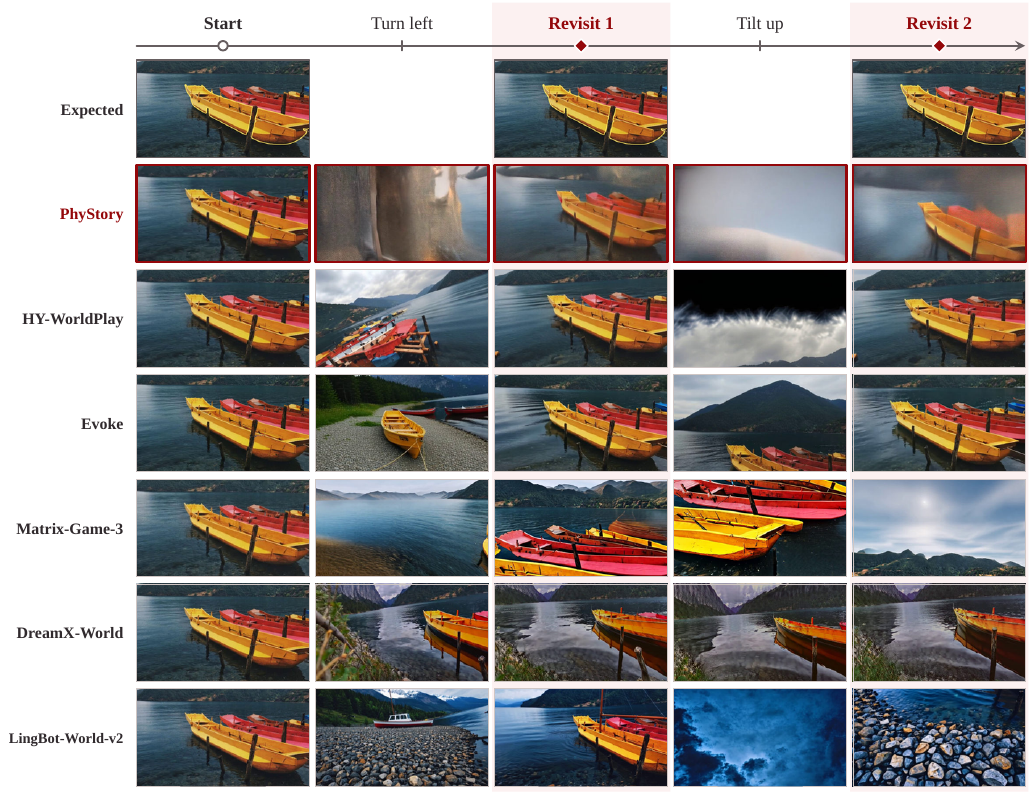}{LRUD}{yellow boat}

\end{document}